%% file: main_ace.tex
\documentclass[10pt,letterpaper]{article}
\usepackage[logo]{ace_ego}

\usepackage{amsmath}
\usepackage{amssymb}
\usepackage{marvosym}
\usepackage{float}
\usepackage{tabularx}
\usepackage{longtable}
\usepackage{xstring}
\usepackage{xspace}
\usepackage{comment}
\usepackage[hang,flushmargin]{footmisc}

\input{preamble}
\newcommand{\methodName}{DexUnison\xspace}
\newcommand{\engineName}{DexFactory\xspace}
\title{\methodName: A Benchmark and Automated Data Engine\\for Dexterous Manipulation}
\author{%
  Zhongjin Luo\textsuperscript{1,2,3*}\And Haiyang Sun\textsuperscript{1*}\And Naiyu Fang\textsuperscript{1,2,3*,$\dagger$}\And Zhenwei Wu\textsuperscript{1,4*}\\
  Shuhan Fang\textsuperscript{1}\And Zhoujian Li\textsuperscript{1}\And Siyuan Huang\textsuperscript{1}\And Jianbo Liu\textsuperscript{1}\And Hongsheng Li$^{2{\,\scalebox{0.75}{\normalfont\Letter}}}$\\[0.6em]
  {\normalfont\sffamily\small\textsuperscript{1}ACE Robotics}\And
  {\normalfont\sffamily\small\textsuperscript{2}CUHK, MMLab}\And
  {\normalfont\sffamily\small\textsuperscript{3}CPII under InnoHK}\\
  {\normalfont\sffamily\small\textsuperscript{4}University of Science and Technology of China}\\[0.4em]
  {\normalfont\sffamily\small\textsuperscript{*}Equal contribution}\And
  {\normalfont\sffamily\small\textsuperscript{$\dagger$}Project lead}\And
  {\normalfont\sffamily\small$^{\scalebox{0.75}{\normalfont\Letter}}$Corresponding author}%
}
\metadata[Website]{{\urlstyle{same}\url{https://dexunison.github.io/}}}
\date{December 2026}

\let\AceFigure\figure
\let\endAceFigure\endfigure
\renewenvironment{figure}[1][tbp]{%
  \AceFigure[!htbp]\centering
}{\endAceFigure}
\let\AceTable\table
\let\endAceTable\endtable
\renewenvironment{table}[1][tbp]{%
  \AceTable[!htbp]\centering\begin{minipage}{0.78\textwidth}%
}{\end{minipage}\endAceTable}

\begin{document}
\maketitle
\input{section/00_abstract}

\begingroup
\begin{figure}[t]
  \includegraphics[width=1.0\textwidth]{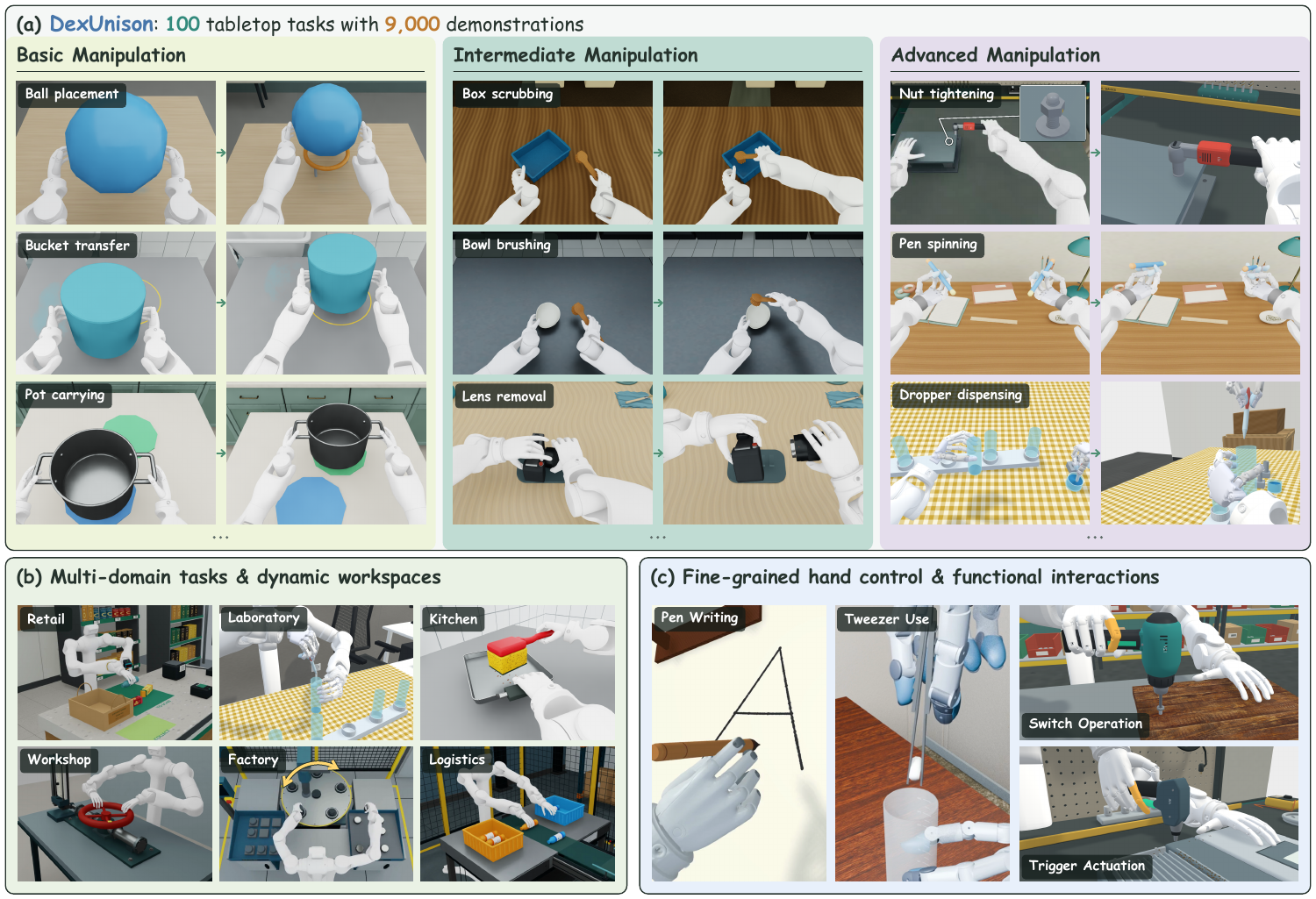}
  \caption{We present \methodName, a simulation benchmark for learning and evaluating dexterous manipulation across diverse environments.}
  \label{fig:teaser}
\end{figure}

\input{section/01_intro}
\input{section/02_related}
\input{section/03_method}
\input{section/04_experiments}
\input{section/05_conclusion}
\endgroup

\bibliography{main,related_work}

\clearpage
\appendix
\section{Task List}
\label{sec:supp:task-list}

Table~\ref{tab:supp:task-profiles} presents all 100 tasks in \methodName, with task names, descriptions, and representative visual previews.

\begingroup
\providecommand{\nolinenumbers}{}
\input{tables/task_list}
\endgroup
\end{document}

%% file: section/00_abstract.tex
\begin{abstract}
Large-scale demonstration datasets and standardized benchmarks have advanced gripper-based manipulation, yet extending this progress to dexterous hands requires resources that capture fine-grained hand--object interactions within functional tasks.
Script-based generators require task-specific engineering, while teleoperation incurs substantial operator effort, limiting the behaviors available for learning and evaluation.
We introduce \methodName, a simulation benchmark comprising 100 tabletop tasks across diverse application settings, covering sustained in-hand manipulation and independent finger actuation within functional activities.
Each task pairs demonstrations for policy learning with executable environments, configurable initial states, and task-specific evaluators.
We propose \engineName, an automated Data Engine coordinating scene construction, manipulation synthesis, and evaluator generation.
Code-as-Policy (CaP) generates task objects and control programs from language prompts, while reference-guided reinforcement learning transforms retargeted human interactions from videos and 3D data into robot policies.
These learned policies provide demonstrations and callable skills, connecting dexterous contact control with CaP's geometric reasoning and task sequencing.
CaP incorporates a recursive self-improvement (RSI) mechanism, coupling within-task debugging with cross-task reuse of validated code and procedural knowledge to support incremental benchmark expansion.
Evaluation of representative policies shows that \methodName remains highly challenging, establishing a testbed for advancing reliable dexterous manipulation.
\end{abstract}

%% file: section/01_intro.tex
\section{Introduction}
\label{sec:intro}

Large-scale demonstration datasets and standardized benchmarks have supported substantial progress in gripper-based robotic manipulation~\cite{liu2023libero,robotwin2,robocasa365,robodojo,ebench,behavior1k,rmbench,rlbench,metaworld,maniskill,simpler}, providing a common foundation for policy learning and reproducible evaluation.
Dexterous manipulation, however, remains challenging, with progress constrained in part by the limited availability of benchmarks and demonstrations that capture diverse, fine-grained hand--object interactions.
High-dimensional actuation, evolving contact configurations, and coupled hand--object dynamics demand precise coordination across the fingers, hands, and arms.
Sustained in-hand manipulation and independent finger actuation further require policies to regulate object motion while preserving the contacts needed for task execution.
Capturing these requirements in demonstrations and executable task environments is essential for studying how fine-grained hand control translates into reliable functional task completion.

Recent work has addressed this need through dedicated benchmarks and demonstration datasets for dexterous manipulation~\cite{handson,bidex100,yao2026dexverse,wang2026dexjoco,bench2dex}.
These resources encompass object reorientation, articulated-object manipulation, and bimanual coordination~\cite{adroit,dexart,chen2022bidexhands}, alongside functional tool use and long-horizon activities.
Within these broad categories, the demands on hand control can vary substantially, particularly in the need for sustained in-hand adjustments and independent finger actions.
Obtaining successful demonstrations of these behaviors poses a further challenge for benchmark construction.
Script-based generators efficiently reproduce structured interaction sequences, but accommodating adaptive finger coordination and contact transitions requires substantial task-specific engineering.
Human teleoperation entails substantial operator effort and setup costs.
Morphological differences between human and robot hands, coupled with limited contact feedback, further complicate the reliable collection of demonstrations involving sustained in-hand manipulation~\cite{adaptteleop}.
The practical limits of data collection can therefore constrain both task coverage and the fine-grained hand--object interactions available for systematic learning and evaluation.

To address these limitations, we introduce \methodName, a simulation benchmark for learning and evaluating dexterous manipulation (Fig.~\ref{fig:teaser}).
The benchmark comprises 100 tabletop manipulation tasks situated in diverse environments, such as household, industrial, retail, and laboratory settings.
The suite includes tasks that require sustained in-hand manipulation or independent finger actuation as part of functional activities involving arm motion and bimanual coordination.
The tasks are organized into Basic Manipulation, Intermediate Manipulation, and Advanced Manipulation.
For each task, \methodName provides demonstrations for policy learning and an executable environment with a configurable state initializer and a task-specific evaluator.
These resources support systematic assessment of dexterous capabilities and controlled evaluation of policy generalization under variations in spatial configurations and visual appearance.

To construct \methodName, we propose \engineName, an automated Data Engine that coordinates scene construction, manipulation synthesis, and evaluator generation:
1) A Scene Agent constructs the surrounding environment and workspace from scene descriptions and available assets, accounting for the robot's embodiment and workspace constraints.
2) A Task Agent integrates Code-as-Policy (CaP) with reference-guided policy learning to produce task objects, configurable state initializers, and manipulation demonstrations.
Given a task prompt, CaP constructs object models and interaction mechanisms alongside control programs that encode geometric computations, object-relative motions, and task-level control flow.
To support fine-grained dexterous control, the engine draws on human--object interaction (HOI) videos and existing 3D HOI data.
The reference-based routes reconstruct or import object assets and hand--object trajectories, retarget the motions to the robot embodiment, and train control policies through reinforcement learning (RL).
The associated objects and learned policies support direct task instantiation and demonstration generation.
These RL policies can also be called by CaP during task execution, with subsequent programmatic actions conditioned on the states they reach.
This composition integrates learned control of hand--object interactions with the geometric and sequential requirements of functional tasks.
3) An Evaluation Agent derives task-specific success criteria from task descriptions and scene information, then generates and tests the corresponding evaluation code.

We further equip CaP with a recursive self-improvement (RSI) mechanism that accumulates and reuses procedural knowledge across tasks.
During task construction, CaP retrieves reusable code and procedural guidance from a shared experience library and iteratively refines generated programs using feedback from simulated execution.
Validated control routines are consolidated into the library, alongside their applicability conditions and lessons from failed attempts.
This mechanism couples within-task debugging with cross-task experience accumulation, allowing subsequent tasks to build on previously established control solutions.
By retaining and adapting this procedural knowledge, \engineName supports efficient benchmark expansion across task objects and configurations.

We benchmark representative policies, including Diffusion Policy~\cite{chi2023diffusionpolicy}, $\pi_{0.5}$~\cite{intelligence2025pi05}, Motus~\cite{bi2025motus}, LingBot-VLA~\cite{wu2026lingbotvla}, Fast-WAM~\cite{yuan2026fastwam}, and OpenWAM~\cite{wang2026openwam}, on \methodName and analyze their success rates across its three task categories.
The results indicate that \methodName remains highly challenging for current policy learning approaches, with substantial room for improvement in reliable task completion.
These findings position \methodName as a testbed for assessing existing policy capabilities, measuring progress, and advancing more general dexterous manipulation.

To summarize, our contributions are fourfold:
\begin{itemize}
    \item We present \methodName, a simulation benchmark with demonstrations and executable task environments for learning and evaluating dexterous manipulation.
    \item We propose \engineName, an automated Data Engine that constructs task environments, demonstrations, and evaluators.
    \item We design a CaP RSI mechanism that supports within-task debugging, cross-task experience accumulation, and efficient benchmark expansion.
    \item We evaluate representative policies and show that \methodName remains highly challenging for existing approaches.
\end{itemize}

%% file: section/02_related.tex
\section{Related Work}
\label{sec:related_work}

\paragraph{Hand--object interaction datasets and reconstruction.}
Hand--object interaction datasets document grasp contacts~\cite{brahmbhatt2019contactdb,brahmbhatt2020contactpose}, hand and object poses~\cite{hampali2020honnotate,chao2021dexycb,kwon2021h2o,liu2022hoi4d,banerjee2025hot3d}, and diverse manipulation activities~\cite{yang2022oakink,fan2023arctic,liu2024taco,fu2025gigahands}.
Hand models~\cite{romero2017mano} and monocular reconstruction methods~\cite{rong2021frankmocap,pavlakos2024hamer,potamias2025wilor,yu2025dynhamr} recover hand geometry and motion.
Complementary methods address object segmentation and reconstruction~\cite{carion2025sam3,sam3dteam2025sam3d,wen2023bundlesdf}, depth and camera estimation~\cite{wang2025moge,huang2025vipe,lin2025depthanything3}, and object pose estimation~\cite{sun2022onepose,nguyen2024gigapose,wen2024foundationpose}, while joint approaches reconstruct interacting hands and objects~\cite{fan2024hold}.
Coherent interaction references require consistent coordinates, scale, and temporal alignment.
Reference-guided RL adapts human motions to robot kinematics and contact dynamics~\cite{li2025maniptrans}.
\engineName adapts 3D HOI data and reconstructed video references to construct tasks and generate demonstrations.

\paragraph{Robotic manipulation benchmarks and policies.}
Manipulation benchmarks establish standardized environments for multi-task learning and reproducible evaluation~\cite{metaworld,rlbench,maniskill,liu2023libero}.
Later benchmarks cover bimanual coordination~\cite{robotwin2}, household activities~\cite{behavior1k,robocasa365}, memory-dependent behavior~\cite{rmbench}, and capability or robustness assessment~\cite{robodojo,ebench,simpler}.
Diffusion Policy models action sequences through conditional denoising~\cite{chi2023diffusionpolicy}.
Vision-language-action models such as $\pi_{0.5}$ and LingBot-VLA integrate visual and linguistic information with action prediction~\cite{intelligence2025pi05,wu2026lingbotvla}.
Motus, Fast-WAM, and OpenWAM connect visual dynamics modeling with action learning~\cite{bi2025motus,yuan2026fastwam,wang2026openwam}.
Evaluating these approaches on dexterous tasks reveals whether their representations and control mechanisms accommodate fine-grained hand--object interactions and reliable functional task completion.

\paragraph{Dexterous manipulation benchmarks.}
Early dexterous benchmarks investigate object reorientation, articulated-object interaction, and bimanual control~\cite{adroit,dexart,chen2022bidexhands}.
Recent suites broaden evaluation to functional tool use, coordinated manipulation, and long-horizon activities~\cite{wang2026dexjoco,yao2026dexverse,bench2dex,handson,bidex100}.
DexJoCo emphasizes functionally grounded task execution~\cite{wang2026dexjoco}, while BiDex-100 evaluates bimanual manipulation across generalization, instruction following, demonstration availability, task horizon, and memory~\cite{bidex100}.
Bench2Dex emphasizes visuo-tactile sensing across hand morphologies~\cite{bench2dex}, while DexVerse supports multiple arm-hand embodiments and visual variation~\cite{yao2026dexverse}.
HandsOn~\cite{handson} provides demonstrations and held-out tasks for evaluating asset transfer and skill composition.
DexMimicGen expands a few human demonstrations into bimanual dexterous trajectory datasets~\cite{jiang2025dexmimicgen}.
\methodName covers sustained in-hand manipulation and independent finger actuation within functional activities.
Its accompanying Data Engine, \engineName, integrates reference-guided policy learning and programmatic control with scene and evaluator generation.
This provides demonstrations and executable environments for policy learning and evaluation under configurable initial states.

%% file: section/03_method.tex
\begingroup
\section{\engineName}
\label{sec:data_engine}

Constructing a simulation benchmark requires successful demonstrations to be paired with reproducible task environments and executable success criteria.
\engineName addresses these coupled requirements through scene construction, manipulation synthesis, and evaluator generation (Fig.~\ref{fig:data_engine}).
The Scene Agent provides the environment and workspace, the Task Agent constructs task objects and generates demonstrations, and the Evaluation Agent specifies how task completion is assessed.
Together, their outputs allow an interaction to serve both as training data and as an executable task that a new policy can attempt from configurable initial states.
We instantiate the Scene, Task, and Evaluation Agents using Codex-Astra.

\begin{figure*}[t]
    \captionsetup{font=small}
    \centering
    \includegraphics[width=1.0\textwidth]{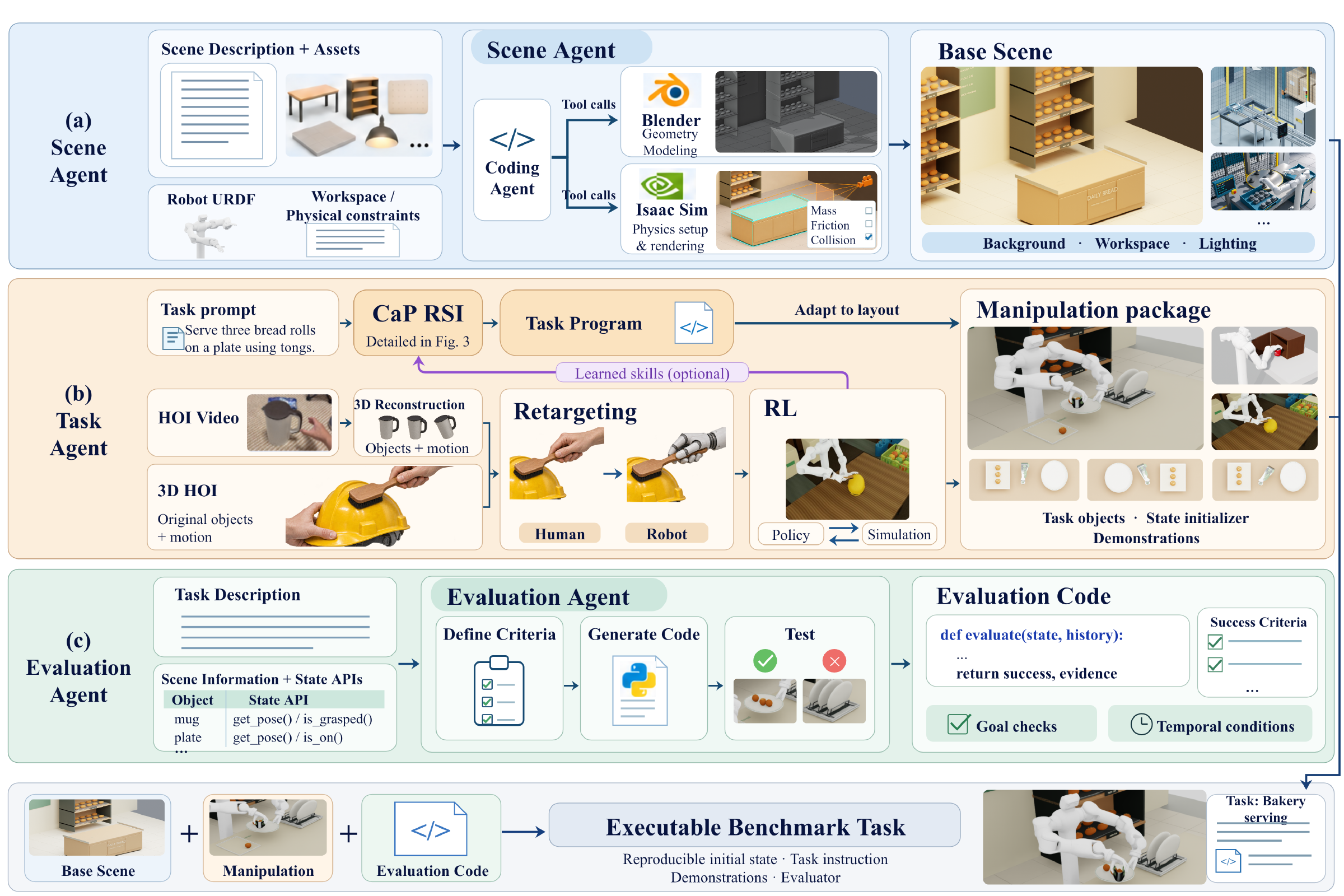}
    \caption{Overview of \engineName. The Scene Agent constructs the background and workspace using modeling and simulation tools. The Task Agent constructs manipulation tasks from language prompts through CaP or from human interaction references through retargeting and RL. Reference-trained policies can also serve as callable skills within CaP programs. Both forms of task construction instantiate task objects and interaction mechanisms within the base scene, define state initializers, and generate demonstrations through simulated execution. The Evaluation Agent translates task requirements and scene information into executable evaluation code. These outputs pair demonstrations for policy learning with executable task environments for policy evaluation.}
    \label{fig:data_engine}
\end{figure*}

\subsection{Scene construction}
\label{sec:scene_construction}
Controlled evaluation of visual generalization requires scene appearance to vary while preserving the manipulation objective.
We therefore construct the background and workspace separately from task objects and their interaction mechanisms.
Given a scene description, available environment assets, and a robot URDF, the Scene Agent generates a base scene subject to the embodiment's geometry and workspace constraints.
It invokes Blender for geometric modeling and Isaac Sim for physics setup and rendering, configuring collision geometry, material properties, and lighting.
Task objects are subsequently incorporated from reconstructed HOI assets, existing 3D interaction data, or task-specific code.
This separation allows a manipulation to be instantiated in different compatible base scenes while retaining its object-level task definition.

\subsection{Task construction}
\label{sec:task_construction}
The Task Agent constructs manipulation tasks from three sources: task prompts, HOI videos, and existing 3D HOI data (Fig.~\ref{fig:data_engine}b).
These sources provide complementary specifications of manipulation.
Language describes the intended activity, while human interaction references capture finger coordination and hand--object motion that are costly to specify through programmatic control alone.
Given a task prompt, Code-as-Policy (CaP)~\cite{liang2023codeaspolicies} generates task objects, interaction mechanisms, a state initializer, and control programs whose execution produces demonstrations.
For HOI videos, the agent reconstructs object assets and hand--object trajectories by combining hand reconstruction~\cite{pavlakos2024hamer,potamias2025wilor}, object segmentation and reconstruction~\cite{carion2025sam3,sam3dteam2025sam3d}, depth estimation~\cite{lin2025depthanything3}, and object pose tracking~\cite{wen2024foundationpose}.
Existing 3D HOI data supplies the object assets and trajectories directly~\cite{liu2024taco,chao2021dexycb}.
Both reference-based routes retarget the motions to the robot embodiment and use reference-guided RL~\cite{li2025maniptrans} to learn control policies under simulated dynamics.
The associated objects and learned policies support direct task instantiation and demonstration generation.
These policies can also serve as reusable skills that CaP invokes within a broader task program, connecting fine-grained hand control to geometric reasoning and task sequencing.
Each source yields a manipulation package containing task objects, a state initializer, and demonstrations.

\begin{figure*}[!t]
    \captionsetup{font=small}
    \centering
    \includegraphics[width=1.0\textwidth]{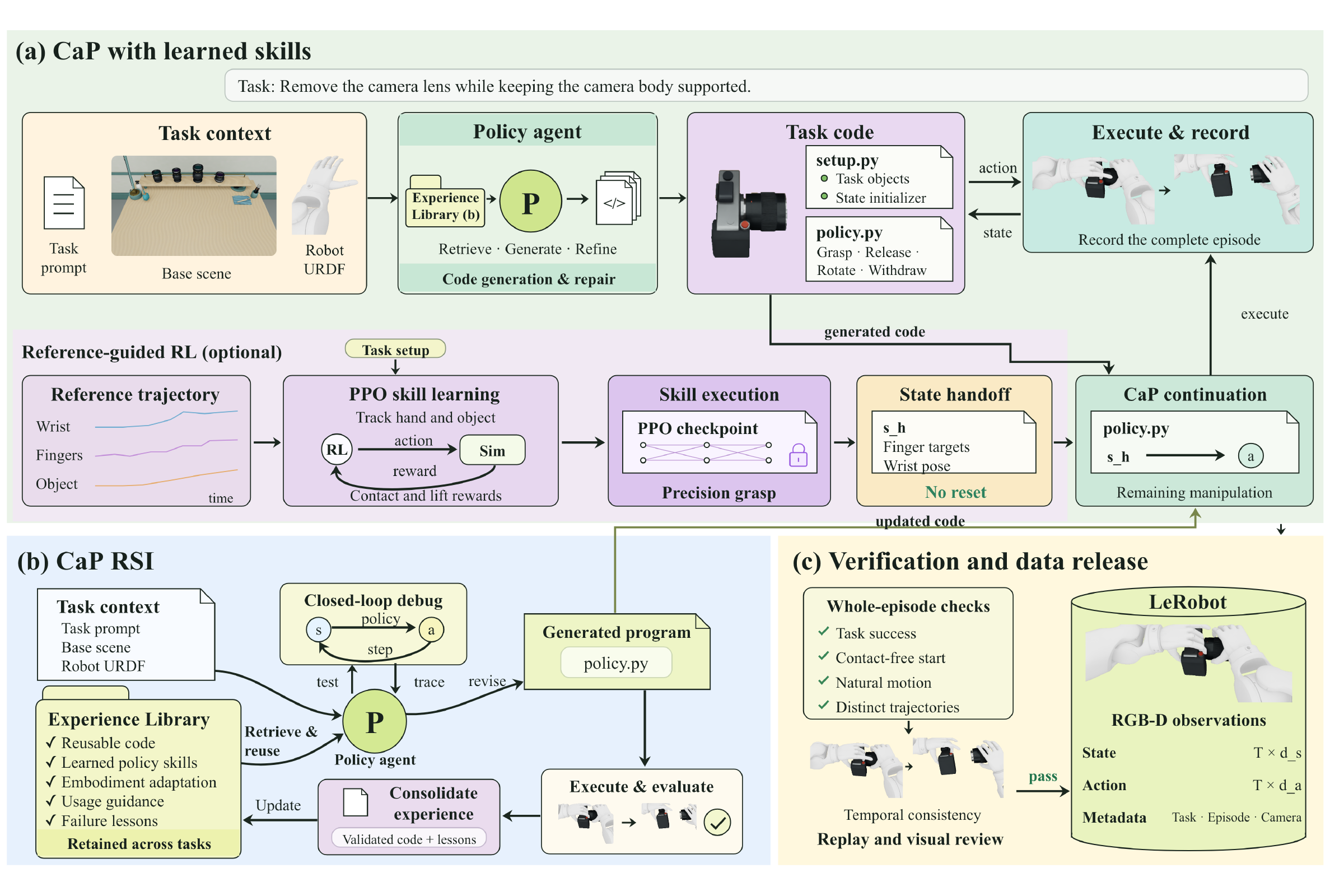}
    \caption{Task construction and experience accumulation. (a) CaP generates task setup code for objects, interaction mechanisms, and state initializers, alongside control code that can invoke reference-guided RL policies. (b) CaP RSI couples closed-loop program debugging with cross-task experience retrieval and consolidation. (c) Episodes are verified for task success and trajectory validity before export as demonstrations for policy learning.}
    \label{fig:cap_rsi}
\end{figure*}

\paragraph{CaP with learned skills.}
Functional tasks couple object-relative motion and action sequencing with dexterous interactions whose contact configurations evolve during execution.
We combine CaP with reference-guided RL to address these complementary control requirements within a single task (Fig.~\ref{fig:cap_rsi}a).
Conditioned on the task prompt, base scene, robot URDF, and retrieved experience, CaP generates setup and control programs.
The setup program instantiates task objects, configures their interaction mechanisms, and defines a state initializer.
The control program queries simulator state to compute geometric relations and sequence actions, invoking learned RL policies when fine-grained contact control is required.
Reference-guided PPO~\cite{schulman2017ppo,li2025maniptrans} combines hand and object tracking with contact and manipulation rewards to adapt retargeted motion to the robot's kinematics and simulated dynamics.
After a learned policy executes, CaP resumes from the achieved simulation state without resetting the environment.
Subsequent actions are conditioned on the observed robot and object states, allowing programmatic continuation to account for deviations from the reference motion.
For example, a learned policy can acquire and adjust a tool grasp, after which CaP uses the attained tool pose to organize alignment and operation relative to a target.
This state-dependent composition embeds learned dexterous behaviors within complete functional interactions, whose simulated executions provide demonstrations.

\paragraph{CaP RSI.}
Benchmark expansion introduces new objects and task configurations, yet many underlying control problems recur.
Reusing their solutions requires retaining both executable routines and the conditions under which they are effective.
We therefore equip CaP with an RSI mechanism that converts task-specific execution feedback into reusable procedural knowledge (Fig.~\ref{fig:cap_rsi}b).
For each new task, the policy agent retrieves relevant code and usage guidance from a shared experience library and generates a candidate program.
It then refines the program through closed-loop debugging, using simulation traces to diagnose failed interactions and revise control decisions.
Following execution and evaluation, validated routines and interfaces to learned RL policies are consolidated into the library, together with applicability conditions, embodiment adaptations, and lessons from unsuccessful attempts.
Subsequent tasks retrieve and adapt this experience to their own contexts.
By coupling within-task debugging with cross-task accumulation, RSI allows benchmark construction to build on established control solutions and reduces repeated implementation and trial-and-error.

\subsection{Evaluator generation and verification}
\label{sec:evaluation_generation}
Policy evaluation must recognize valid executions that differ from the reference demonstrations.
The Evaluation Agent derives success criteria from task descriptions and scene information, then implements rule-based evaluators using simulator state APIs (Fig.~\ref{fig:data_engine}c).
These evaluators check physical states and their temporal history, covering terminal goals and execution requirements such as maintaining support or completing actions in order.
Candidate evaluators are tested on successful, unsuccessful, and boundary cases to identify false positives and false negatives.
They support episode verification before demonstration export (Fig.~\ref{fig:cap_rsi}c) and assessment of new policy rollouts.
The final evaluators undergo human review to confirm consistency with the intended task requirements before being frozen for demonstration generation and policy comparison.

\input{tables/benchmark_comparison}

\section{\methodName}
\label{sec:benchmark}

\methodName comprises 100 tabletop tasks and 9,000 demonstrations across diverse application settings, such as household, industrial, retail, and laboratory environments.
It provides demonstrations for policy learning and executable task environments for evaluating new policy rollouts.
Fig.~\ref{fig:teaser} presents an overview of the benchmark and representative tasks.
To examine how performance changes with the coordination and control demands of task execution, we organize the suite into three categories.
\emph{Basic Manipulation} (25 tasks) covers object relocation and simple articulated-object interactions, such as pick-and-place, drawer translation, and door opening.
\emph{Intermediate Manipulation} (50 tasks) covers tightly coordinated bimanual interactions, geometrically constrained operations, and multi-stage activities of moderate length.
\emph{Advanced Manipulation} (25 tasks) includes sustained in-hand manipulation, fine-grained finger and tool control, precision assembly, and extended multi-stage activities with complex dependencies between operations.

\paragraph{Comparison with existing benchmarks.}
\label{sec:benchmark_comparison}
Gripper-based benchmarks provide established testbeds for manipulation learning and evaluation~\cite{liu2023libero,nasiriany2024robocasa,robotwin2,robodojo}.
DexVerse, Bench2Dex, DexJoCo, and BiDex-100 cover diverse objects and activities, with many tasks organized around structured manipulation sequences~\cite{yao2026dexverse,bench2dex,wang2026dexjoco,bidex100}.
Such task diversity does not necessarily expose the demands of sustained in-hand control and fine-grained finger coordination.
Table~\ref{tab:benchmark_comparison} compares their task and demonstration counts, demonstration generation methods, hand-control requirements, and environmental coverage.
Task counts describe the breadth of the suite, while demonstration counts quantify the trajectories available for policy learning.
For hand control, \emph{in-hand manipulation} requires changing the object--hand configuration through finger motion and contact adjustment.
\emph{Fine-grained finger actuation} involves coordinated control of individual fingers to regulate object contact and motion.
\emph{In-grasp tool actuation} requires operating a mechanism while maintaining a grasp, such as pressing a trigger while holding and aiming a tool.
\methodName captures these demands through sustained behaviors such as pen spinning, where successive finger-contact transfers must preserve control of the object throughout the motion.
These tasks expose whether policies can continuously regulate contact and object motion across changing finger configurations.

Environmental coverage distinguishes \emph{multi-domain tasks}, which span application settings beyond the household, from \emph{visual variation}, which changes backgrounds, textures, lighting, or viewpoints around a task.
\emph{Dynamic workspaces} introduce externally driven motion, such as conveyor transport or rotary workstations, requiring manipulation to remain coordinated with a changing physical environment.
\methodName combines all three forms of coverage to examine dexterous performance across task contexts, visual conditions, and environmental motion.

The demonstration-generation dimension distinguishes human teleoperation, scripted collection, and automated policy generation.
The compared dexterous suites obtain their demonstration data through teleoperation~\cite{yao2026dexverse,bench2dex,wang2026dexjoco,bidex100,handson}.
In \methodName, CaP and reference-guided RL provide complementary mechanisms for generating demonstrations.
Through \emph{RL-based complex manipulation}, \methodName uses learned policies to generate demonstrations of advanced dexterous behaviors, such as sustained pen spinning.
This behavior requires successive transfers of finger contact and continuous regulation of object motion.
Relative to grasp repositioning and discrete finger actuation in HandsOn~\cite{handson}, it provides a more demanding test of sustained hand--object coordination.
\methodName includes these advanced behaviors alongside dynamic-workspace tasks, exposing challenges in both contact control and synchronization with externally driven motion.

\paragraph{Learning and evaluation.}
\label{sec:benchmark_resources}
\methodName provides demonstrations for policy learning and executable task environments for evaluating learned policies.
Variations in object configurations, backgrounds, materials, and lighting support assessment across diverse spatial and visual conditions.
Task-specific evaluators assess terminal goals and temporal requirements throughout execution.
These resources enable researchers to characterize the limitations of current policies, assess their generalization across task configurations and visual conditions, and evaluate their ability to complete functional tasks requiring fine-grained hand control.

\par
\endgroup

%% file: tables/benchmark_comparison.tex
\begin{table*}[!tb]
    \captionsetup{font=small}
    \arrayrulecolor{black}
    \centering
    \caption{Comparison of benchmarks across different dimensions.}
    \label{tab:benchmark_comparison}
    \begingroup
    \newcommand{\benchyes}{\ensuremath{\checkmark}}
    \newcommand{\benchno}{\ensuremath{\times}}
    \setlength{\tabcolsep}{3pt}
    \renewcommand{\arraystretch}{1.24}
    \fontsize{7}{8.5}\selectfont
    \resizebox{\textwidth}{!}{%
    \begin{tabular}{@{}lrrcccccccc@{}}
        \toprule
        Benchmark & Tasks & Demos & Demonstration generation &
        \shortstack{In-hand\\manipulation} &
        \shortstack{Fine-grained\\finger\\actuation} &
        \shortstack{In-grasp\\tool\\actuation} &
        \shortstack{Multi-domain\\tasks} &
        \shortstack{Visual\\variation} &
        \shortstack{Dynamic\\workspaces} &
        \shortstack{RL-based\\complex\\manipulation} \\
        \midrule
        LIBERO~\cite{liu2023libero} & 130 & 6,500 & Teleoperation & --- & --- & \benchno & \benchno & \benchno & \benchno & \benchno \\
        RoboCasa~\cite{nasiriany2024robocasa} & 100 & 100K+ & Teleoperation & --- & --- & \benchno & \benchno & \benchyes & \benchno & \benchno \\
        RoboTwin 2.0~\cite{robotwin2} & 50 & 100K+ & Programmatic generation & --- & --- & \benchno & \benchno & \benchyes & \benchno & \benchno \\
        RoboDojo~\cite{robodojo} & 42 & 3,500 & Teleoperation + programmatic generation & --- & --- & \benchno & \benchyes & \benchyes & \benchyes & \benchno \\
        \midrule
        DexJoCo~\cite{wang2026dexjoco} & 11 & 1,100 & Teleoperation & \benchno & \benchyes & \benchyes & \benchno & \benchyes & \benchno & \benchno \\
        BiDex-100~\cite{bidex100} & 106 & 8,080 & Teleoperation & \benchno & \benchno & \benchyes & \benchyes & \benchyes & \benchno & \benchno \\
        Bench2Dex~\cite{bench2dex} & 26 & $\sim$1,300 & Teleoperation & \benchno & \benchyes & \benchno & \benchno & \benchyes & \benchno & \benchno \\
        HandsOn~\cite{handson} & 50+16 & 18,000 & Teleoperation & \benchyes & \benchyes & \benchyes & \benchyes & \benchyes & \benchno & \benchno \\
        DexVerse~\cite{yao2026dexverse} & 100 & 3,180 & Teleoperation & \benchno & \benchno & \benchyes & \benchyes & \benchyes & \benchno & \benchno \\
        \midrule
        \rowcolor[rgb]{0.93,0.96,1.0}
        \methodName & 100 & 9,000 & CaP+Reference-guided RL & \benchyes & \benchyes & \benchyes & \benchyes & \benchyes & \benchyes & \benchyes \\
        \bottomrule
    \end{tabular}%
    }
    \endgroup
    \arrayrulecolor{black}
\end{table*}

%% file: section/04_experiments.tex
\section{Experiments and Analysis}
\label{sec:experiments}

\begin{table}[t]
\centering
\caption{Overall policy performance on \methodName.}
\label{tab:exp:performance}
\small
\setlength{\tabcolsep}{2.5pt}
\renewcommand{\arraystretch}{1.12}
\resizebox{0.88\linewidth}{!}{%
\begin{tabularx}{\linewidth}{@{}>{\raggedright\arraybackslash}p{.26\linewidth}
>{\hsize=1.20\hsize\linewidth=\hsize\centering\arraybackslash}X
>{\hsize=.65\hsize\linewidth=\hsize\centering\arraybackslash}X
>{\hsize=.95\hsize\linewidth=\hsize\centering\arraybackslash}X
>{\hsize=1.20\hsize\linewidth=\hsize\centering\arraybackslash}X@{}}
\toprule
\textbf{Policy} & \shortstack{\textbf{Successes /}\\\textbf{Episodes}} & \shortstack{\textbf{SR}\\\textbf{(\%)}} & \shortstack{\textbf{Task}\\\textbf{coverage}} & \shortstack{\textbf{Tasks solved}\\\textbf{on all seeds}} \\
\midrule
Fast-WAM & 17/300 & 5.67 & 7 & 5 \\
$\pi_{0.5}$ & 30/300 & 10.00 & 14 & 6 \\
OpenWAM & 45/300 & 15.00 & 17 & 12 \\
LingBot-VLA & 20/300 & 6.67 & 9 & 4 \\
Diffusion Policy & 14/300 & 4.67 & 8 & 2 \\
Motus & 24/300 & 8.00 & 11 & 6 \\
\bottomrule
\end{tabularx}%
}
\end{table}

\begin{figure}[t]
\centering
\includegraphics[width=1.0\textwidth]{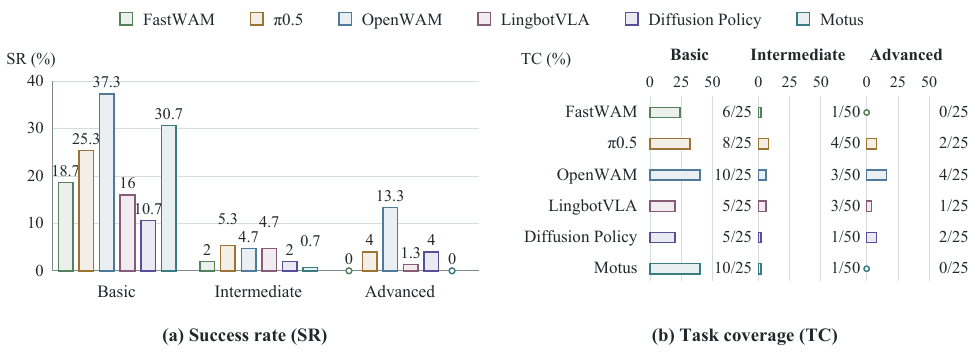}
\caption{Success rate (a) and task coverage (b) across Basic, Intermediate, and Advanced Manipulation.}
\label{fig:exp:performance}
\end{figure}

We benchmark six representative policies on \methodName: Diffusion Policy~\cite{chi2023diffusionpolicy}, $\pi_{0.5}$~\cite{intelligence2025pi05}, Motus~\cite{bi2025motus}, LingBot-VLA~\cite{wu2026lingbotvla}, Fast-WAM~\cite{yuan2026fastwam}, and OpenWAM~\cite{wang2026openwam}.
All policies are evaluated in Isaac Sim using checkpoints obtained after 10 training epochs.
Each policy is evaluated on every task with three evaluation seeds, yielding 300 episodes per policy.
Evaluation seeds, task-specific success criteria, and execution time budgets are held consistent across policies.
We record the first success time of each episode while continuing execution until its prescribed time limit.
Success rate (SR) measures the percentage of episodes satisfying the task-specific success criteria.
Task coverage (TC) counts tasks successfully completed under at least one of the three evaluation seeds.
We also report the number of tasks solved on all seeds, requiring successful completion under each of the three evaluation seeds.
We report overall performance and results for Basic, Intermediate, and Advanced Manipulation.

Task categories reflect coordination and control demands, including grasp reconfiguration, geometric constraints, and operational dependencies.
Basic Manipulation covers transport and placement with a fixed grasp, pushing, coarse reorientation under external support, and simple articulated-object opening and closing.
Intermediate Manipulation covers tightly coordinated bimanual actions, object-relative geometric constraints, and moderately long multi-stage activities, such as object stabilization during basic tool use or a single handover.
Advanced Manipulation encompasses sustained in-hand manipulation and successive support transfers, fine-grained finger or tool control, precision assembly, and extended multi-stage activities with complex operational dependencies.

\paragraph{Task performance.}
Current policies remain limited in both task completion and coverage on \methodName (Table~\ref{tab:exp:performance}).
OpenWAM achieves the highest SR of 15.00\%, with 45 successful episodes out of 300, but covers only 17 of the 100 tasks.
Of these, 12 tasks are completed successfully under all three evaluation seeds.
Across all six policies, the union of successfully completed tasks reaches 31, leaving 69 tasks without a successful episode under the evaluated conditions.
The relationship between SR and coverage also differs across policies.
Fast-WAM achieves a higher SR than Diffusion Policy (5.67\% versus 4.67\%) but covers fewer tasks (seven versus eight).
Five of Fast-WAM's seven covered tasks are completed successfully under all three seeds, compared with two of Diffusion Policy's eight.
Higher SR may therefore reflect more repeated successes within a smaller covered subset, rather than broader task coverage.

Performance varies substantially across task categories (Fig.~\ref{fig:exp:performance}a).
OpenWAM leads on Basic and Advanced Manipulation with SRs of 37.3\% and 13.3\%, respectively.
Intermediate SR remains below 6\% for every policy, with $\pi_{0.5}$ achieving 5.3\%, slightly above OpenWAM and LingBot-VLA at 4.7\%.
OpenWAM's aggregate advantage over $\pi_{0.5}$ therefore comes from Basic and Advanced tasks.
Motus ranks third overall, but achieves 30.7\% SR on Basic tasks, only 0.7\% on Intermediate tasks, and no successful Advanced episodes.
Conversely, Diffusion Policy has the lowest overall SR but achieves 4.0\% on Advanced tasks, where Fast-WAM and Motus record no successful episodes.
These differences show that strong performance in one category need not extend to other manipulation requirements, and that aggregate rankings can conceal category-specific strengths and limitations. Category-level TC reveals how broadly successful execution extends within each task category (Fig.~\ref{fig:exp:performance}b).
OpenWAM and Motus each cover ten of the 25 Basic tasks, despite their different SRs of 37.3\% and 30.7\%.
The difference reflects more successful executions for OpenWAM without a larger number of distinct tasks solved.
Intermediate coverage remains particularly limited: $\pi_{0.5}$ covers four of the 50 tasks, while OpenWAM and LingBot-VLA each cover three.
Even the highest Intermediate TC therefore reaches only 8\% of the category.
On Advanced Manipulation, OpenWAM covers four of the 25 tasks, compared with two each for $\pi_{0.5}$ and Diffusion Policy and one for LingBot-VLA.
Success on Intermediate and Advanced Manipulation thus remains restricted to a small fraction of each category, even for the strongest evaluated policies.

\paragraph{Success over execution time.}

\begin{figure}[t]
\centering
\includegraphics[width=1.0\textwidth]{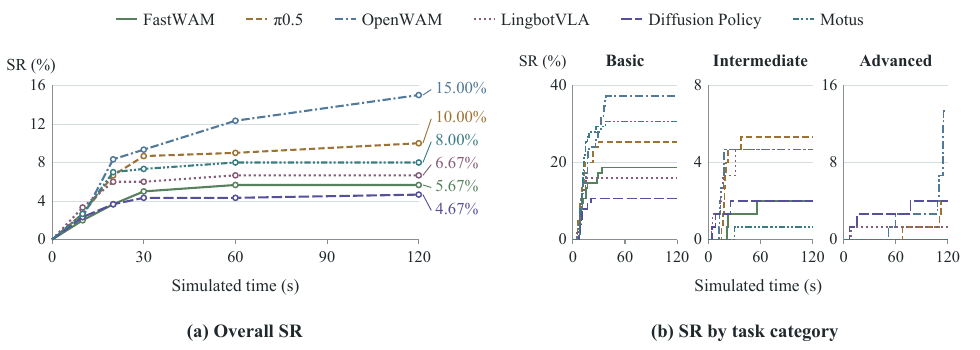}
\caption{Cumulative success rate over simulated execution time, shown overall (a) and by task category (b).}
\label{fig:exp:time}
\end{figure}

Fig.~\ref{fig:exp:time}a reports cumulative SR over simulated execution time, using the first success time of each episode.
The ordering of policies changes with the evaluation cutoff.
LingBot-VLA leads at 10~s, whereas OpenWAM leads by 20~s and $\pi_{0.5}$ overtakes Motus by 30~s.
Later completions distinguish the policies.
Between 60 and 120~s, OpenWAM improves from 12.33\% to 15.00\% SR, while $\pi_{0.5}$ increases from 9.00\% to 10.00\%.
Early success rates do not necessarily predict the final ranking under the prescribed task-specific time budgets. The category-level curves identify where these later gains originate (Fig.~\ref{fig:exp:time}b).
All recorded first successes on Basic tasks occur within 40~s, while Intermediate curves plateau by 60~s at consistently low SRs.
Every additional completion after 60~s comes from Advanced Manipulation.
Eight of OpenWAM's ten successful Advanced episodes and all three successful Advanced episodes of $\pi_{0.5}$ reach success after 60~s.
Diffusion Policy records an additional Advanced success beyond this cutoff.
A 60~s cutoff would therefore exclude a substantial fraction of the observed Advanced completions while retaining all recorded Basic and Intermediate completions.
No additional first successes are observed after 120~s within the prescribed time budgets, which extend up to 600~s.

%% file: section/05_conclusion.tex
\section{Conclusion}
\label{sec:conclusion}

We presented \methodName, a tabletop simulation benchmark with demonstrations, configurable initial states, and executable environments for policy learning and reproducible evaluation of dexterous manipulation.
Tasks cover sustained in-hand manipulation and independent finger actuation within functional activities.
\engineName automates scene construction, manipulation synthesis, and task-specific evaluator generation.
It integrates Code-as-Policy and reference-guided reinforcement learning, connecting geometric reasoning and task sequencing with learned dexterous control.
Recursive self-improvement couples within-task debugging with cross-task reuse of validated code and procedural experience, supporting efficient benchmark expansion.
Policy evaluation indicates \methodName remains highly challenging.
These resources support translating fine-grained hand control into reliable task completion across spatial configurations.
Future work will target larger-scale benchmarks integrating dexterous manipulation with locomotion.

%% file: tables/task_list.tex
\begingroup
\nolinenumbers
\small
\setlength{\tabcolsep}{6pt}
\setlength{\LTleft}{0pt}
\setlength{\LTright}{\fill}
\setlength{\LTpre}{5pt}
\setlength{\LTpost}{0pt}
\setlength{\LTcapwidth}{\textwidth}
\renewcommand{\arraystretch}{1.06}
\definecolor{TaskListHeader}{RGB}{240,244,248}
\definecolor{TaskListDivider}{RGB}{212,219,227}
\definecolor{TaskListNumber}{RGB}{94,105,118}
\newlength{\TaskNameWidth}
\newlength{\TaskImageWidth}
\newlength{\TaskDescriptionWidth}
\setlength{\TaskNameWidth}{0.19\textwidth}
\setlength{\TaskImageWidth}{0.33\textwidth}
\setlength{\TaskDescriptionWidth}{\dimexpr\textwidth-\TaskNameWidth-\TaskImageWidth-24pt\relax}
\newcount\TaskDisplayRow
\TaskDisplayRow=0
\newcommand{\TaskEntry}[4]{%
  {\footnotesize\color{TaskListNumber}\ifnum\TaskDisplayRow<9 0\fi\number\numexpr\TaskDisplayRow+1\relax}\par\vspace{4pt}\textbf{#2} &
  #4 &
  #3 \\
  \noalign{%
    \global\advance\TaskDisplayRow by1
    \ifnum\TaskDisplayRow<100\relax
      \vskip2pt
      \ifnum\numexpr\TaskDisplayRow/5*5\relax=\TaskDisplayRow\relax\else
        {\color{TaskListDivider}\hrule height0.3pt}%
      \fi
      \vskip2pt
    \fi
  }%
}
\newcommand{\TaskHeaderRow}{%
  \multicolumn{3}{@{}l@{}}{%
    \begingroup\setlength{\fboxsep}{0pt}%
    \colorbox{TaskListHeader}{%
      \parbox[c][15pt][c]{\textwidth}{\noindent%
        \makebox[\TaskNameWidth][l]{\textbf{Task Name}}%
        \hspace{12pt}%
        \makebox[\TaskDescriptionWidth][l]{\textbf{Task Description}}%
        \hspace{12pt}%
        \makebox[\TaskImageWidth][c]{\textbf{Task Preview}}%
      }%
    }\endgroup%
  }\\
}
\captionsetup{font=small,labelfont=bf,justification=raggedright,singlelinecheck=false}
\begin{longtable}{@{}>{\raggedright\arraybackslash}m{\TaskNameWidth}>{\raggedright\arraybackslash}m{\TaskDescriptionWidth}>{\centering\arraybackslash}m{\TaskImageWidth}@{}}
\caption{Task catalog of \methodName.}\label{tab:supp:task-profiles}\\
\toprule
\TaskHeaderRow
\midrule
\endfirsthead
\caption[]{Task catalog of \methodName.}\\
\toprule
\TaskHeaderRow
\midrule
\endhead
\bottomrule
\endfoot
\bottomrule
\endlastfoot
\TaskEntry{01}{Camera Lens Removal}{\includegraphics[width=\dimexpr\linewidth-6pt\relax]{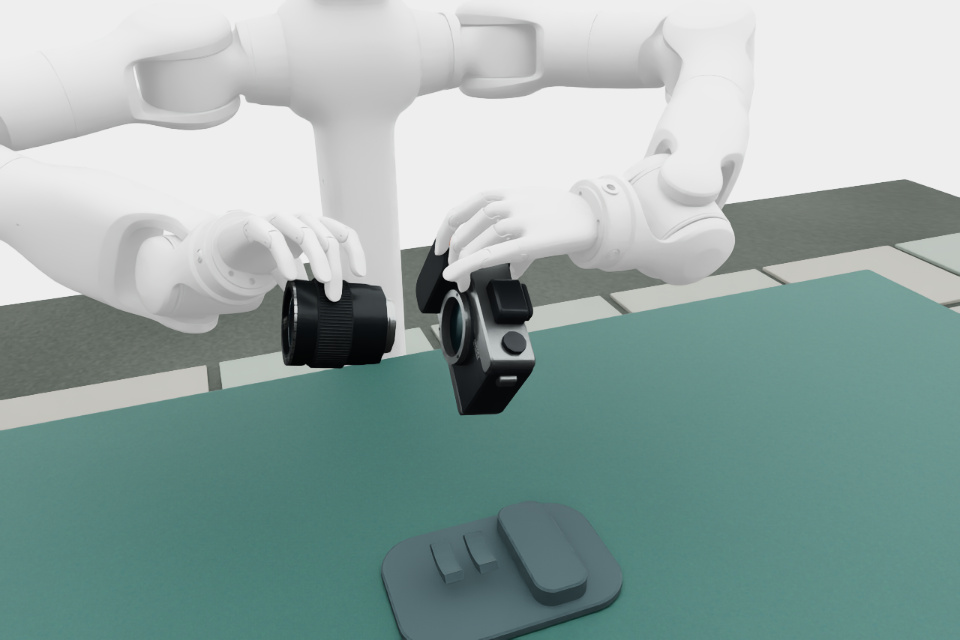}}{Lift the camera with both hands. Hold the body and press the lens-release button with the left hand while grasping the lens with the right. Rotate the body and lens relative to each other, pull them apart along the optical axis, and hold both steady.}
\TaskEntry{02}{Rotary Machine Tending}{\includegraphics[width=\dimexpr\linewidth-6pt\relax]{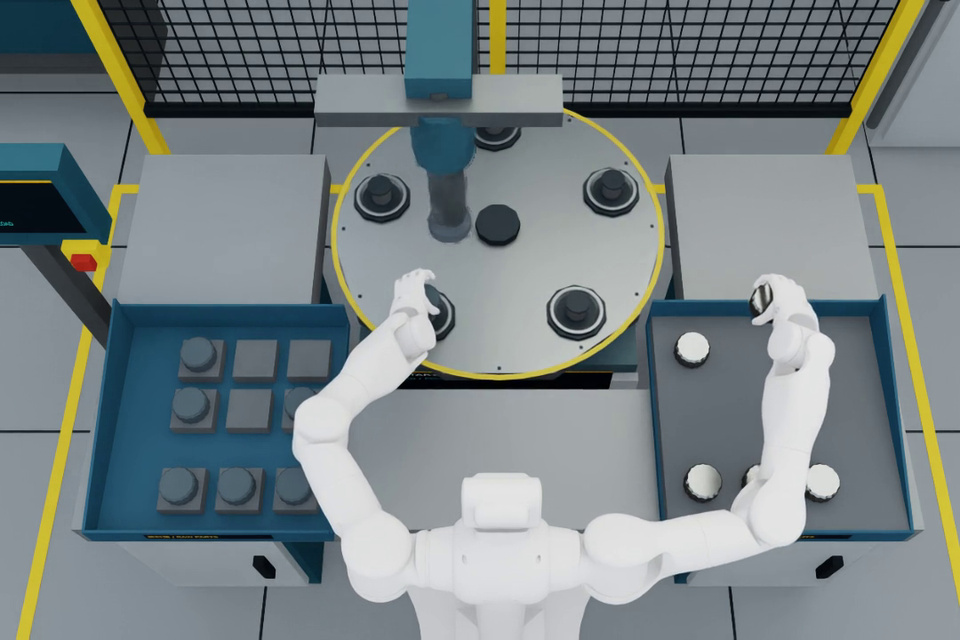}}{Place metal blanks on the rotating table with the left hand. After polishing, transfer the finished workpieces to the output bin with the right hand.}
\TaskEntry{03}{Helmet Shell Brushing}{\includegraphics[width=\dimexpr\linewidth-6pt\relax]{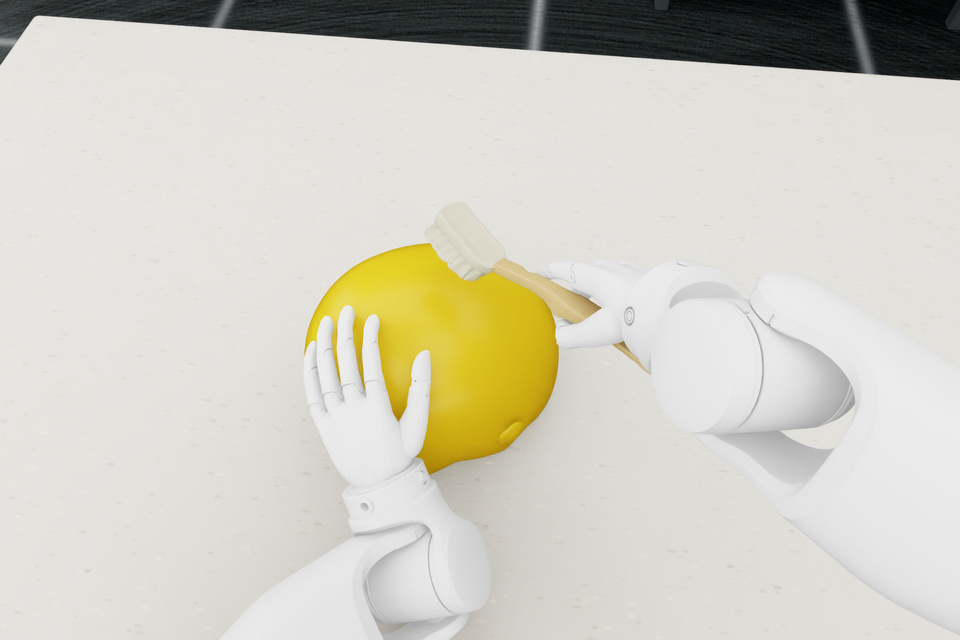}}{Hold the helmet steady with the left hand. Pick up the brush with the right hand and brush the outer shell back and forth.}
\TaskEntry{04}{Valve Unit Transfer}{\includegraphics[width=\dimexpr\linewidth-6pt\relax]{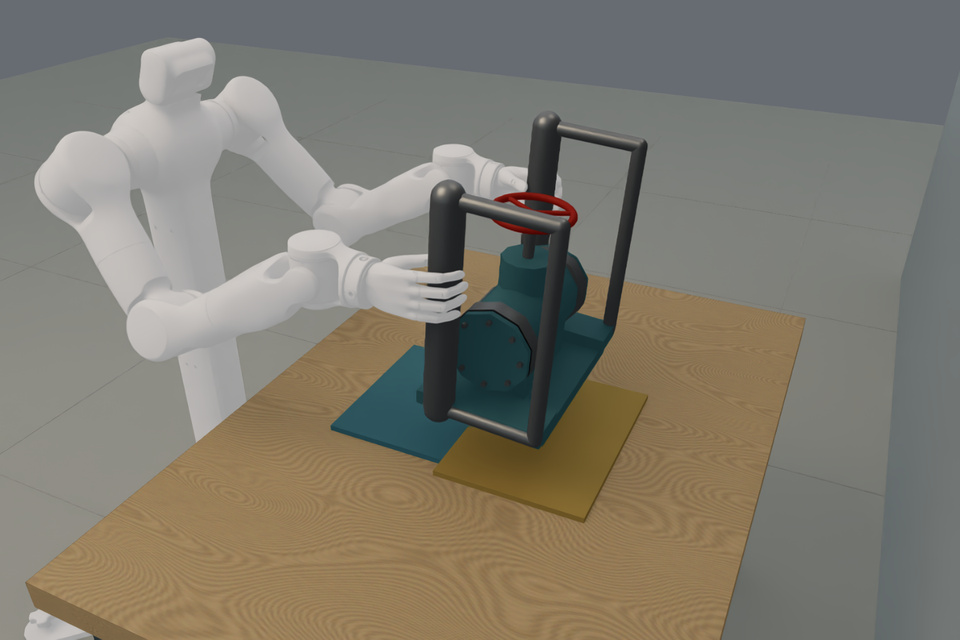}}{Grasp the valve unit's side handles with both hands. Lift it from the front pad, move it to the rear target pad, and set it down securely. Release both handles and withdraw both hands.}
\TaskEntry{05}{Powered Screw Fastening}{\includegraphics[width=\dimexpr\linewidth-6pt\relax]{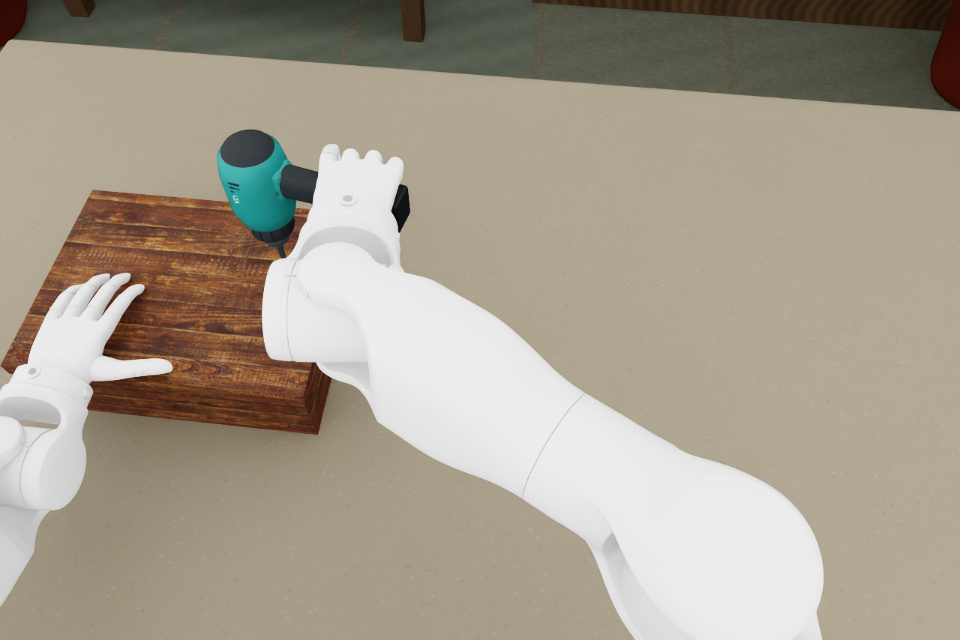}}{Hold the wooden box lid down with the left hand. Pick up the electric screwdriver with the right hand and align it with the preinstalled screw. Press the trigger to tighten the screw and secure the lid, then release the trigger and lift the bit clear.}
\TaskEntry{06}{Retail Scanning and Bagging}{\includegraphics[width=\dimexpr\linewidth-6pt\relax]{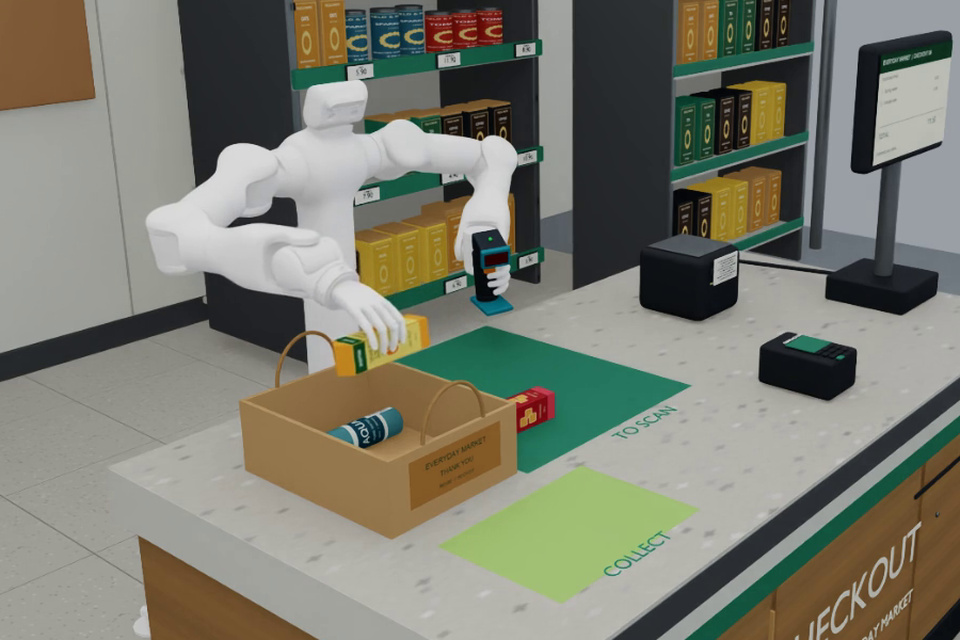}}{Pick up the scanner with the left hand. Use the right hand to pick up the water bottle, orange juice, and biscuit box in sequence. Scan each item and place it in the paper bag, then return the scanner.}
\TaskEntry{07}{Manual Ratchet Fastening}{\includegraphics[width=\dimexpr\linewidth-6pt\relax]{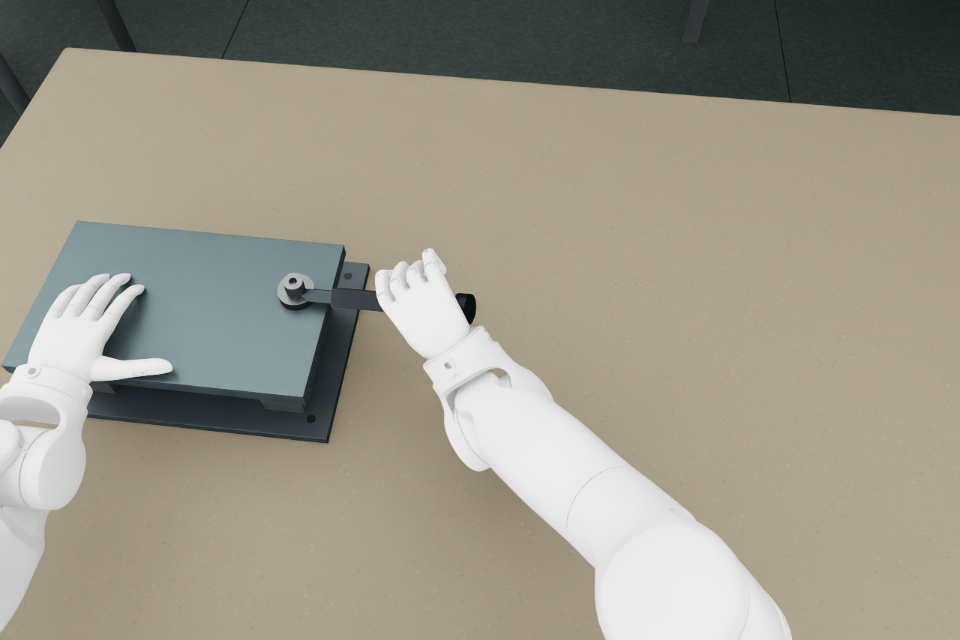}}{Support the flange with the left hand. Pick up the manual ratchet with the right hand and fit its socket over the nut. Tighten the nut with repeated clockwise strokes and counterclockwise returns, then lift the socket clear.}
\TaskEntry{08}{Flow Valve Turning}{\includegraphics[width=\dimexpr\linewidth-6pt\relax]{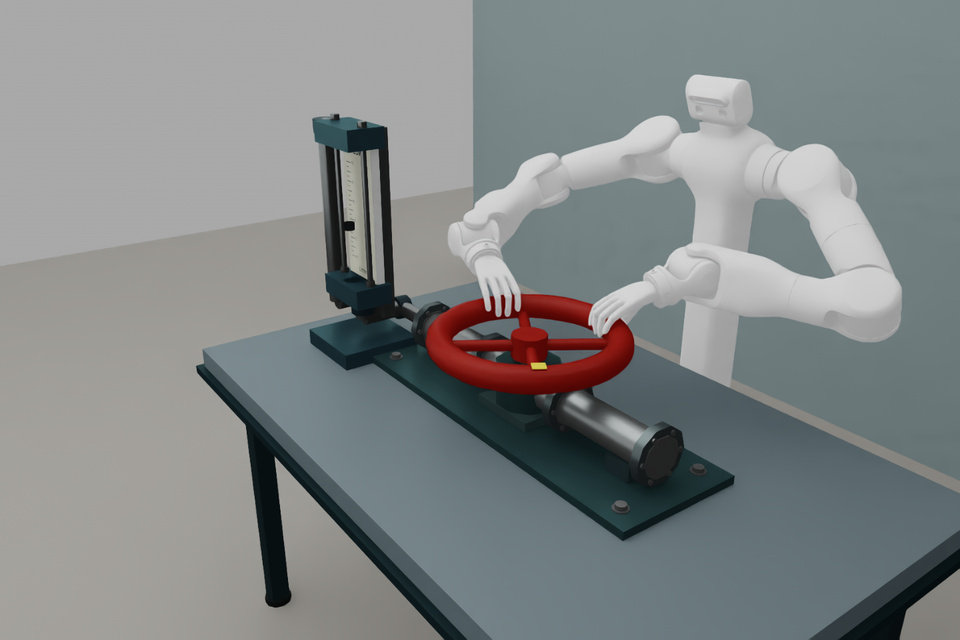}}{Grasp the flow control station's horizontal handwheel with both hands. Turn it approximately half a revolution, alternating rotation and regrasping.}
\TaskEntry{09}{Cola Retrieval from a Cabinet}{\includegraphics[width=\dimexpr\linewidth-6pt\relax]{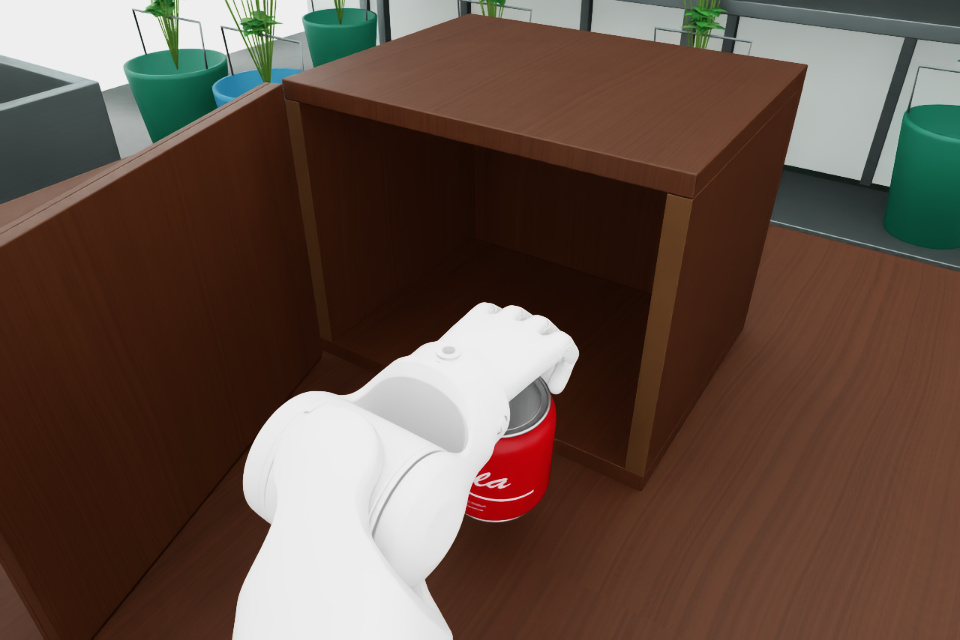}}{Open the cabinet door with the left hand and hold it open. Take the cola can with the right hand and place it on the tabletop to the front right of the cabinet.}
\TaskEntry{10}{Spatula Scooping from a Pan}{\includegraphics[width=\dimexpr\linewidth-6pt\relax]{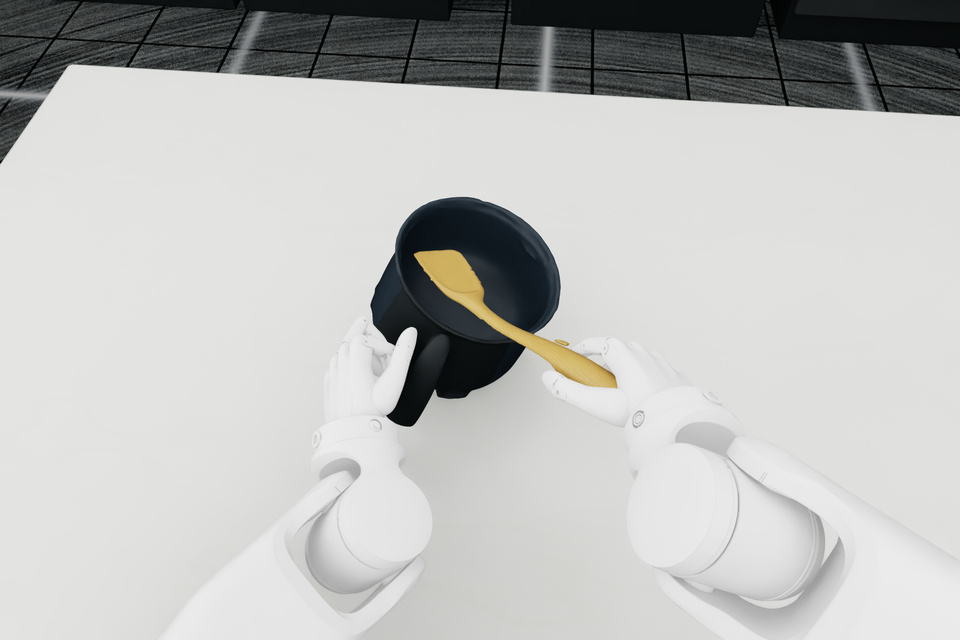}}{Hold the frying pan steady with the left hand. Pick up the wooden spatula with the right hand, insert it into the pan, and lift it out in a scooping motion.}
\TaskEntry{11}{Nut Threading in Midair}{\includegraphics[width=\dimexpr\linewidth-6pt\relax]{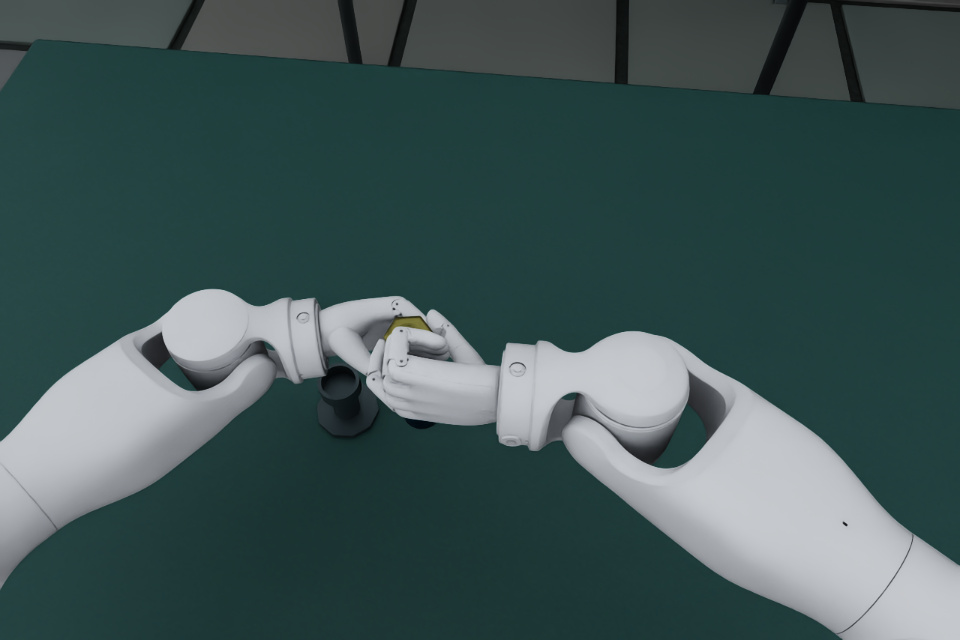}}{Grasp the bolt with the left hand and the nut with the right. Lift and align them, then alternate regrasping and relative rotation to thread the nut through at least 8 full turns until it reaches the shoulder.}
\TaskEntry{12}{Kettle-to-Tray Pouring}{\includegraphics[width=\dimexpr\linewidth-6pt\relax]{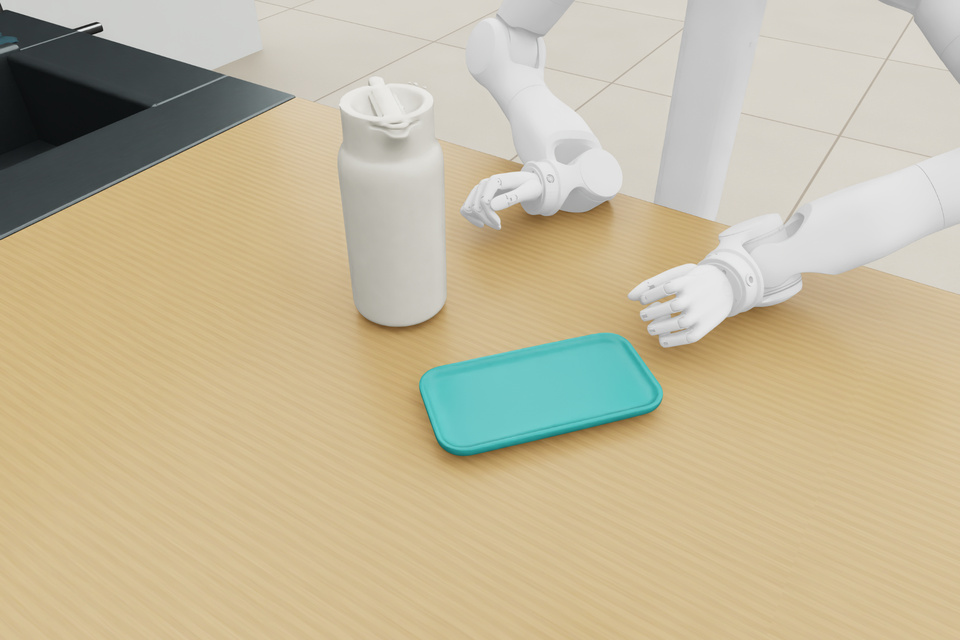}}{Hold the receiving tray steady with the left hand. Pick up the kettle with the right hand and tilt it toward the tray in a pouring motion.}
\TaskEntry{13}{Powered Ratchet Fastening}{\includegraphics[width=\dimexpr\linewidth-6pt\relax]{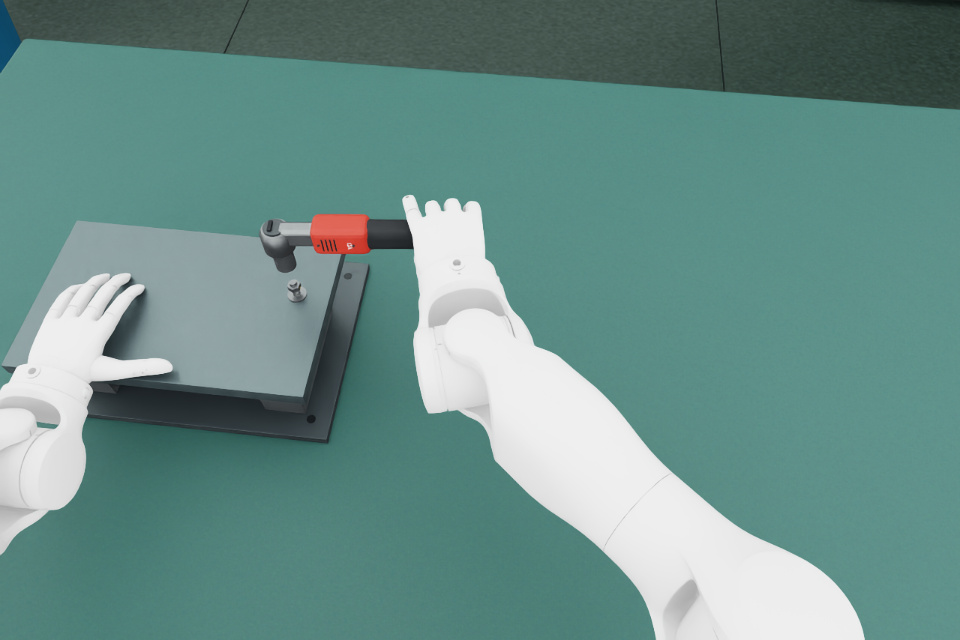}}{Support the flange with the left hand. Pick up the powered ratchet with the right hand and fit its socket over the nut. Press the trigger to tighten the nut, then release the trigger and withdraw the tool.}
\TaskEntry{14}{Soap Application on a Wooden Tray}{\includegraphics[width=\dimexpr\linewidth-6pt\relax]{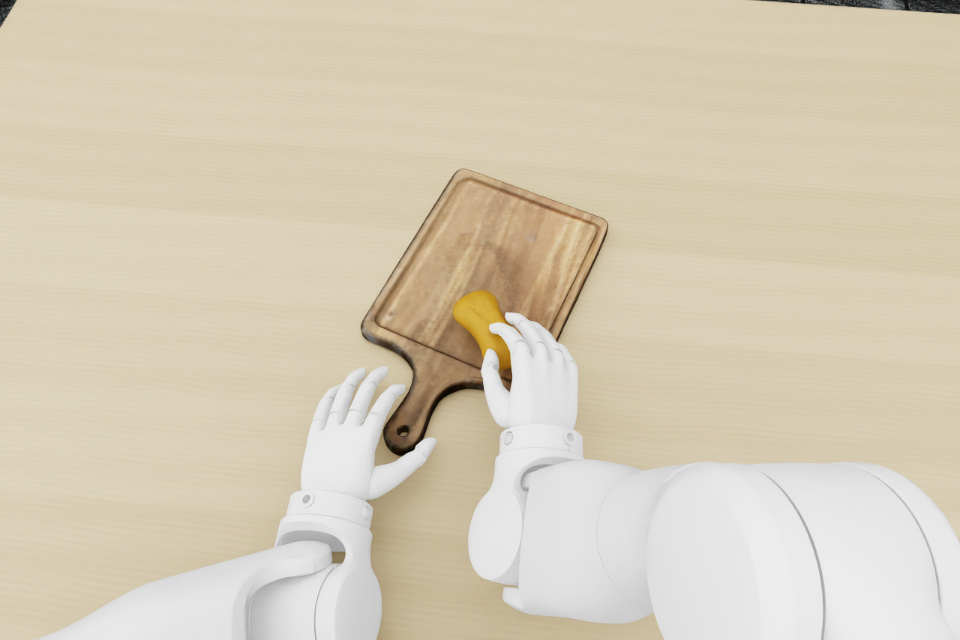}}{Hold the handled wooden tray steady with the left hand. Pick up the soap with the right hand and rub it over the tray.}
\TaskEntry{15}{Plug Insertion in Midair}{\includegraphics[width=\dimexpr\linewidth-6pt\relax]{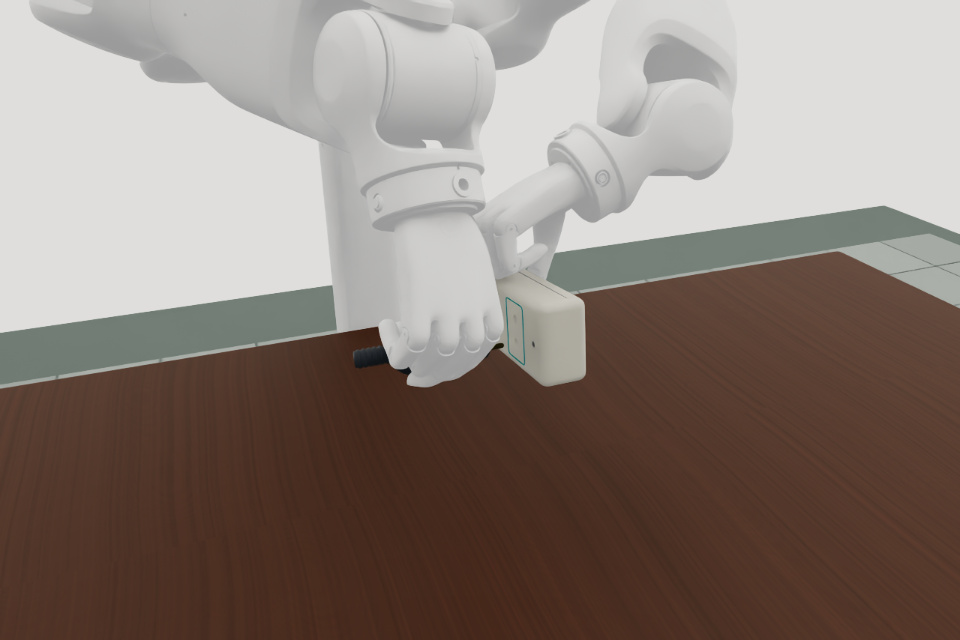}}{Pick up the power strip with the left hand and the two-pin plug with the right. Align the plug with the designated socket. Move both hands toward each other to seat the plug, then hold the connection steady in midair for 1 second.}
\TaskEntry{16}{Crate Pushing}{\includegraphics[width=\dimexpr\linewidth-6pt\relax]{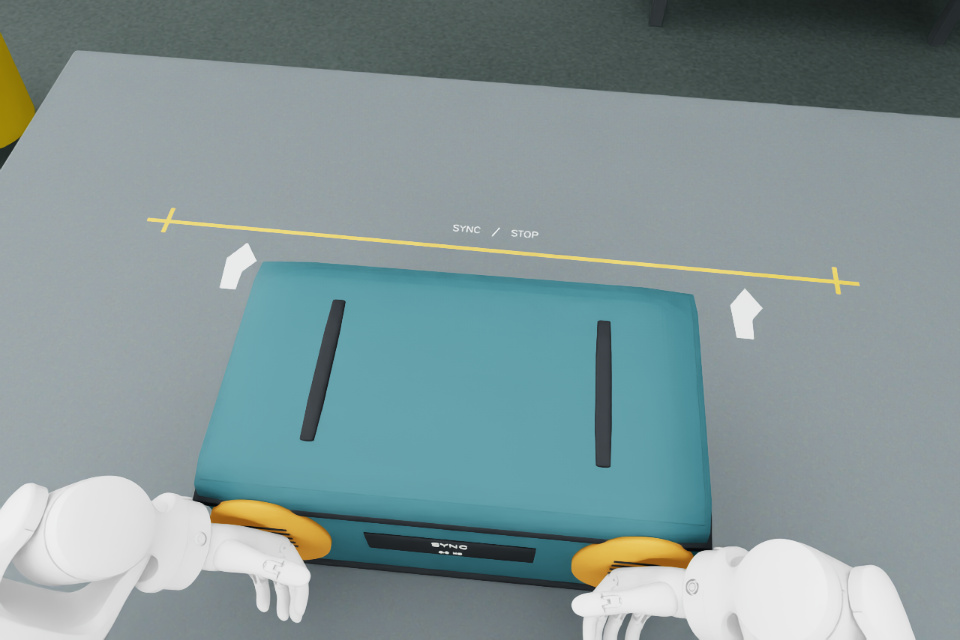}}{Place the backs of both hands against the crate's rear pads. Push with both hands together to move the crate straight across the target line, keeping it supported by the table.}
\TaskEntry{17}{Toy Disassembly and Reassembly in Midair}{\includegraphics[width=\dimexpr\linewidth-6pt\relax]{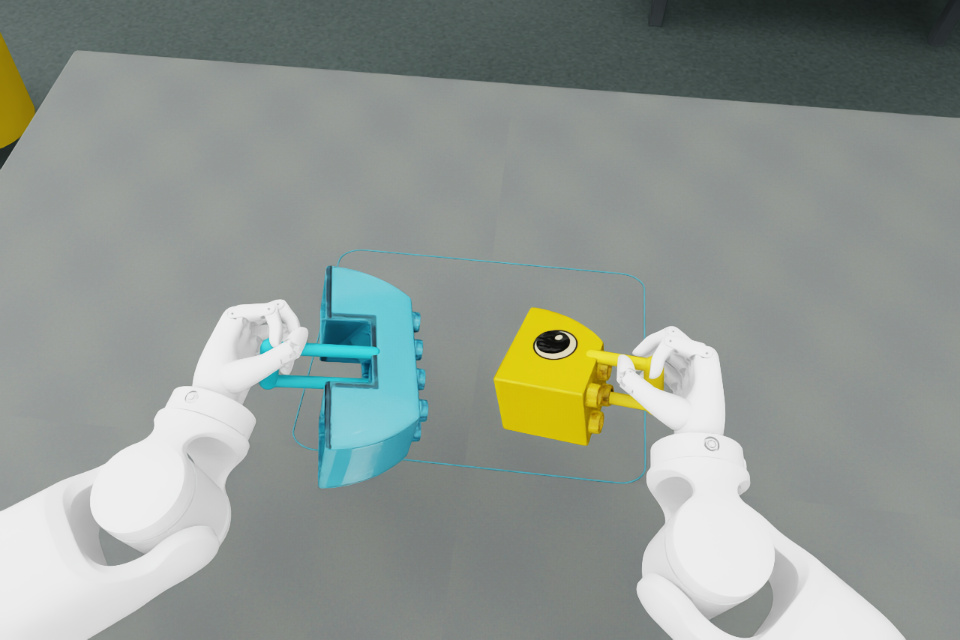}}{Grasp the base with the left hand and the head with the right. Lift the toy and separate the parts. Align and press them together in midair, then place the reassembled toy inside the target outline.}
\TaskEntry{18}{Bowl Emptying}{\includegraphics[width=\dimexpr\linewidth-6pt\relax]{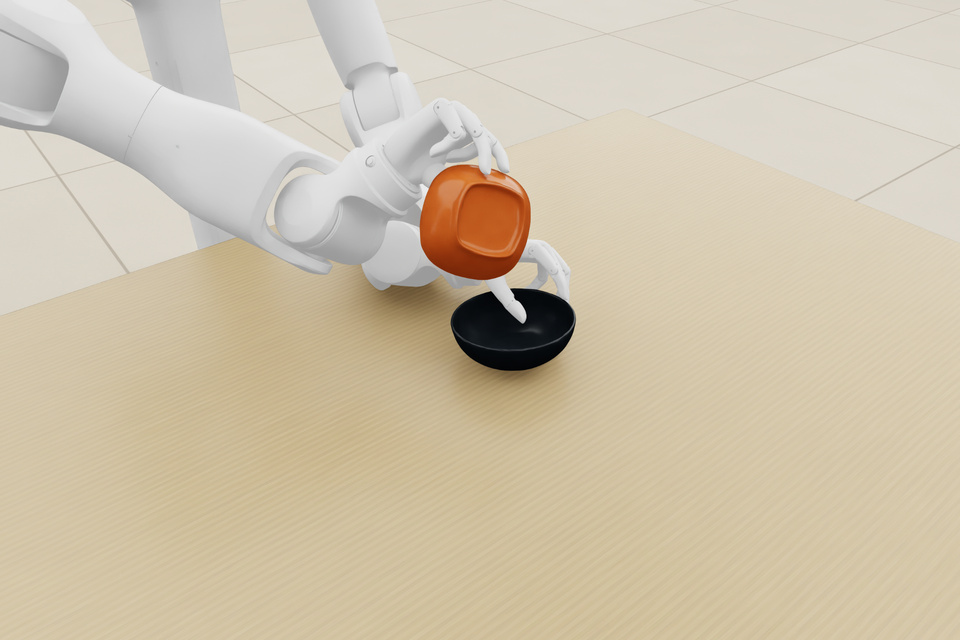}}{Hold the black bowl steady with the left hand. Pick up the orange bowl with the right hand and tilt it toward the black bowl in an emptying motion.}
\TaskEntry{19}{Milk Retrieval from a Drawer}{\includegraphics[width=\dimexpr\linewidth-6pt\relax]{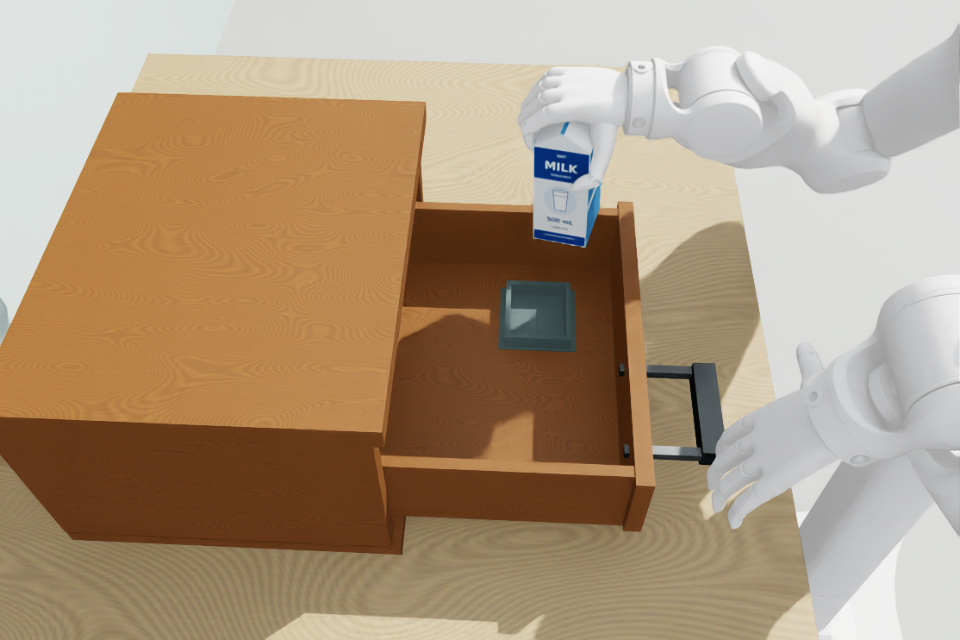}}{Pull the tabletop drawer open with one hand and release the handle. Retrieve the milk carton with the other hand, place it securely on the table, then release it and withdraw the hand.}
\TaskEntry{20}{Pan Scraping with a Knife}{\includegraphics[width=\dimexpr\linewidth-6pt\relax]{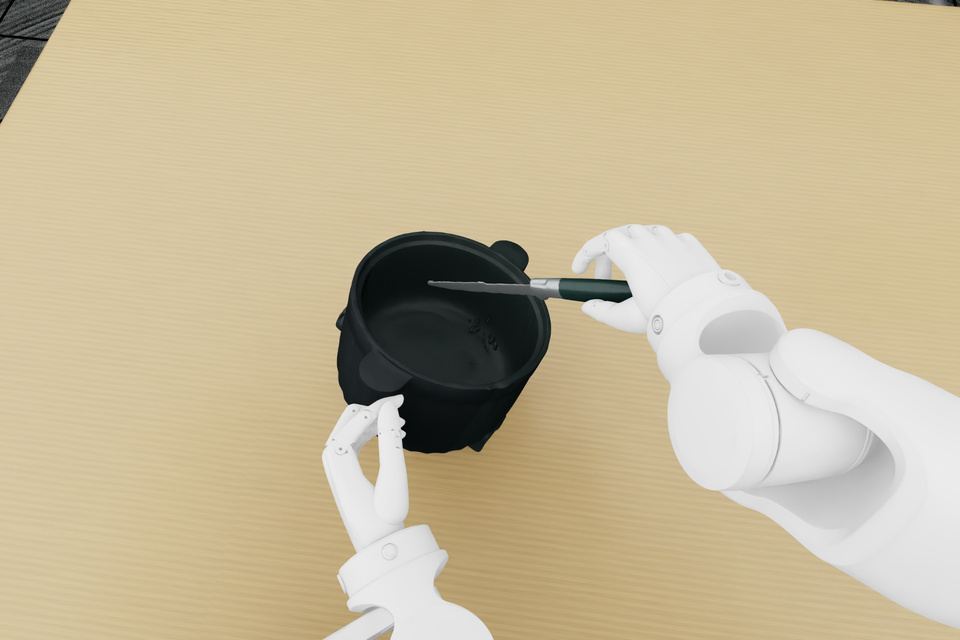}}{Hold the frying pan steady with the left hand. Pick up the knife with the right hand and scrape inside the pan.}
\TaskEntry{21}{Mooncake Loading into Moving Gift Boxes}{\includegraphics[width=\dimexpr\linewidth-6pt\relax]{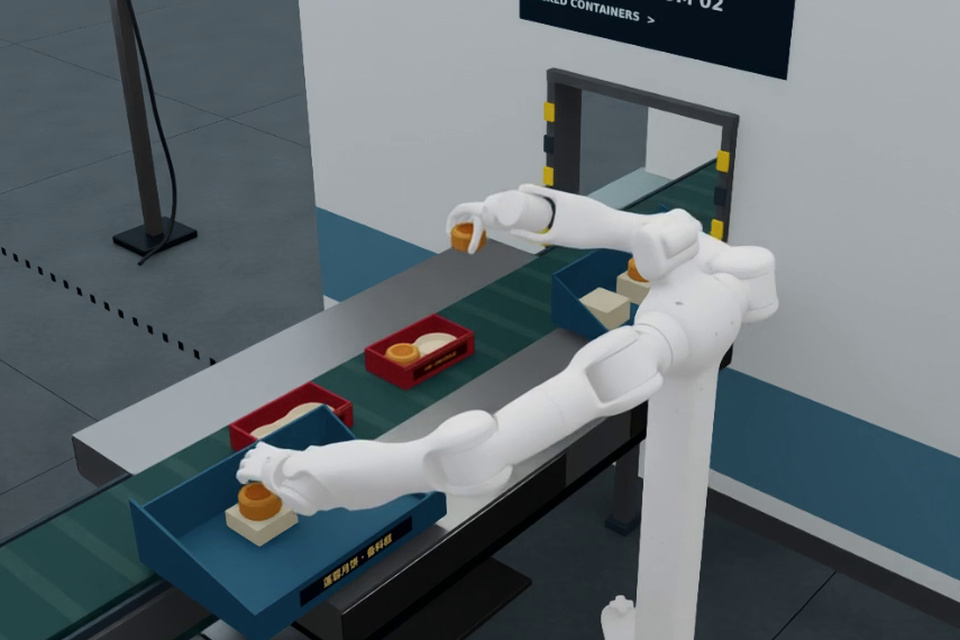}}{Pick up a mooncake from the left supply bin with the left hand and place it in the moving gift box's left compartment. Use the right hand to transfer another mooncake from the right bin into the right compartment. Release each mooncake after placement and load two boxes in sequence.}
\TaskEntry{22}{Knife Slicing on a Wooden Tray}{\includegraphics[width=\dimexpr\linewidth-6pt\relax]{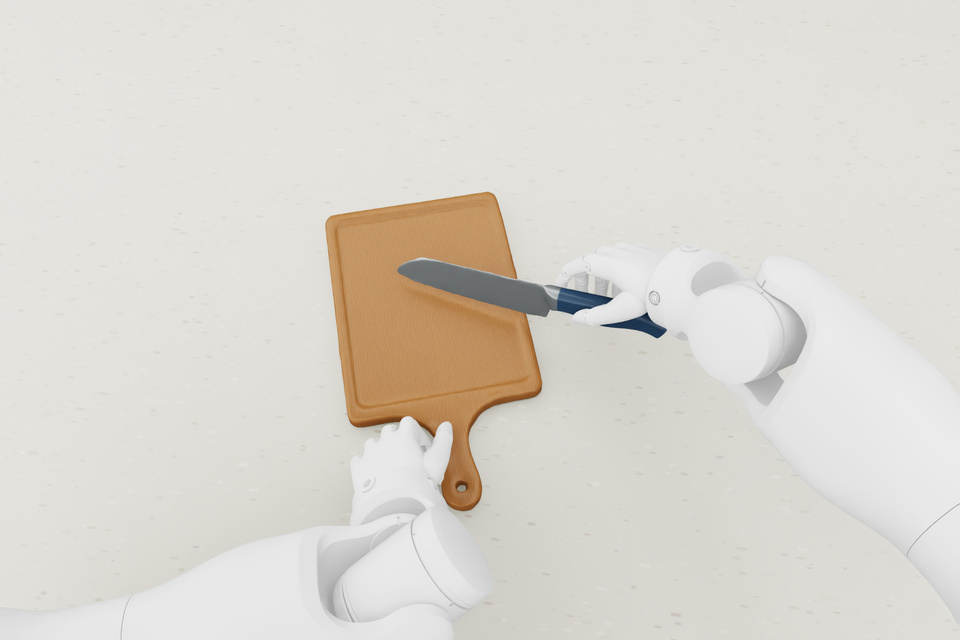}}{Hold the handled wooden tray steady with the left hand. Pick up the knife with the right hand and make slicing strokes on the tray.}
\TaskEntry{23}{Pressure Valve Turning}{\includegraphics[width=\dimexpr\linewidth-6pt\relax]{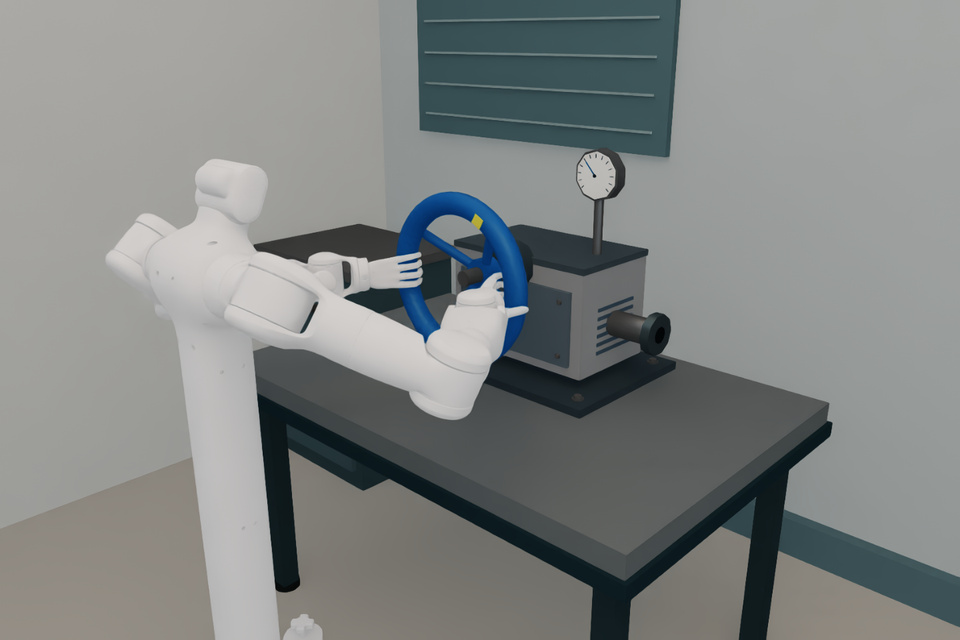}}{Turn the pressure regulation unit's upright handwheel clockwise as viewed from the robot. Use three turning strokes totaling approximately half a revolution. Alternate turning and regrasping between the hands, keeping the wheel steady with the other hand during each regrasp.}
\TaskEntry{24}{Table-Supported Towel Folding}{\includegraphics[width=\dimexpr\linewidth-6pt\relax]{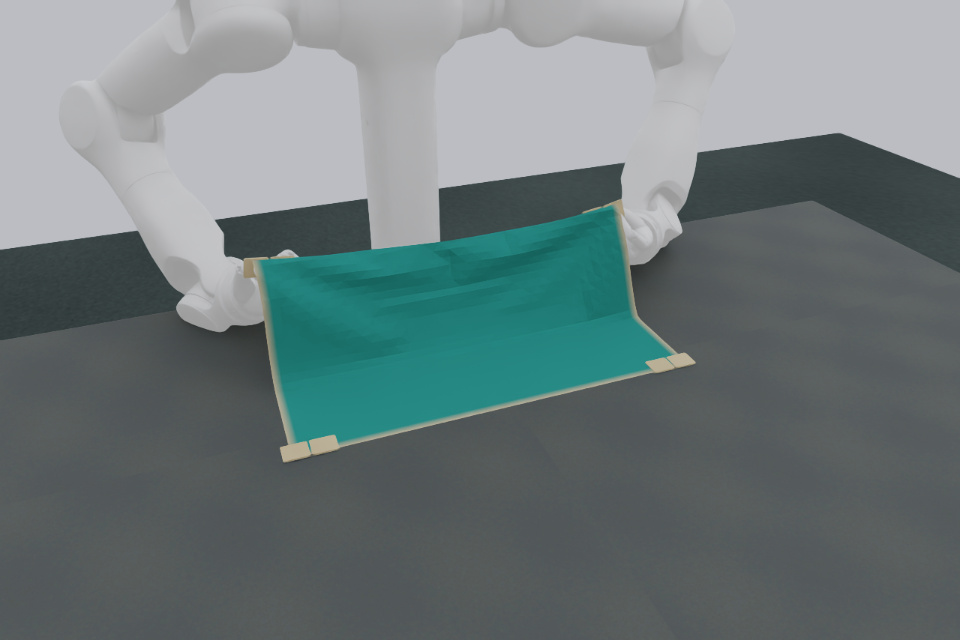}}{Grasp the towel's two near corners with both hands. Fold the near half over the far half using the table for support, then release the towel and leave it flat.}
\TaskEntry{25}{Toolbox Lid Brushing}{\includegraphics[width=\dimexpr\linewidth-6pt\relax]{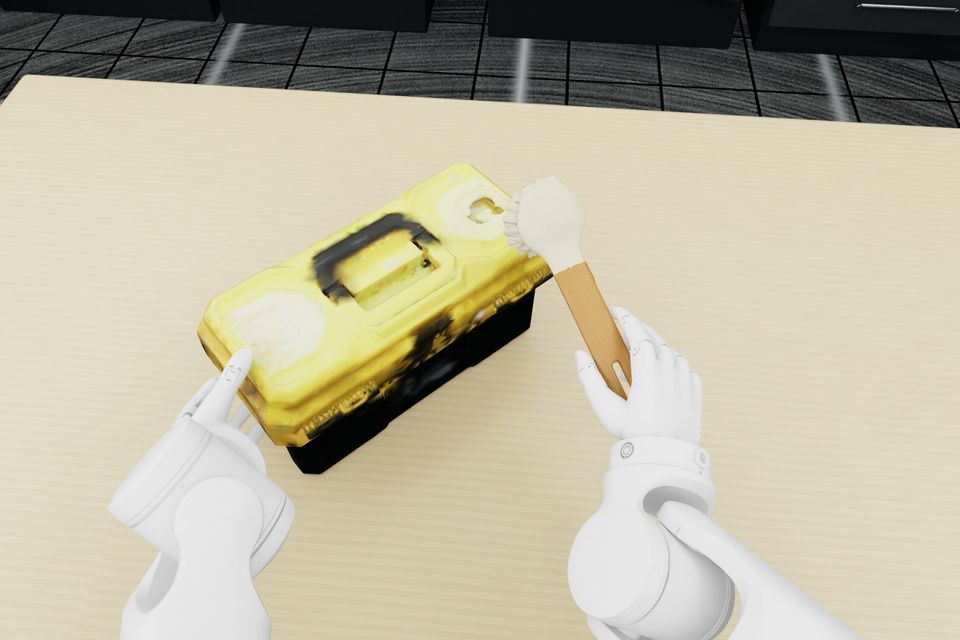}}{Hold the toolbox steady with the left hand. Pick up the brush with the right hand and brush the lid back and forth.}
\TaskEntry{26}{Conveyor-Based Bottle Sorting}{\includegraphics[width=\dimexpr\linewidth-6pt\relax]{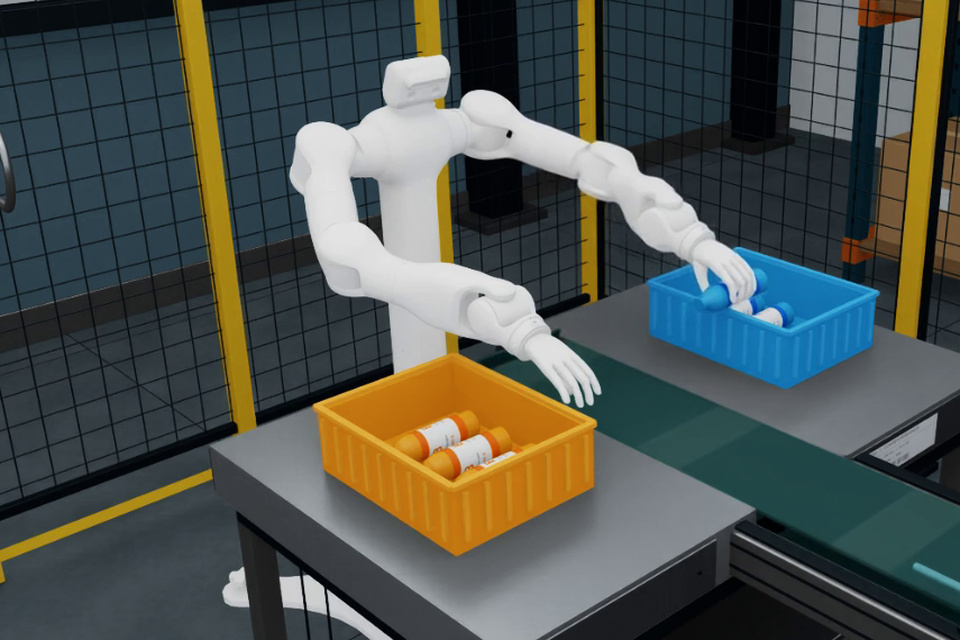}}{Sort the bottles arriving on the conveyor in varying sequences and at varying intervals. Pick up blue bottles with the left hand and place them in the left basket. Pick up orange bottles with the right hand and place them in the right basket.}
\TaskEntry{27}{Plate Scraping with a Knife}{\includegraphics[width=\dimexpr\linewidth-6pt\relax]{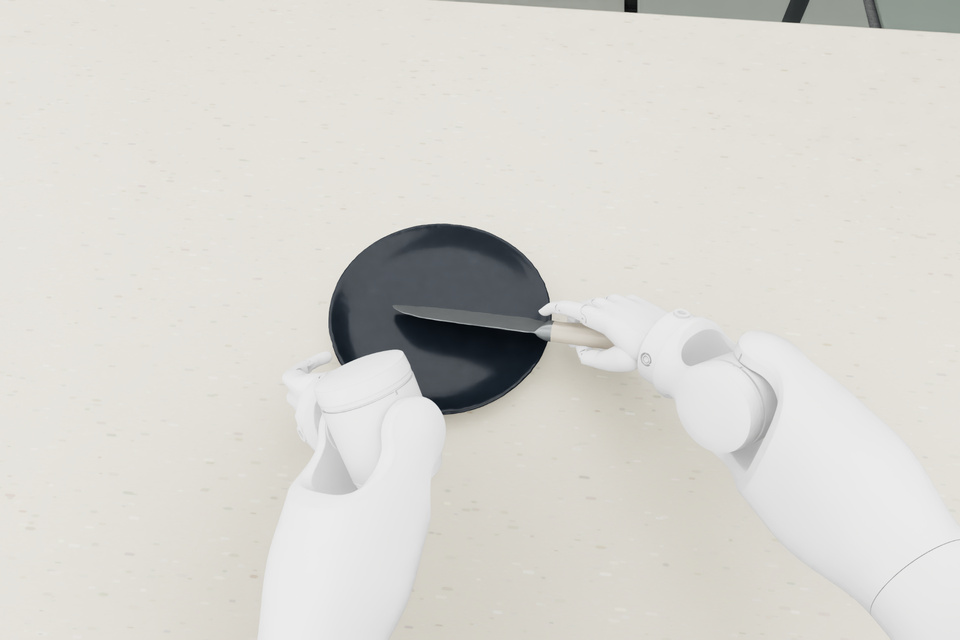}}{Hold the round plate steady with the left hand. Pick up the knife with the right hand and scrape the plate surface.}
\TaskEntry{28}{Desktop Debris Collection}{\includegraphics[width=\dimexpr\linewidth-6pt\relax]{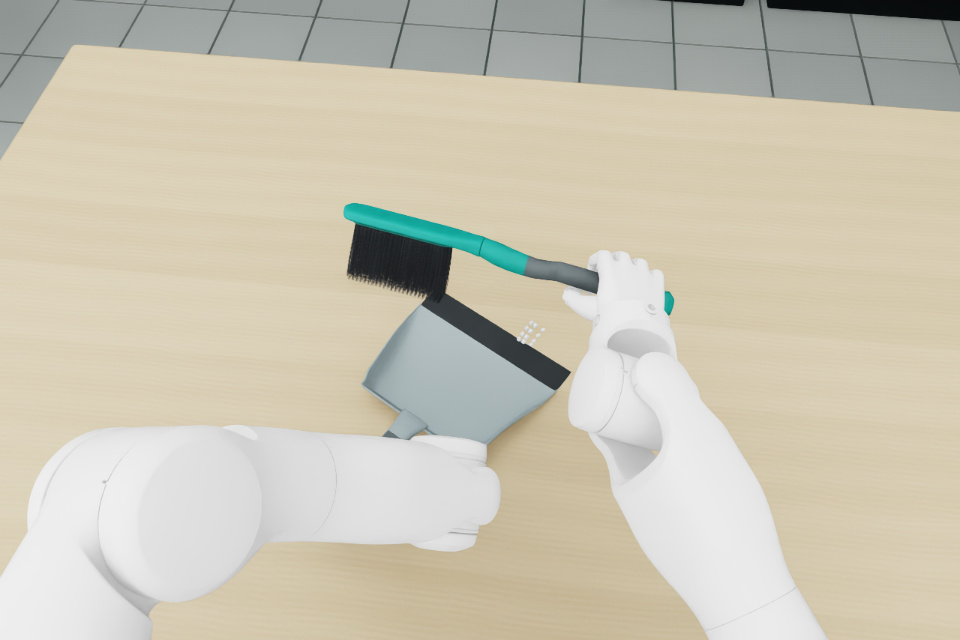}}{Pick up the dustpan with the left hand, move it to the center of the tabletop, and hold it steady. Pick up the brush with the right hand and sweep all the paper scraps into the dustpan.}
\TaskEntry{29}{Chair Reorientation}{\includegraphics[width=\dimexpr\linewidth-6pt\relax]{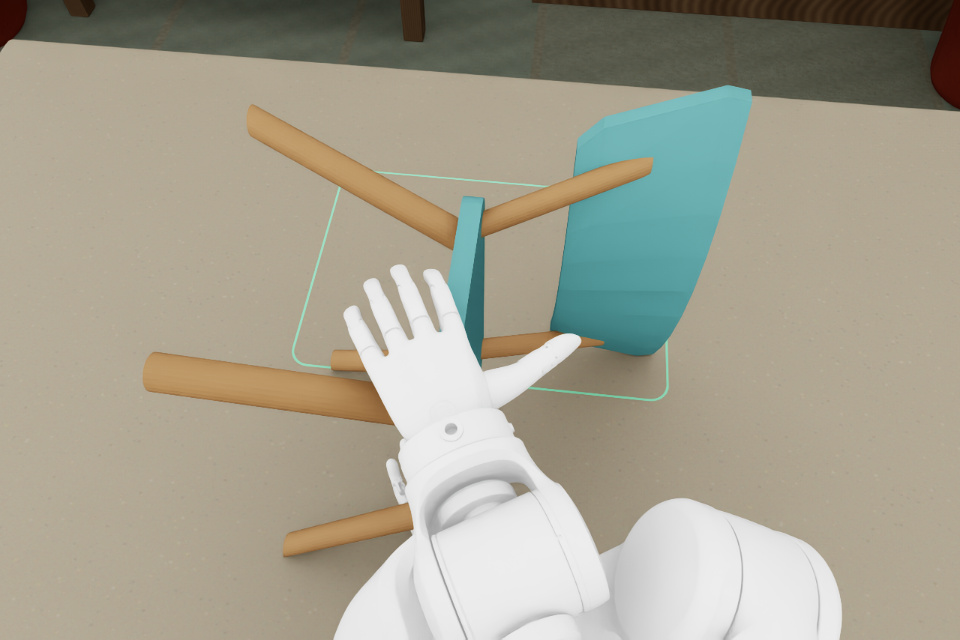}}{Grasp the seat edges of the chair lying on its side with both hands. Lift it clear of the table, rotate it upright, and place all four feet inside the target outline.}
\TaskEntry{30}{Wooden Box Striking with a Mallet}{\includegraphics[width=\dimexpr\linewidth-6pt\relax]{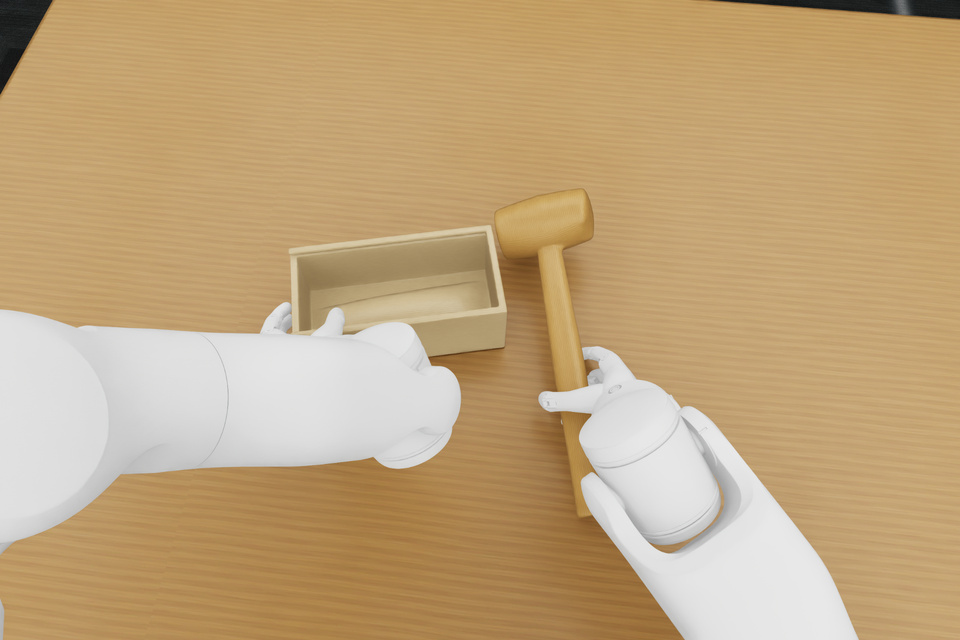}}{Brace the rectangular wooden box with the left hand. Pick up the mallet with the right hand and strike the box surface.}
\TaskEntry{31}{Deep Tray Transport}{\includegraphics[width=\dimexpr\linewidth-6pt\relax]{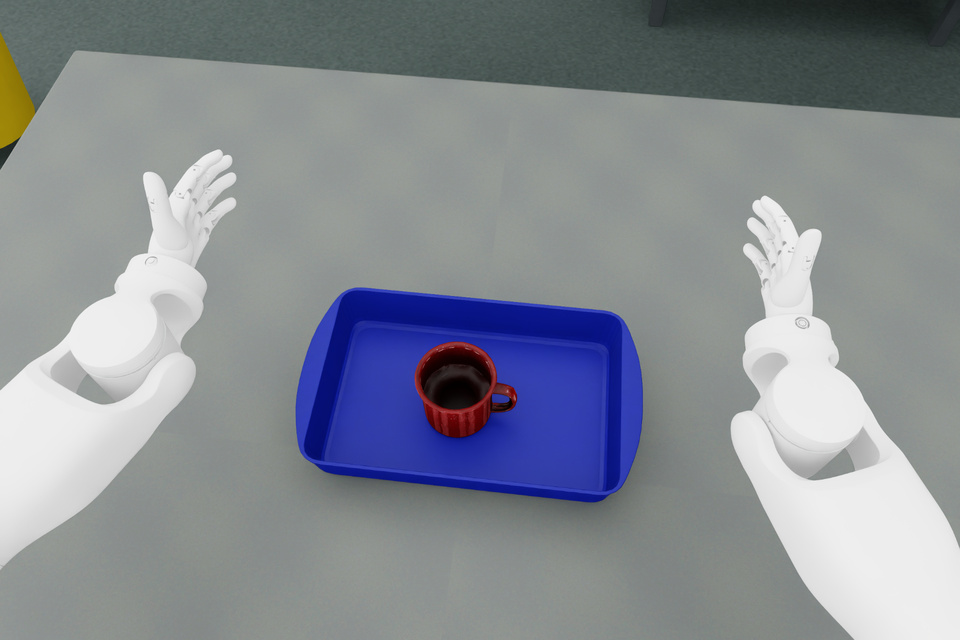}}{Grasp the deep tray from both sides with both hands. Lift and carry it while keeping the cup upright.}
\TaskEntry{32}{Depositing with a Spatula}{\includegraphics[width=\dimexpr\linewidth-6pt\relax]{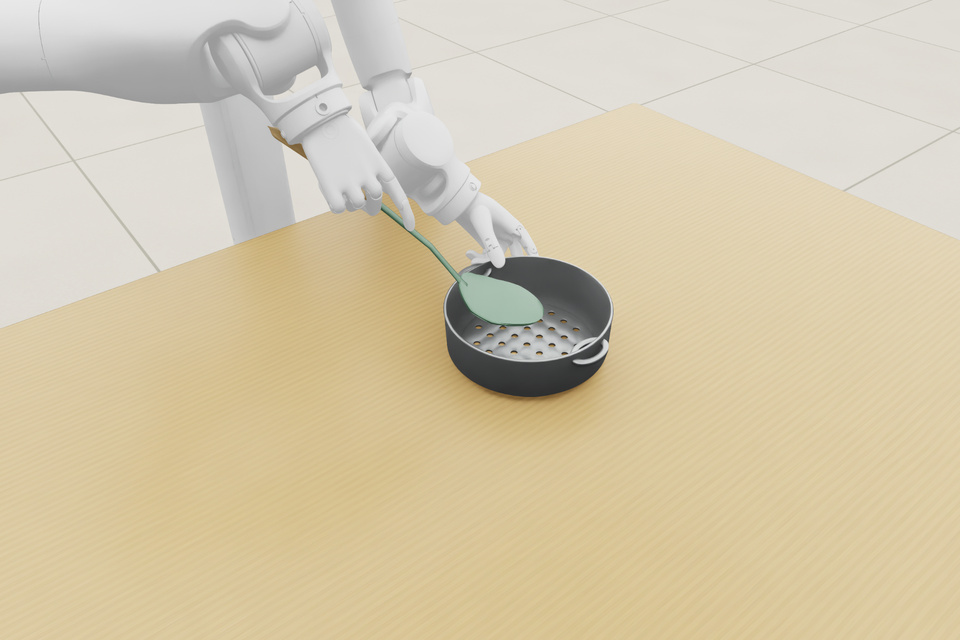}}{Hold the perforated round plate steady with the left hand. Pick up the spatula with the right hand and move it toward the plate interior in a depositing motion.}
\TaskEntry{33}{Pen Capping in Midair}{\includegraphics[width=\dimexpr\linewidth-6pt\relax]{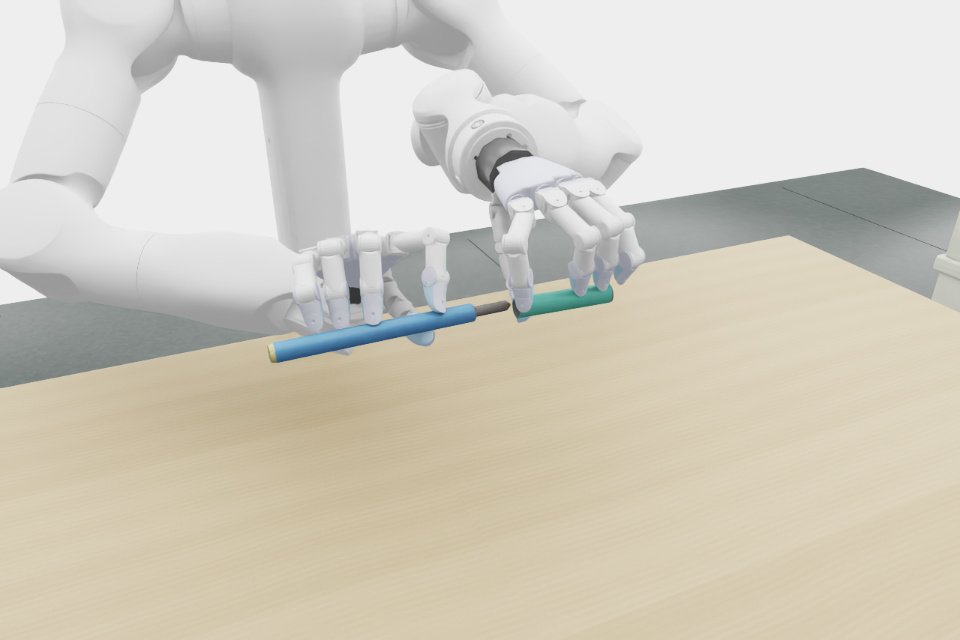}}{Pick up the pen body with the right hand and the cap with the left. Lift both parts, align their axes, and insert the pen tip 18 to 32 mm into the cap. Hold both parts steady for 2 seconds.}
\TaskEntry{34}{Relief Inking with a Roller}{\includegraphics[width=\dimexpr\linewidth-6pt\relax]{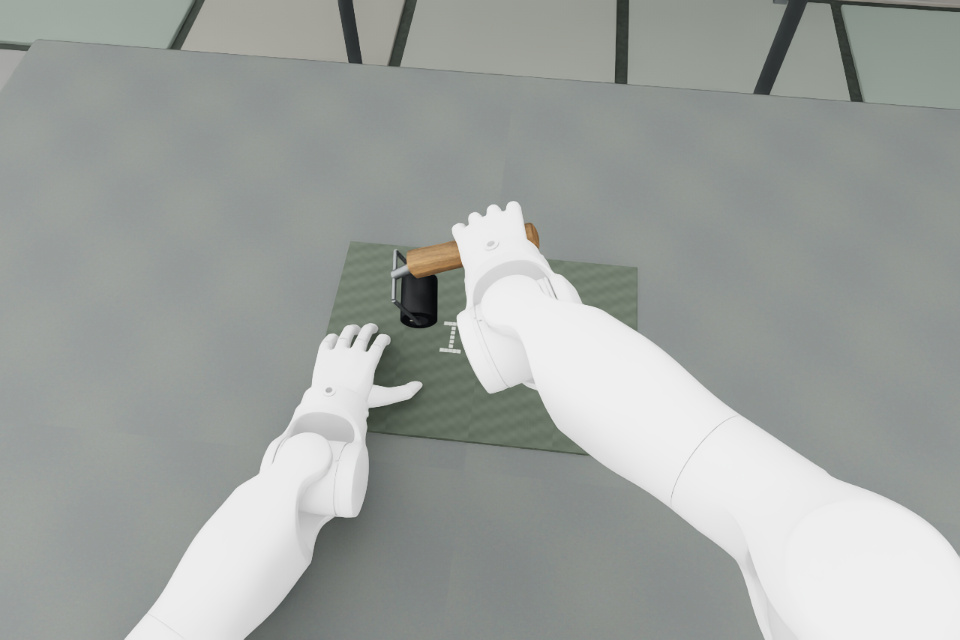}}{Hold the stone slab steady with all five fingers of the left hand. Pick up the inked roller with the right hand, roll it outward across the raised "INK" lettering, then lift it off the surface.}
\TaskEntry{35}{Depositing with a Spoon}{\includegraphics[width=\dimexpr\linewidth-6pt\relax]{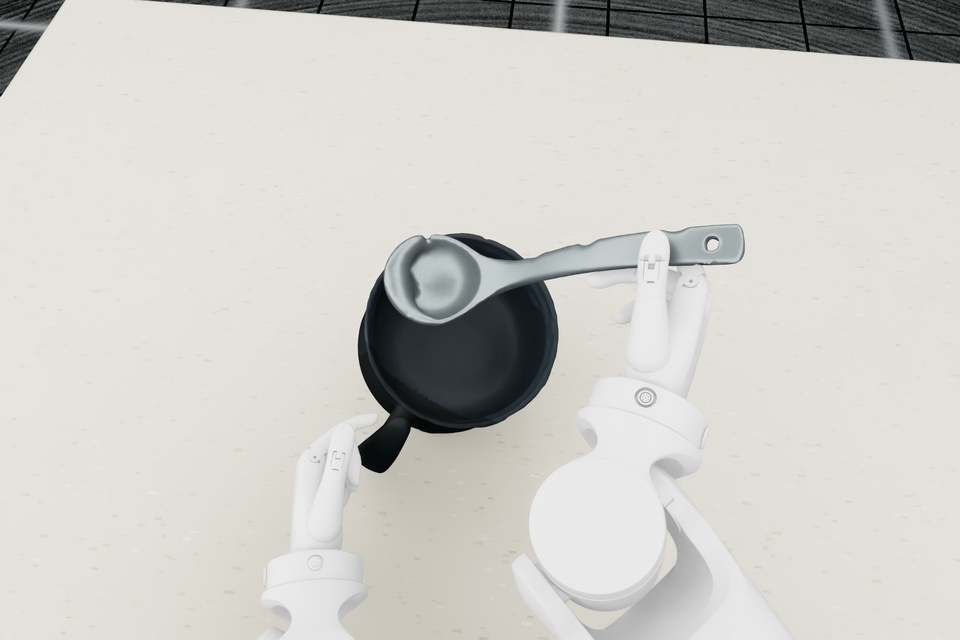}}{Hold the frying pan steady with the left hand. Pick up the long-handled spoon with the right hand and move it into the pan in a depositing motion.}
\TaskEntry{36}{Cable Drum Rolling}{\includegraphics[width=\dimexpr\linewidth-6pt\relax]{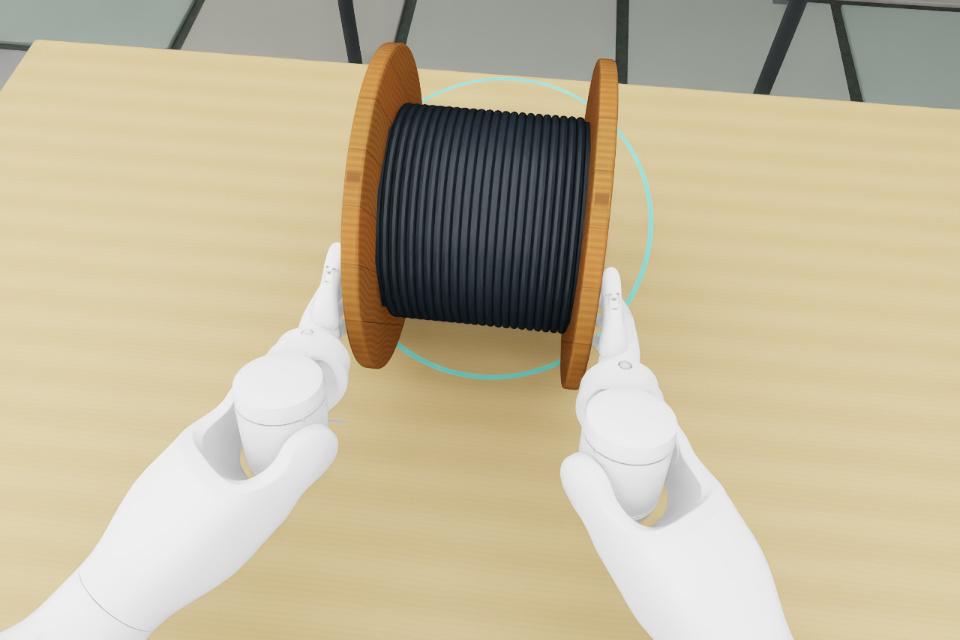}}{Support one side of the cable drum with each hand and roll it forward with both hands together. Keep the axle horizontal, release the drum in the marked region, and let it come to rest.}
\TaskEntry{37}{Conveyor Bottle Scanning}{\includegraphics[width=\dimexpr\linewidth-6pt\relax]{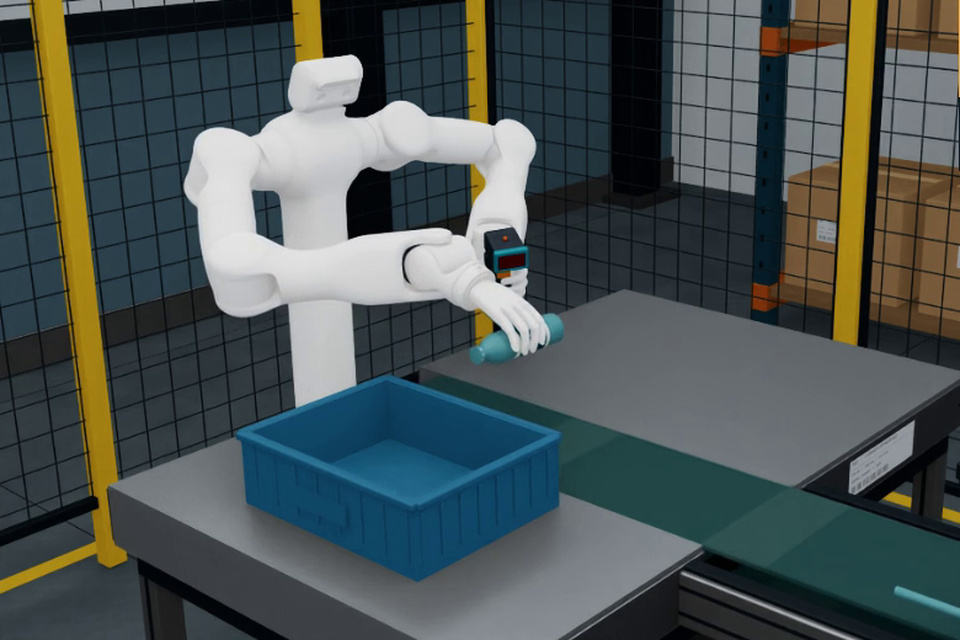}}{Pick up the scanner with the left hand. Pick up 3 bottles from the conveyor one at a time with the right hand, scan each barcode, and place each bottle in the collection bin.}
\TaskEntry{38}{Spatula Cutting}{\includegraphics[width=\dimexpr\linewidth-6pt\relax]{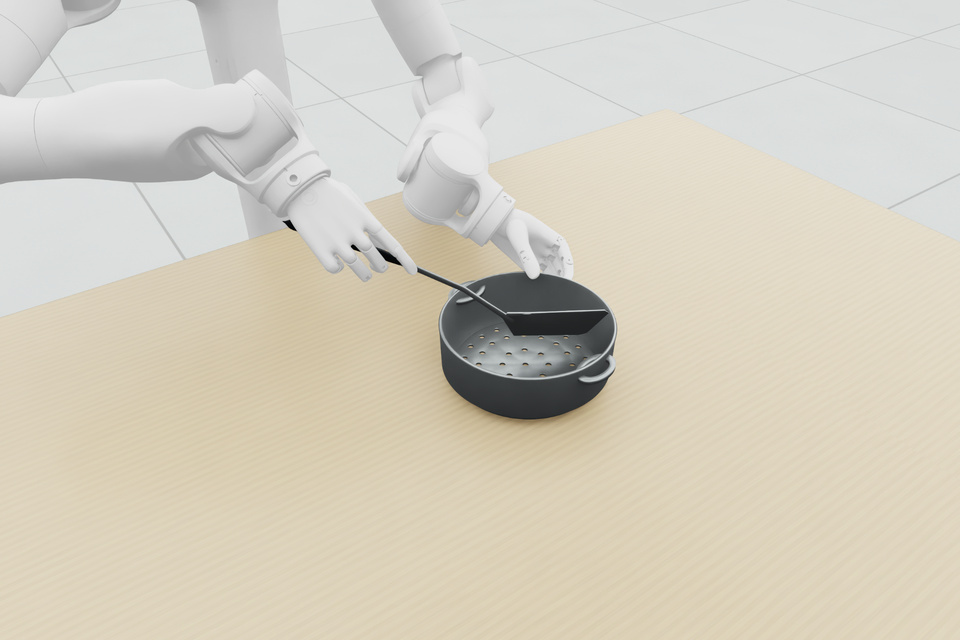}}{Hold the perforated round plate steady with the left hand. Pick up the spatula with the right hand and make cutting motions inside the plate.}
\TaskEntry{39}{Banana Cutting}{\includegraphics[width=\dimexpr\linewidth-6pt\relax]{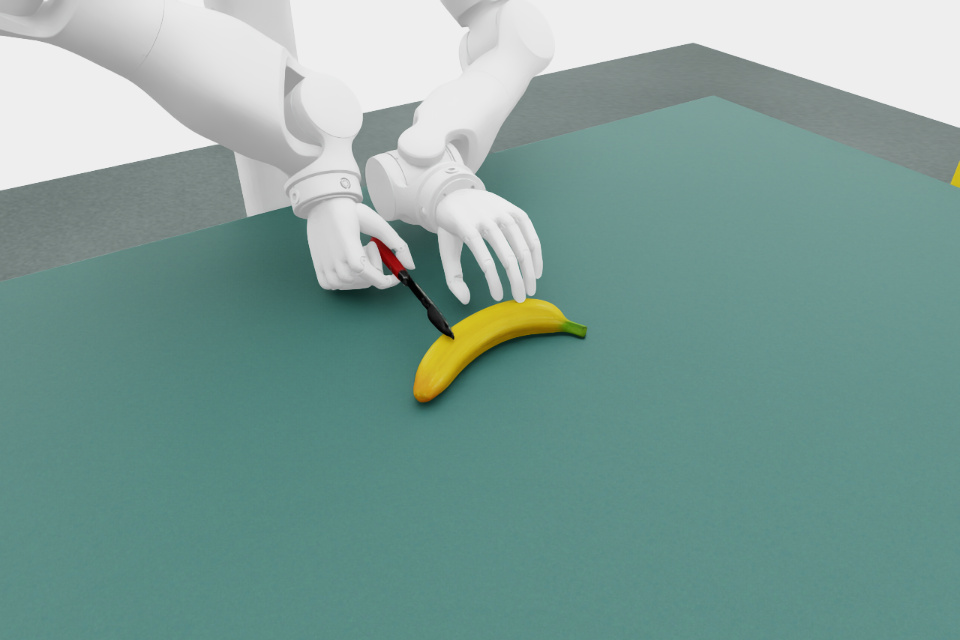}}{Hold the banana steady with the left hand and cut downward with the knife in the right hand.}
\TaskEntry{40}{Cake Plating with Tongs}{\includegraphics[width=\dimexpr\linewidth-6pt\relax]{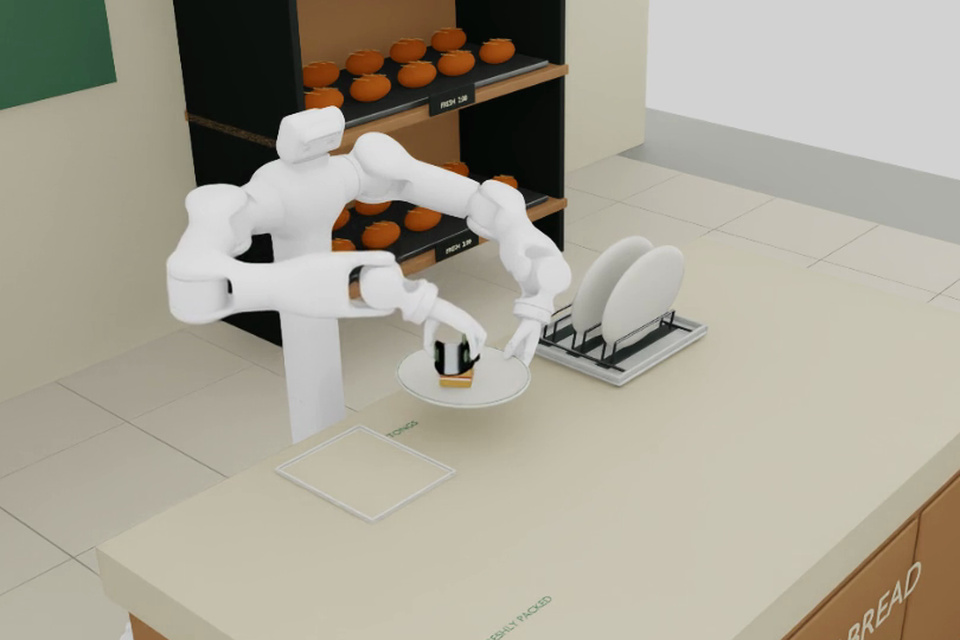}}{Take a plate from the rack with the left hand and hold it level. Use the right-hand tongs to place the square cake on the plate, then return the tongs to the table.}
\TaskEntry{41}{Rubik's Cube Solving}{\includegraphics[width=\dimexpr\linewidth-6pt\relax]{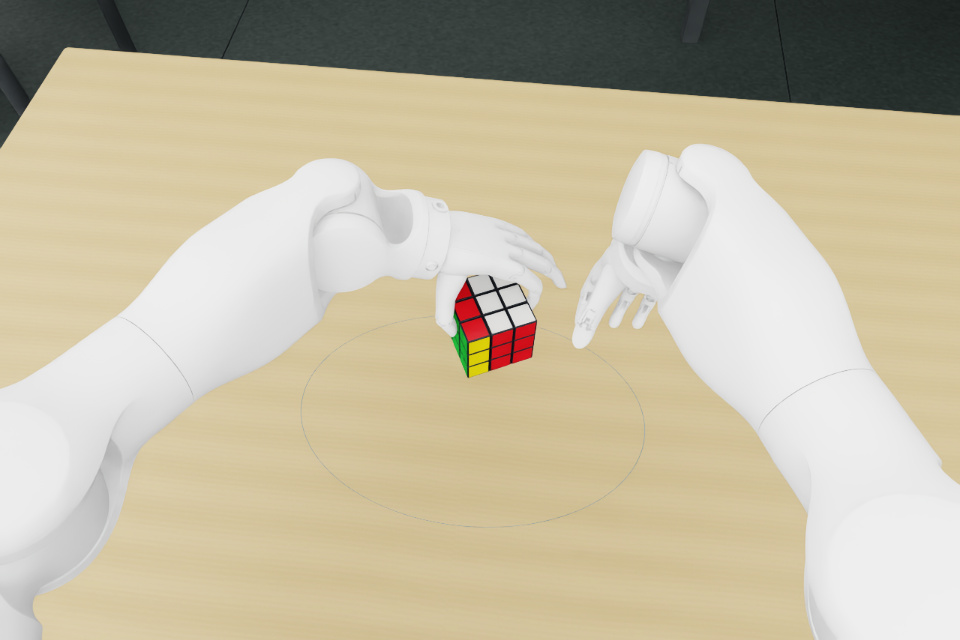}}{Lift the lightly scrambled cube. Use both hands to turn its layers and adjust the grasp until the cube is solved and the layers align.}
\TaskEntry{42}{Clockwork Toy Winding}{\includegraphics[width=\dimexpr\linewidth-6pt\relax]{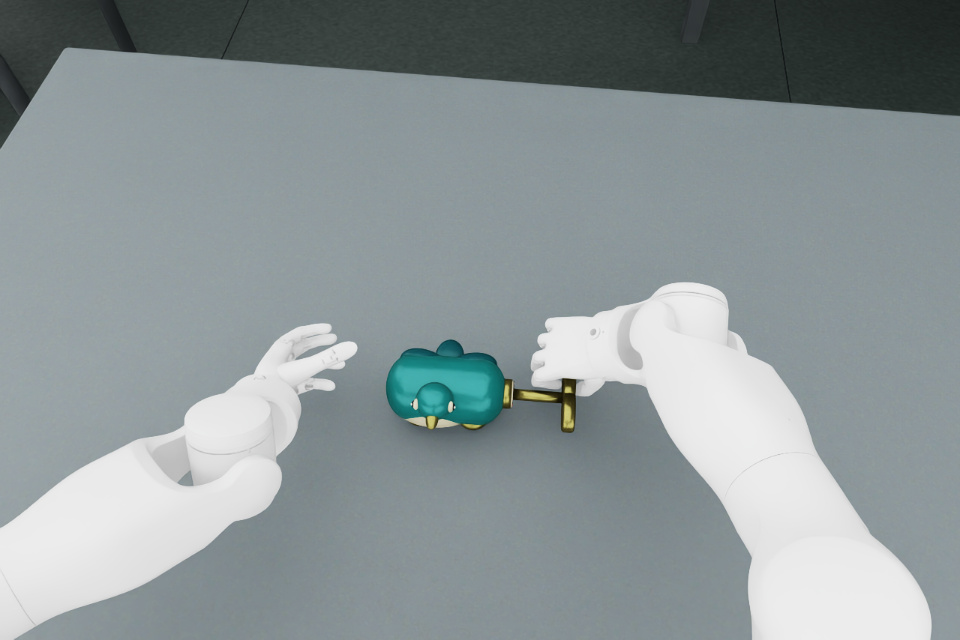}}{Grasp the clockwork bird with the left hand and its winding key with the right. Lift the toy off the table, turn the key and body half a revolution relative to each other, and hold both steady for 1 second.}
\TaskEntry{43}{Spatula Scooping from a Plate}{\includegraphics[width=\dimexpr\linewidth-6pt\relax]{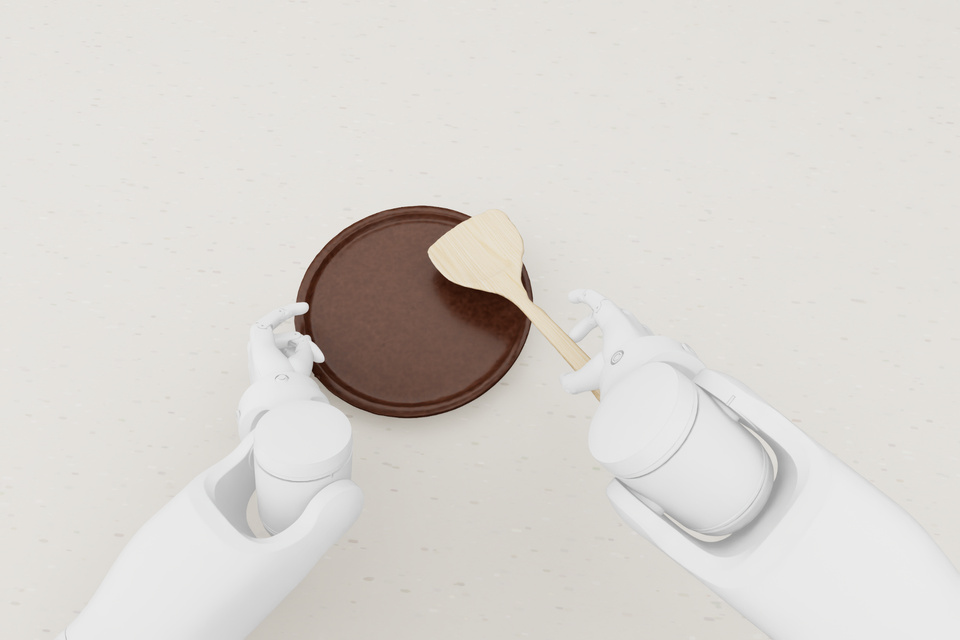}}{Hold the round plate steady with the left hand. Pick up the broad wooden spatula with the right hand, move it into the plate interior, and lift it out in a scooping motion.}
\TaskEntry{44}{Bottle Cap Unscrewing}{\includegraphics[width=\dimexpr\linewidth-6pt\relax]{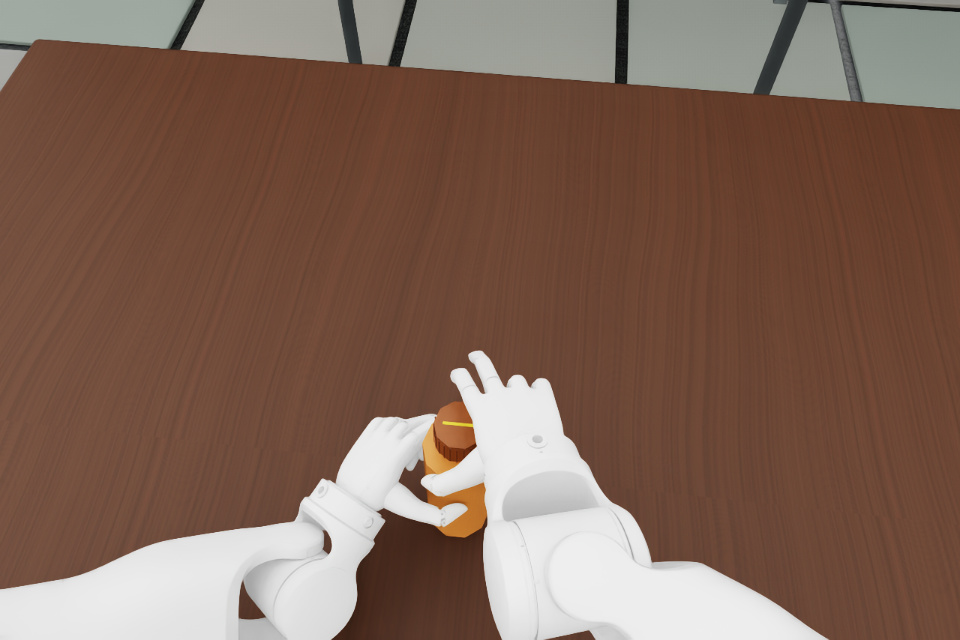}}{Hold the skincare bottle upright with the left hand. Unscrew the cap counterclockwise with the right hand, lift it at least 10 cm above the bottle, and hold it there for 1 second.}
\TaskEntry{45}{Bowl Brushing with a Roller}{\includegraphics[width=\dimexpr\linewidth-6pt\relax]{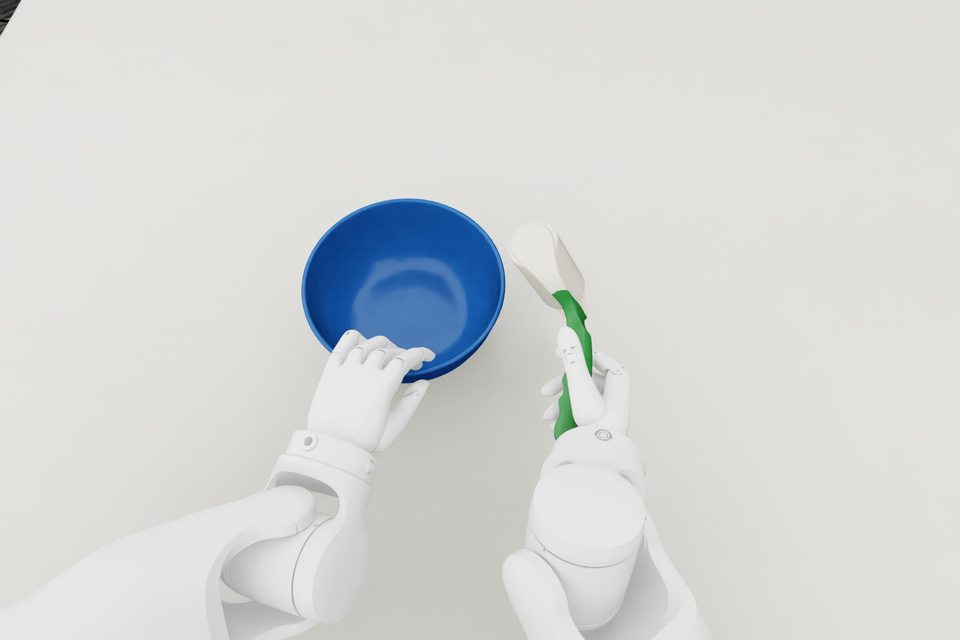}}{Hold the bowl steady with the left hand. Pick up the roller brush with the right hand and brush along the bowl surface.}
\TaskEntry{46}{Long-Board Lifting}{\includegraphics[width=\dimexpr\linewidth-6pt\relax]{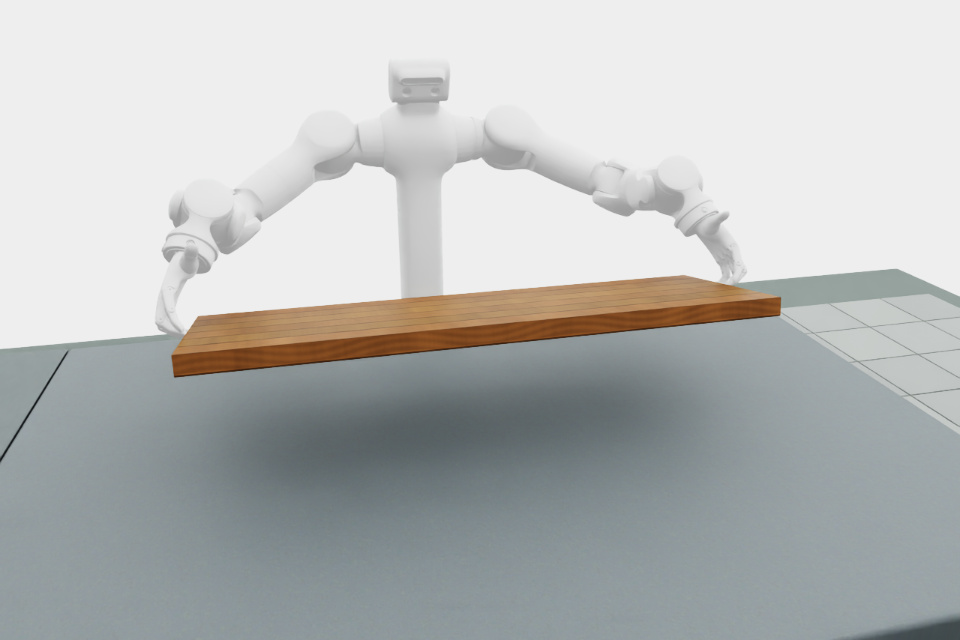}}{Support one end of the long wooden board with each hand. Lift both ends together until the whole board clears the table, then hold it suspended.}
\TaskEntry{47}{Pinwheel Rotation with a Hair Dryer}{\includegraphics[width=\dimexpr\linewidth-6pt\relax]{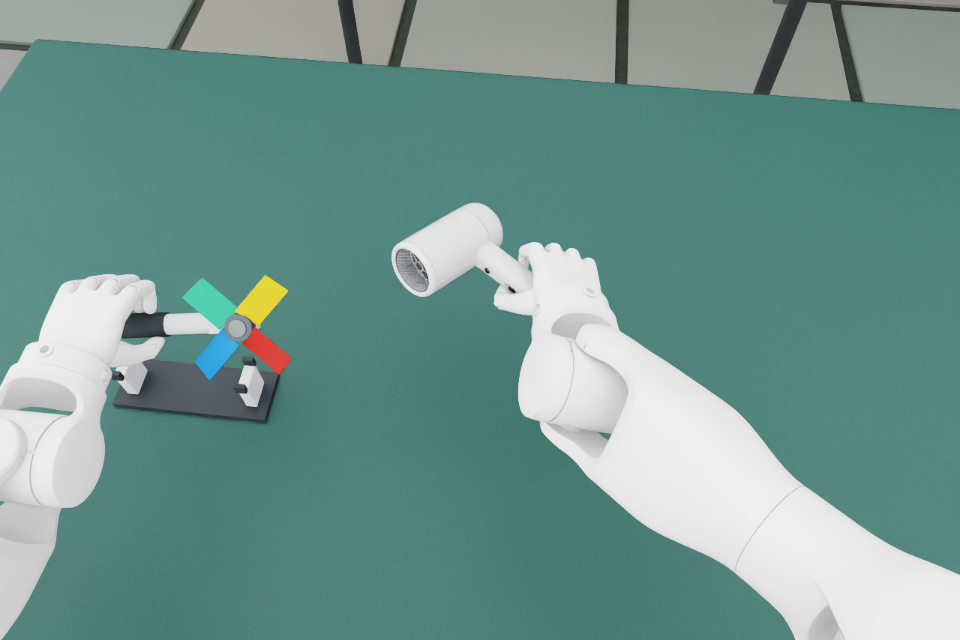}}{Pick up the pinwheel with the left hand and the hair dryer with the right. Aim the hair dryer at the pinwheel and turn it on to spin the rotor.}
\TaskEntry{48}{Matchbox Opening in Midair}{\includegraphics[width=\dimexpr\linewidth-6pt\relax]{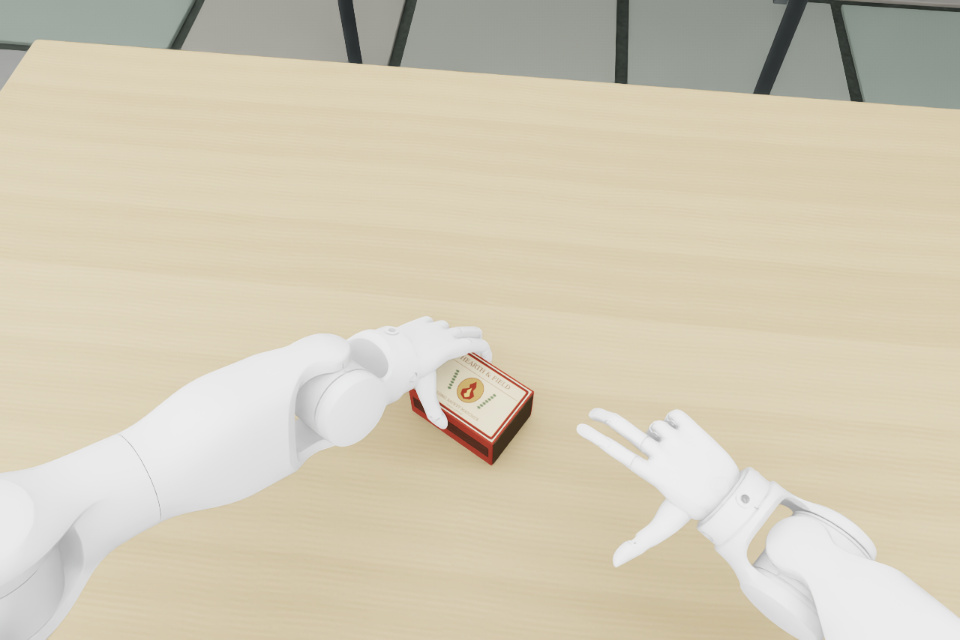}}{Lift the matchbox with both hands. Move the outer sleeve with the left hand while pushing the inner tray in the opposite direction with the right fingertips. Open the box without setting it down and hold both parts steady.}
\TaskEntry{49}{Screwdriver Handover}{\includegraphics[width=\dimexpr\linewidth-6pt\relax]{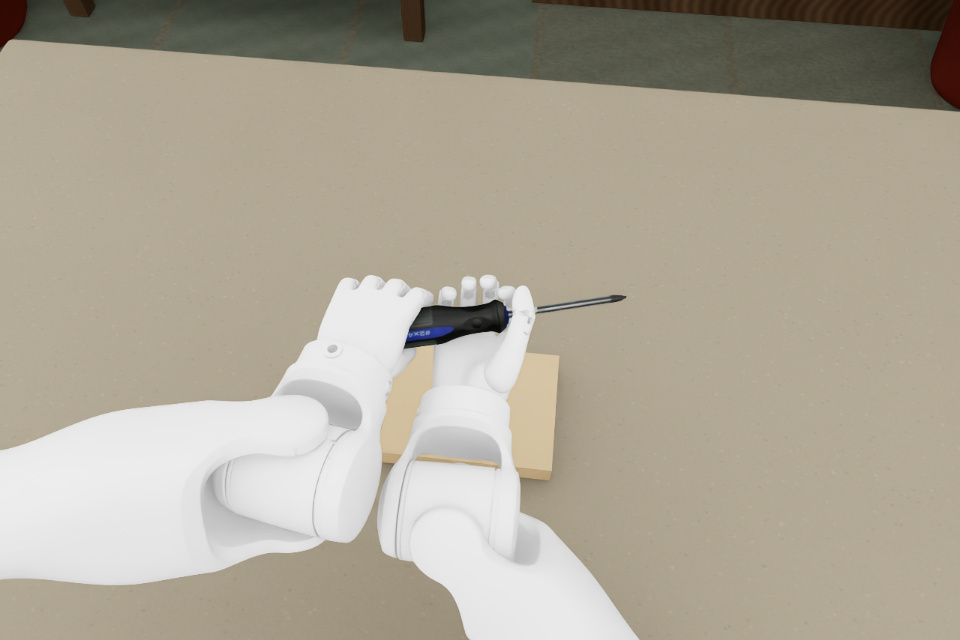}}{Pick up the screwdriver with the left hand and pass it to the right hand. Release the left-hand grasp once the right hand holds the screwdriver securely.}
\TaskEntry{50}{Teapot Surface Brushing}{\includegraphics[width=\dimexpr\linewidth-6pt\relax]{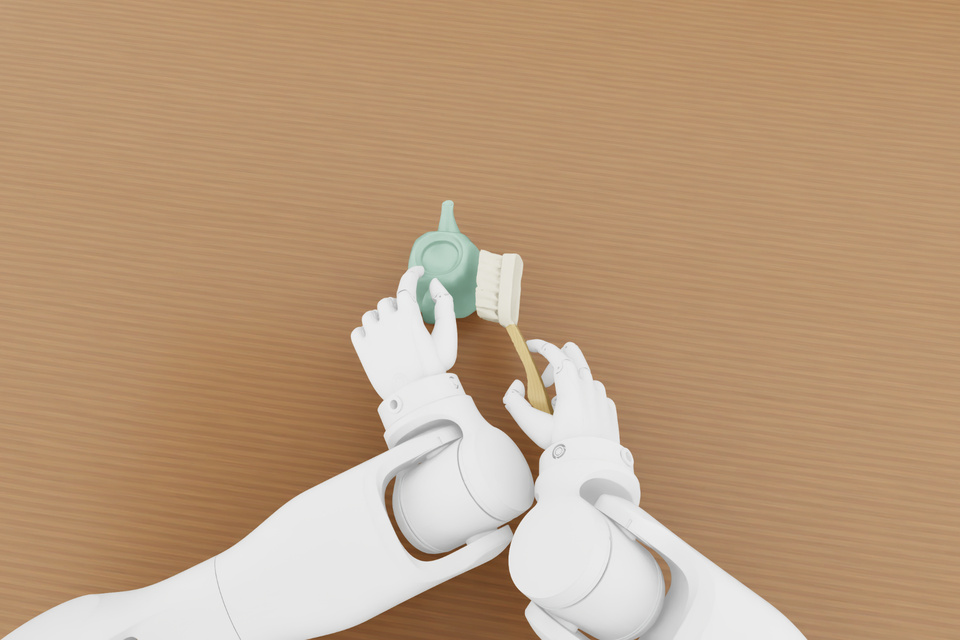}}{Hold the teapot steady with the left hand. Pick up the brush with the right hand and brush the teapot exterior back and forth.}
\TaskEntry{51}{Panel Drilling}{\includegraphics[width=\dimexpr\linewidth-6pt\relax]{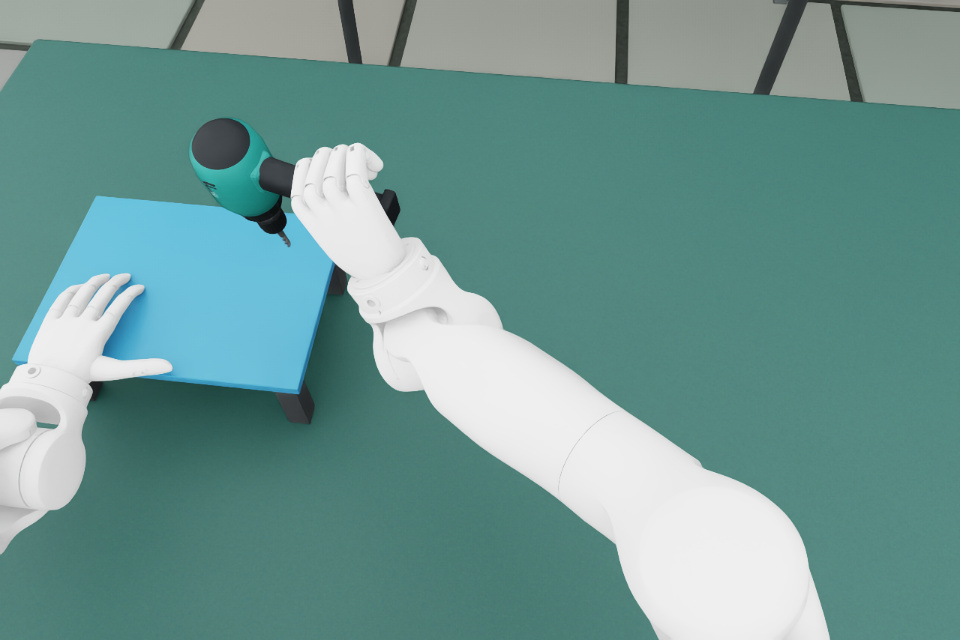}}{Hold the plastic panel steady with the left hand. Pick up the drill with the right hand, align the bit with the mark, and drill through the panel. Withdraw the bit, then switch off the drill.}
\TaskEntry{52}{Storage Box Interior Brushing}{\includegraphics[width=\dimexpr\linewidth-6pt\relax]{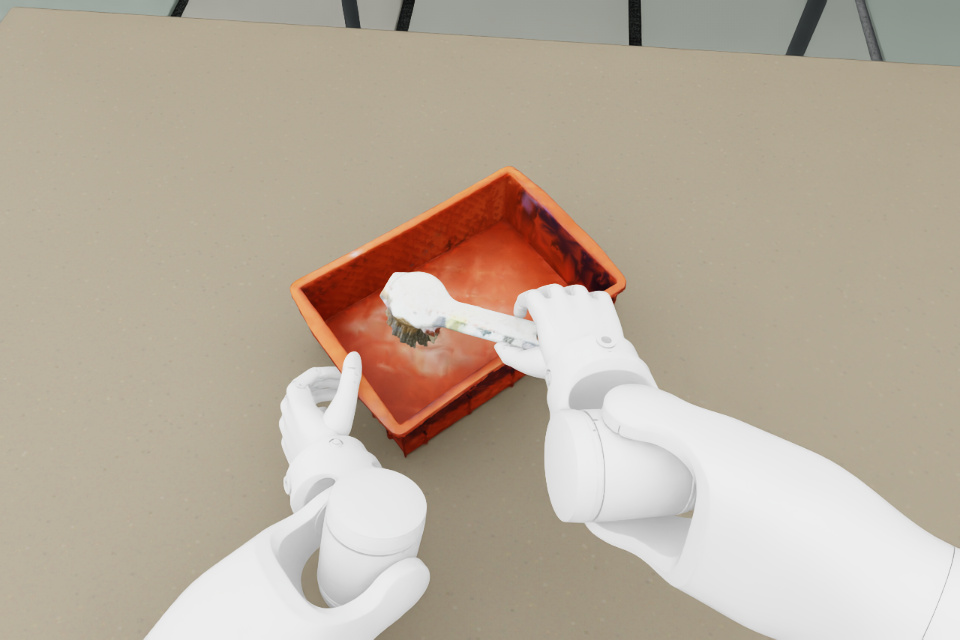}}{Hold the open storage box steady with the left hand. Pick up the brush with the right hand and brush the box interior back and forth.}
\TaskEntry{53}{Bucket Transport}{\includegraphics[width=\dimexpr\linewidth-6pt\relax]{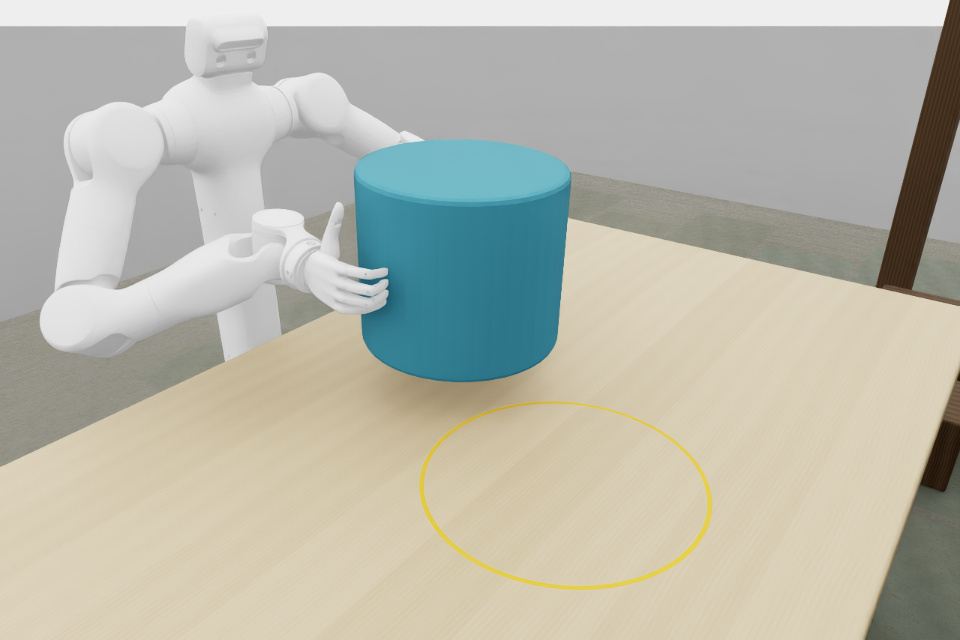}}{Grip opposite sides of the smooth sealed bucket with both hands and lift it using friction. Move it into the target ring and set it down upright and stable.}
\TaskEntry{54}{Adhesive Bead Application}{\includegraphics[width=\dimexpr\linewidth-6pt\relax]{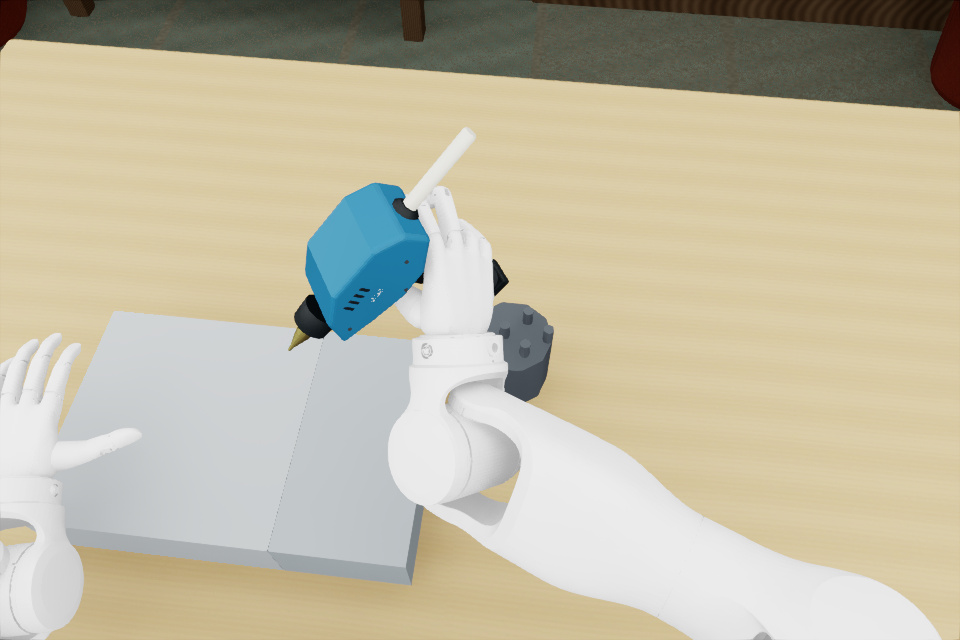}}{Hold the plastic workpieces steady with the left hand. Pick up the hot glue gun with the right hand, press the trigger, and trace the seam to lay a continuous bead of glue. Release the trigger, then move the nozzle away.}
\TaskEntry{55}{Bowl Scraping with a Knife}{\includegraphics[width=\dimexpr\linewidth-6pt\relax]{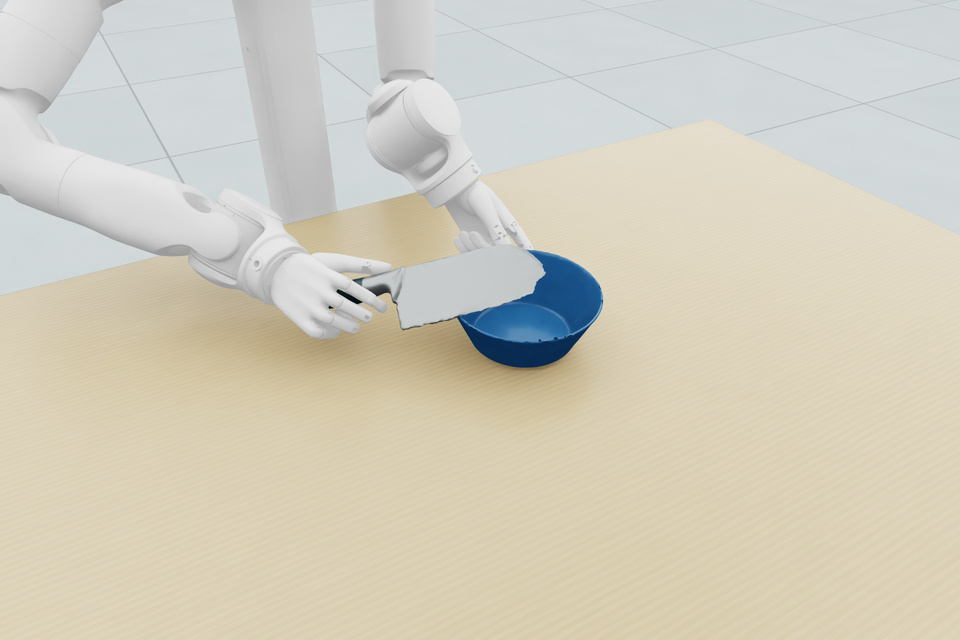}}{Hold the bowl steady with the left hand. Pick up the knife with the right hand and scrape the bowl surface.}
\TaskEntry{56}{Cooling Slot Cleaning with an Air Gun}{\includegraphics[width=\dimexpr\linewidth-6pt\relax]{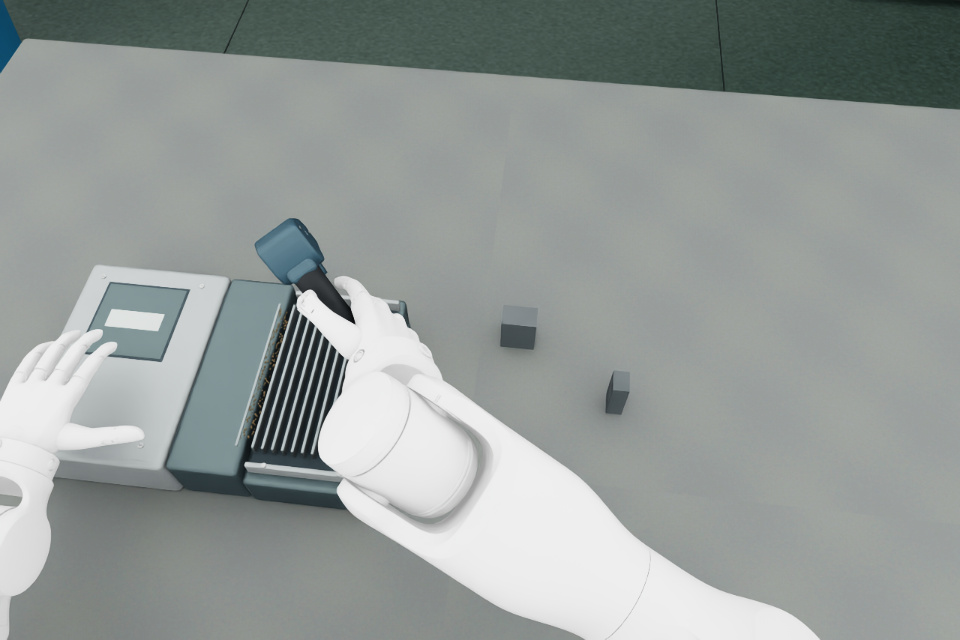}}{Hold the motor housing steady with the left hand. Pick up the air gun from its rest with the right hand, press the trigger, and sweep the nozzle along the cooling slots. Release the trigger, then move the nozzle away.}
\TaskEntry{57}{Letter A Writing}{\includegraphics[width=\dimexpr\linewidth-6pt\relax]{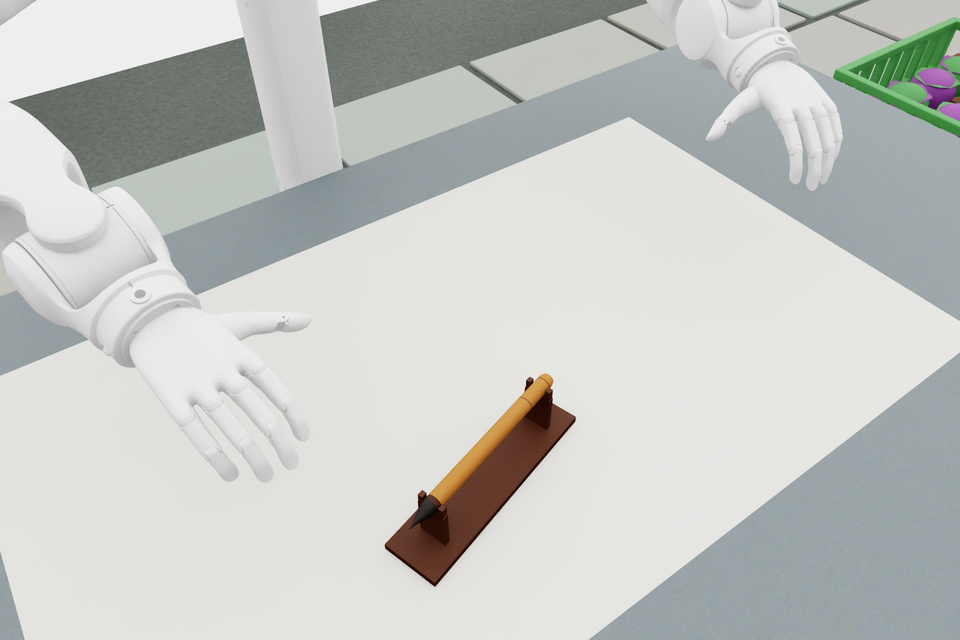}}{Hold the writing surface steady with the left hand. Pick up the pen from its rest with the right hand and write the uppercase letter A, lifting the pen between strokes.}
\TaskEntry{58}{Plate Stirring with a Spatula}{\includegraphics[width=\dimexpr\linewidth-6pt\relax]{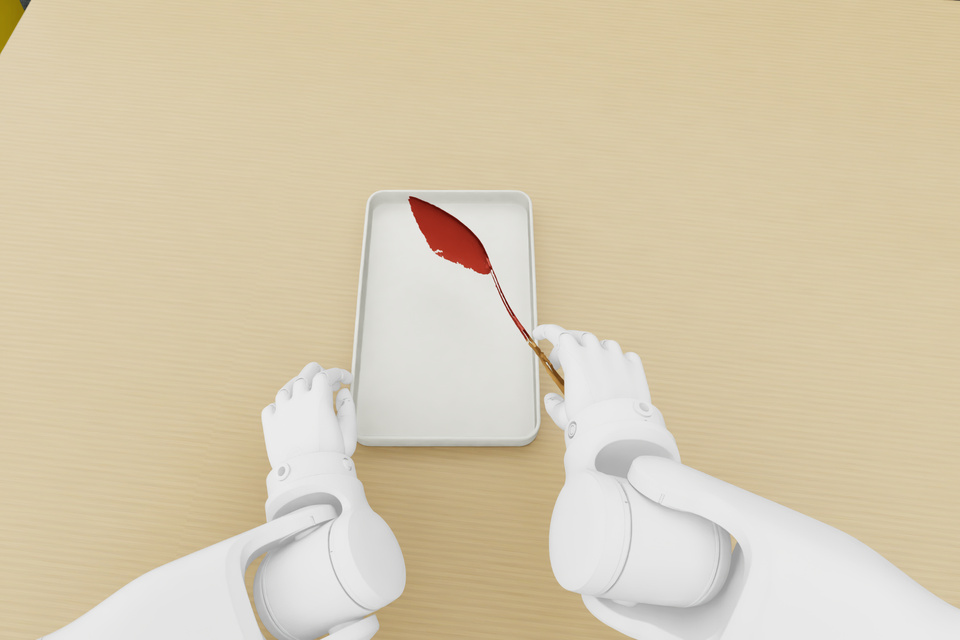}}{Hold the square plate steady with the left hand. Pick up the spatula with the right hand and stir inside the plate.}
\TaskEntry{59}{Produce Weighing and Bagging}{\includegraphics[width=\dimexpr\linewidth-6pt\relax]{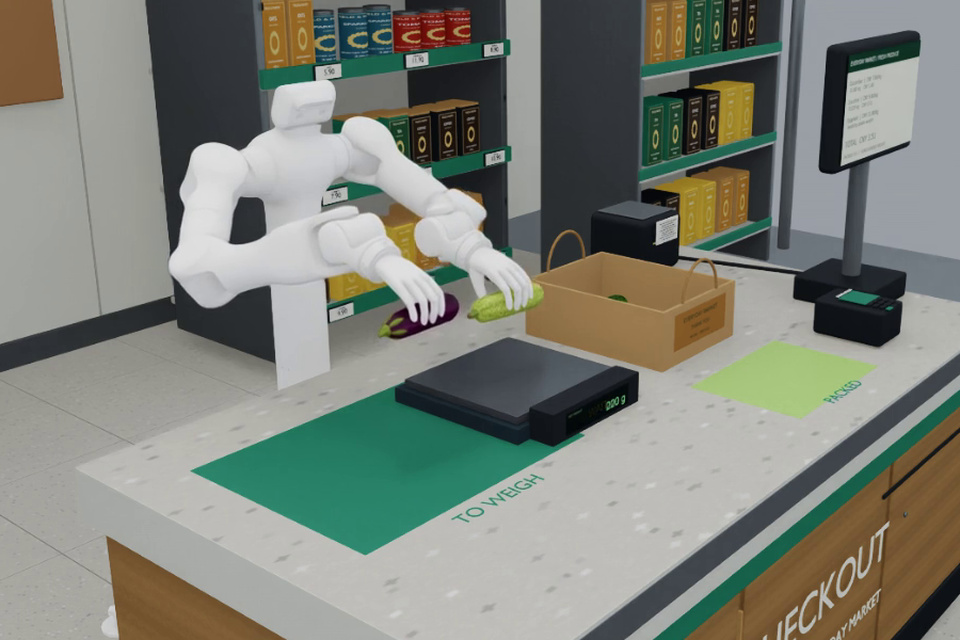}}{Use the right hand to pick up the cucumber, zucchini, and eggplant in sequence, placing and fully releasing each on the scale. Wait for a stable weight reading, then transfer the weighed item to the bag with the left hand.}
\TaskEntry{60}{Long-Knife Slicing on a Plate}{\includegraphics[width=\dimexpr\linewidth-6pt\relax]{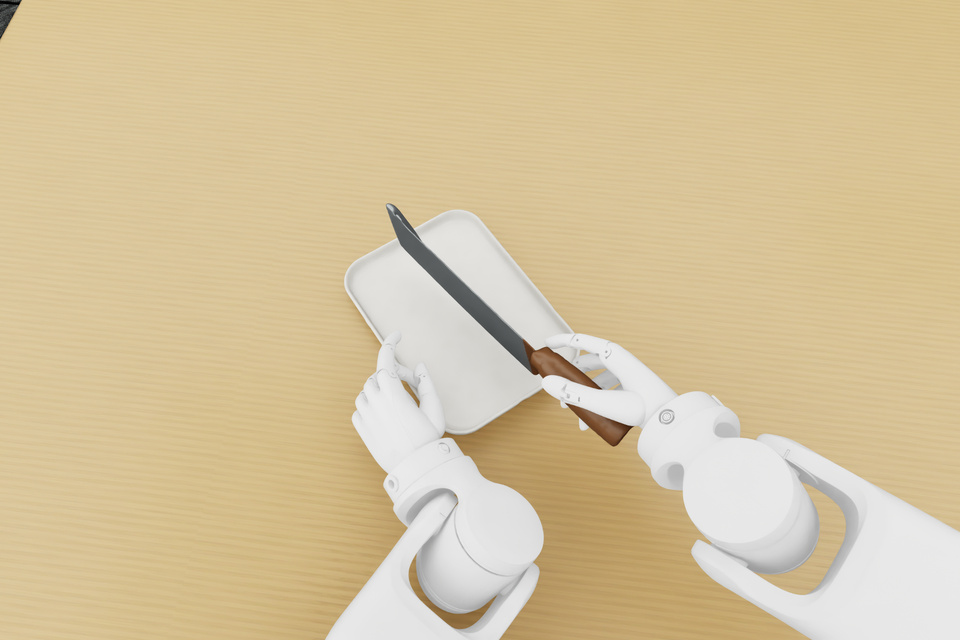}}{Hold the square plate steady with the left hand. Pick up the long knife with the right hand and make downward slicing strokes on the plate.}
\TaskEntry{61}{Box Transport with Recessed Handles}{\includegraphics[width=\dimexpr\linewidth-6pt\relax]{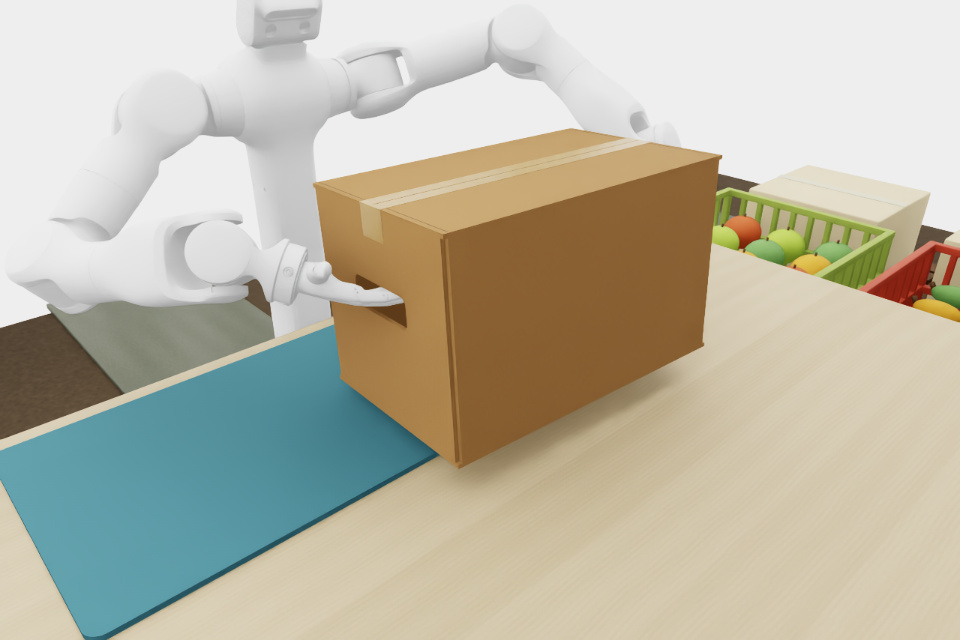}}{Insert the fingers of both hands into the box's side openings and support their upper rims. Lift the box and place it on the target pad.}
\TaskEntry{62}{Wooden Tray Brushing}{\includegraphics[width=\dimexpr\linewidth-6pt\relax]{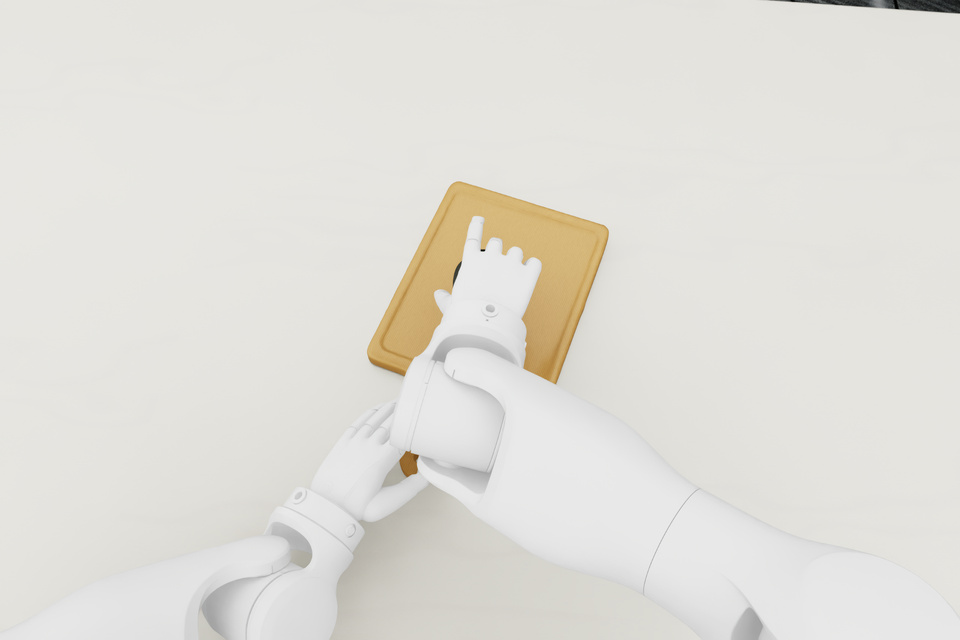}}{Hold the handled wooden tray steady with the left hand. Pick up the brush with the right hand and brush the tray surface back and forth.}
\TaskEntry{63}{Cork Extraction with an Electric Corkscrew}{\includegraphics[width=\dimexpr\linewidth-6pt\relax]{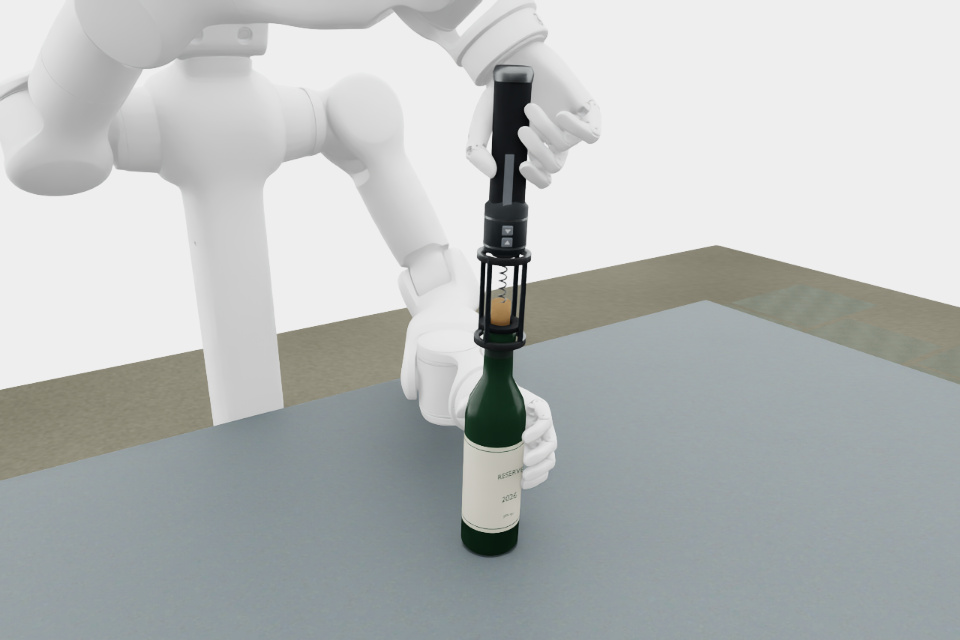}}{Hold the wine bottle upright with the left hand. Pick up the electric corkscrew with the right hand, align it with the bottle opening, and activate it to extract the cork. Lift the corkscrew and cork together.}
\TaskEntry{64}{Knife Slicing in a Bowl}{\includegraphics[width=\dimexpr\linewidth-6pt\relax]{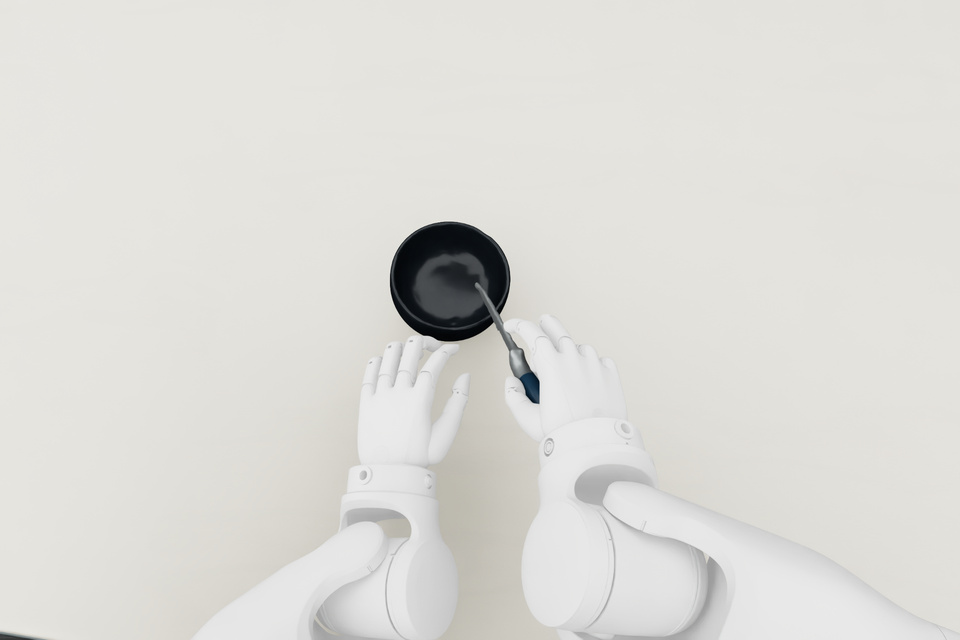}}{Hold the bowl steady with the left hand. Pick up the table knife with the right hand and make downward slicing strokes inside the bowl.}
\TaskEntry{65}{Stock Pot Transfer}{\includegraphics[width=\dimexpr\linewidth-6pt\relax]{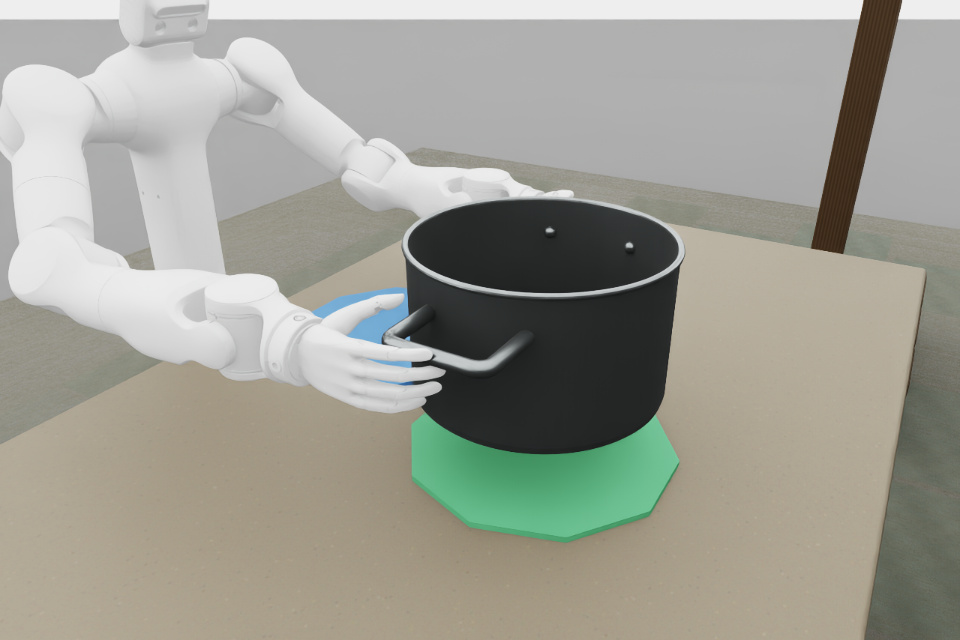}}{Grasp the stock pot's side handles with both hands. Move it from the blue pad to the green pad while keeping it level, then lower it gently and release both handles.}
\TaskEntry{66}{Box Loading and Closure}{\includegraphics[width=\dimexpr\linewidth-6pt\relax]{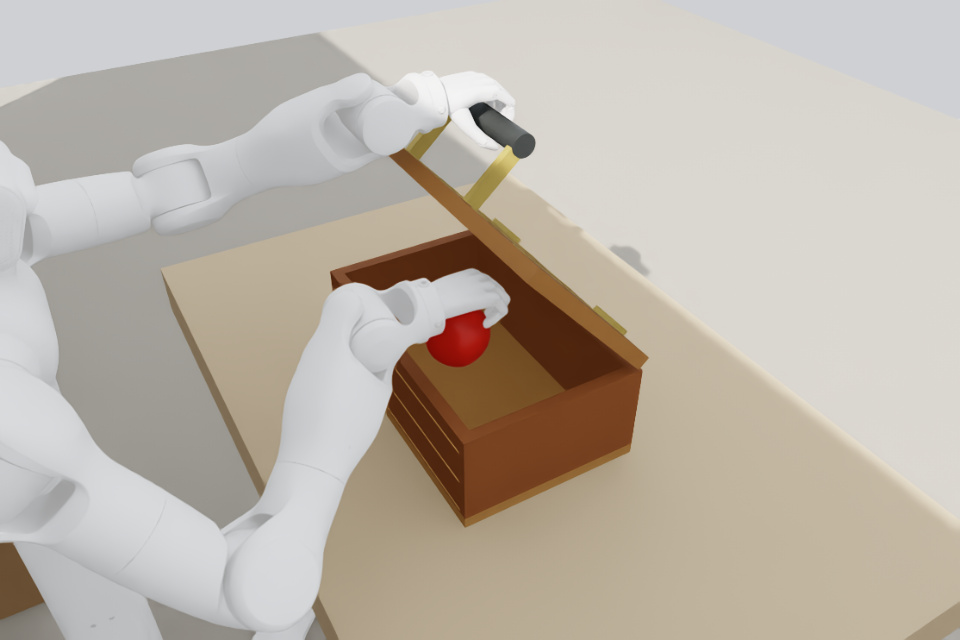}}{Grasp the wooden box handle with the left hand and open the lid. Pick up the apple with the right hand, place it inside, and withdraw the hand. Close the lid with the left hand, then release the handle and withdraw.}
\TaskEntry{67}{Tire Placement over a Peg}{\includegraphics[width=\dimexpr\linewidth-6pt\relax]{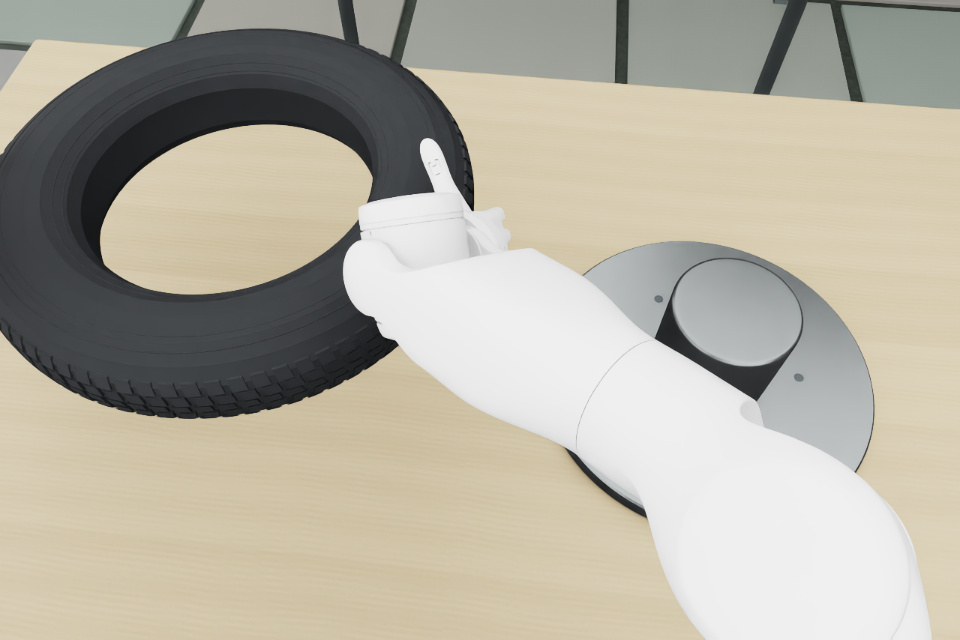}}{Lift the tire from opposite sides with both hands. Align its central hole with the peg and lower it onto the flange. Release the tire and leave it stable for 2 seconds.}
\TaskEntry{68}{Storage Box Striking with a Hammer}{\includegraphics[width=\dimexpr\linewidth-6pt\relax]{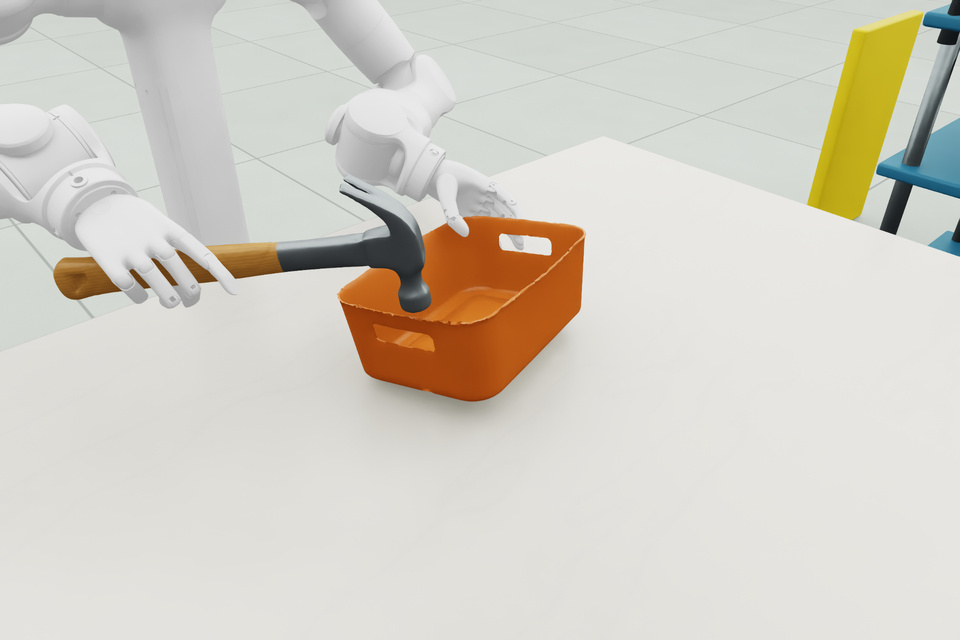}}{Brace the open storage box with the left hand. Pick up the hammer with the right hand and strike the box surface.}
\TaskEntry{69}{Fruit Bowl Transfer}{\includegraphics[width=\dimexpr\linewidth-6pt\relax]{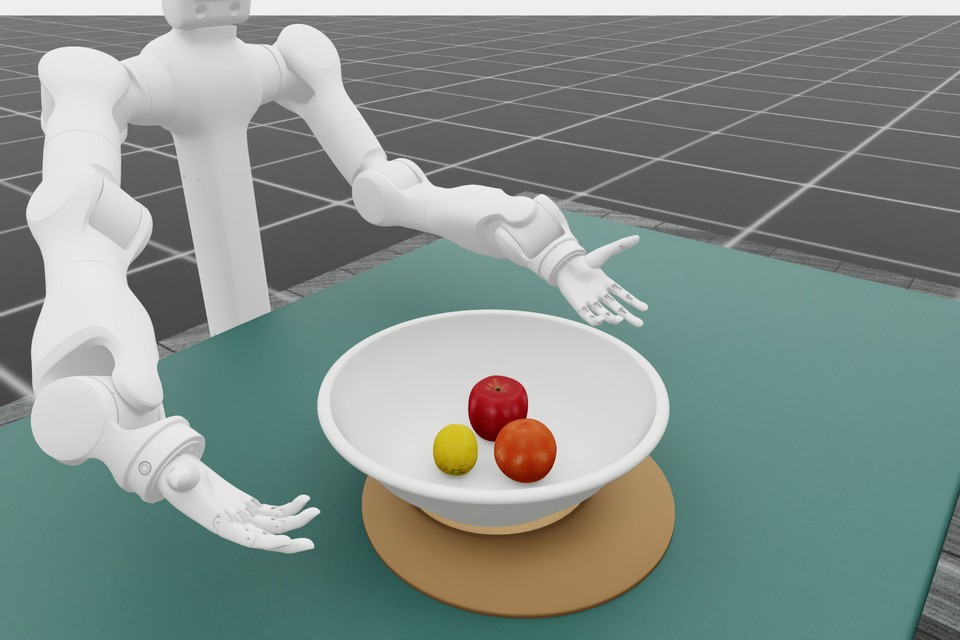}}{Support opposite sides of the large bowl's rim with both hands. Move the bowl to the circular pad and set it down securely, keeping all fruit inside throughout the transfer.}
\TaskEntry{70}{Bowl-to-Tray Pouring}{\includegraphics[width=\dimexpr\linewidth-6pt\relax]{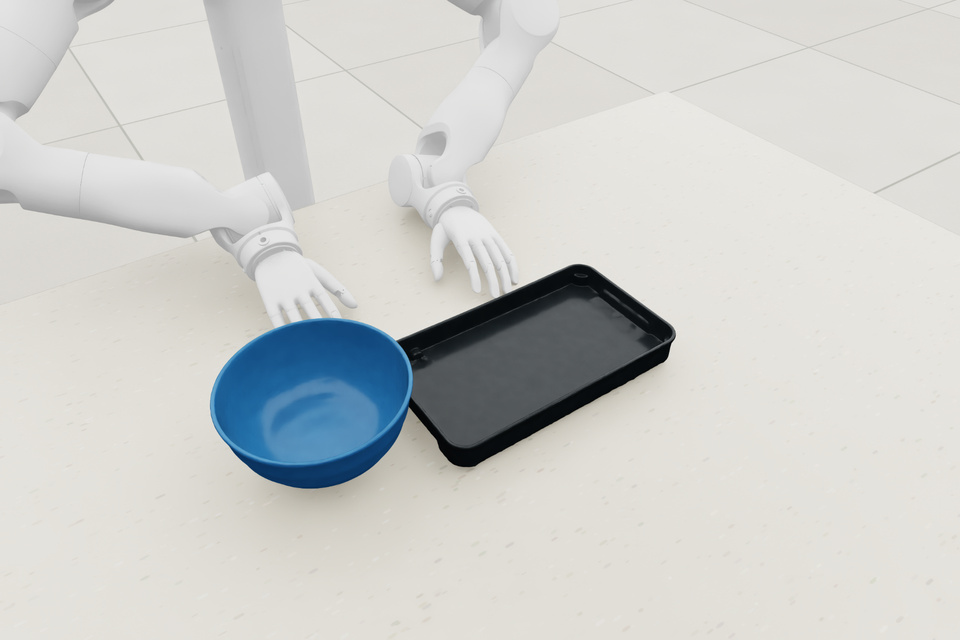}}{Hold the receiving tray steady with the left hand. Pick up the bowl with the right hand, move it above the tray, and tilt it in a pouring motion.}
\TaskEntry{71}{Jar Opening, Loading, and Resealing}{\includegraphics[width=\dimexpr\linewidth-6pt\relax]{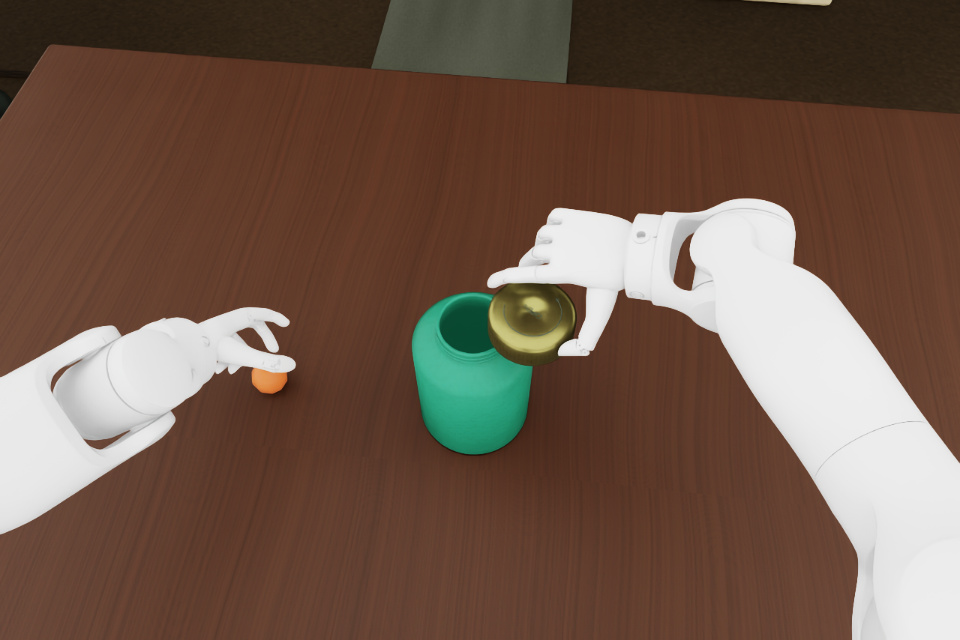}}{Hold the jar steady with the left hand. Unscrew the lid in two strokes with the right hand and lift it clear. Keep holding the lid while the left hand picks up the ball and places it inside. Steady the jar again with the left hand and screw the lid back on with the right.}
\TaskEntry{72}{Ball Handover in Midair}{\includegraphics[width=\dimexpr\linewidth-6pt\relax]{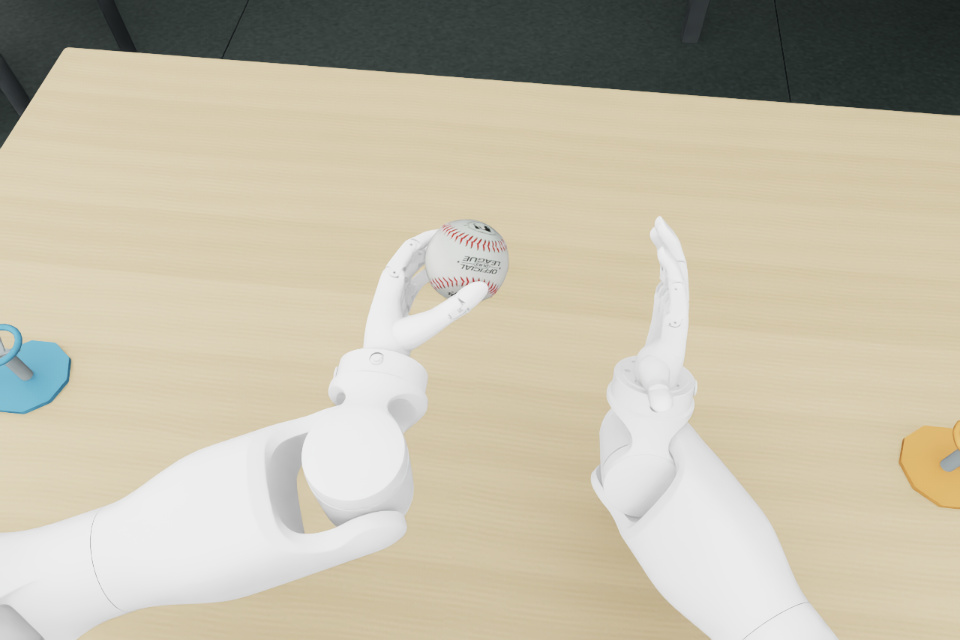}}{Pick up the ball from the left cradle with the left hand. Pass it to the right hand in midair, then place it in the right cradle.}
\TaskEntry{73}{Plate Scraping with a Slotted Spoon}{\includegraphics[width=\dimexpr\linewidth-6pt\relax]{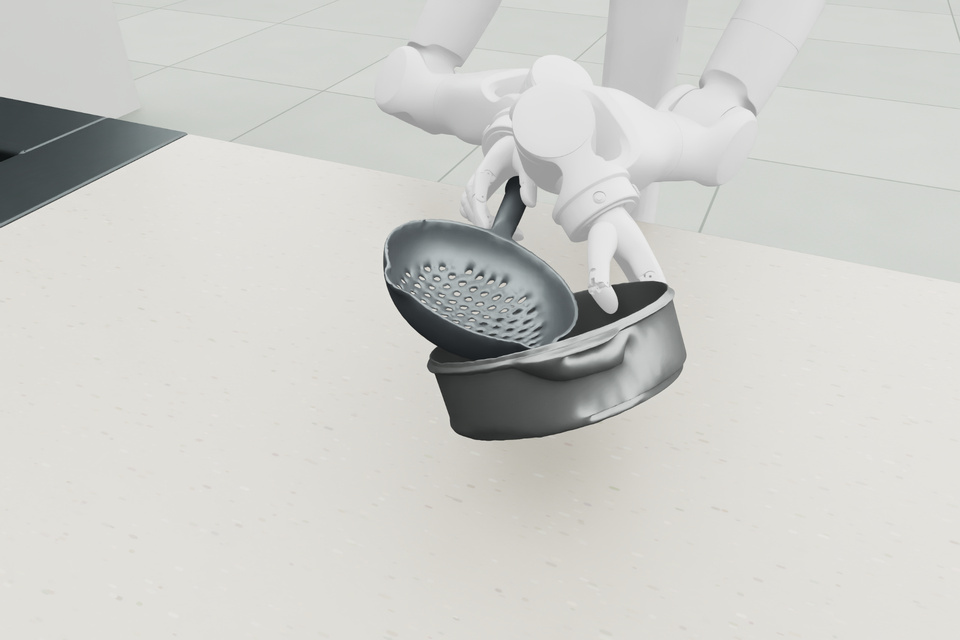}}{Pick up and support the perforated round plate with the left hand. Pick up the slotted spoon with the right hand and scrape the plate surface.}
\TaskEntry{74}{Shoebox Packing}{\includegraphics[width=\dimexpr\linewidth-6pt\relax]{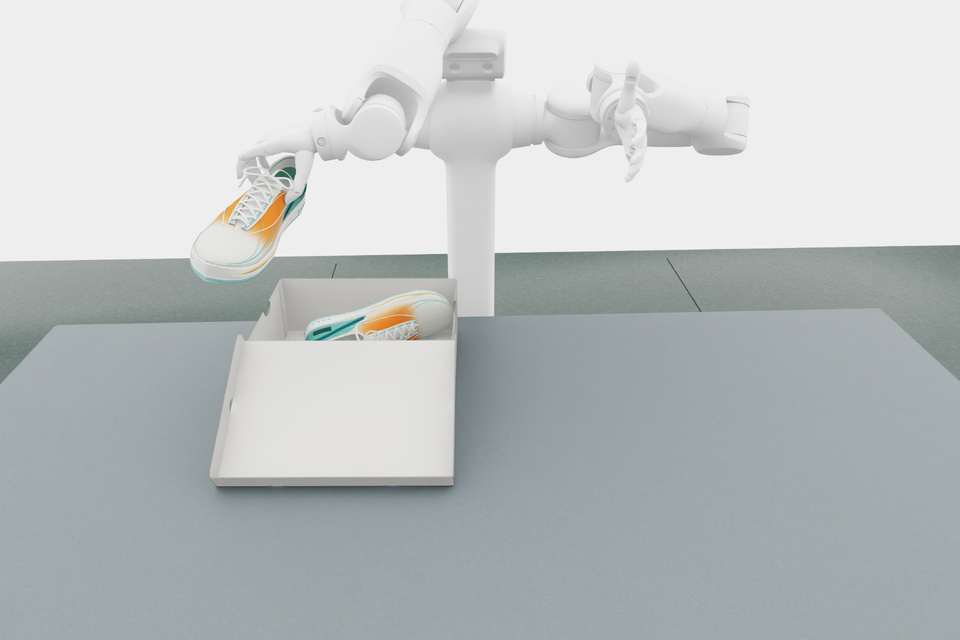}}{Place both shoes on their sides in the shoebox, with their toes pointing in opposite directions and their uppers facing each other. Close the lid after placing both shoes.}
\TaskEntry{75}{Screwdriver Turning on a Storage Box}{\includegraphics[width=\dimexpr\linewidth-6pt\relax]{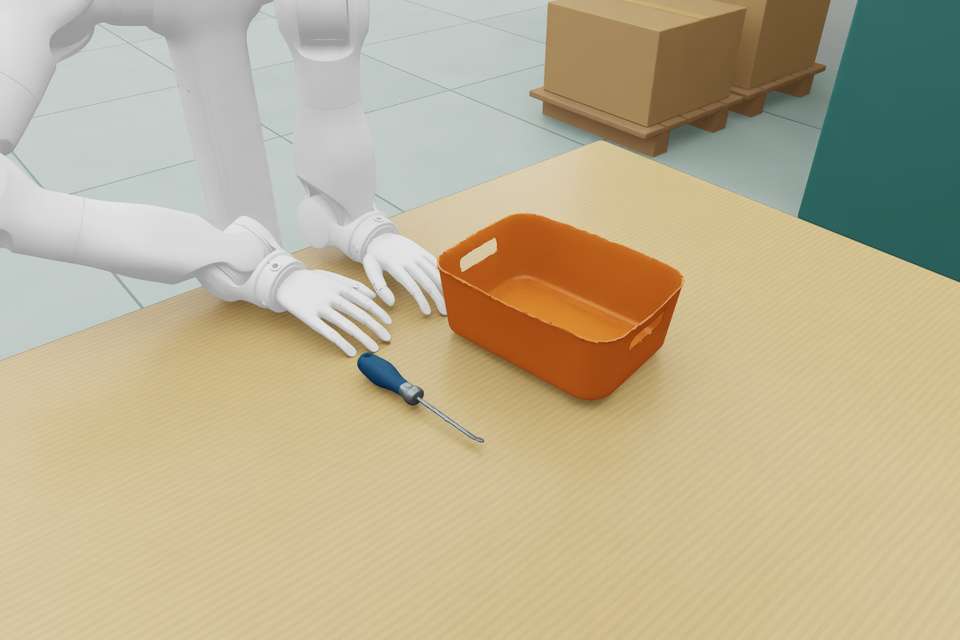}}{Support the storage box with the left hand. Pick up the screwdriver with the right hand and make turning motions on the box.}
\TaskEntry{76}{Barbell Lifting}{\includegraphics[width=\dimexpr\linewidth-6pt\relax]{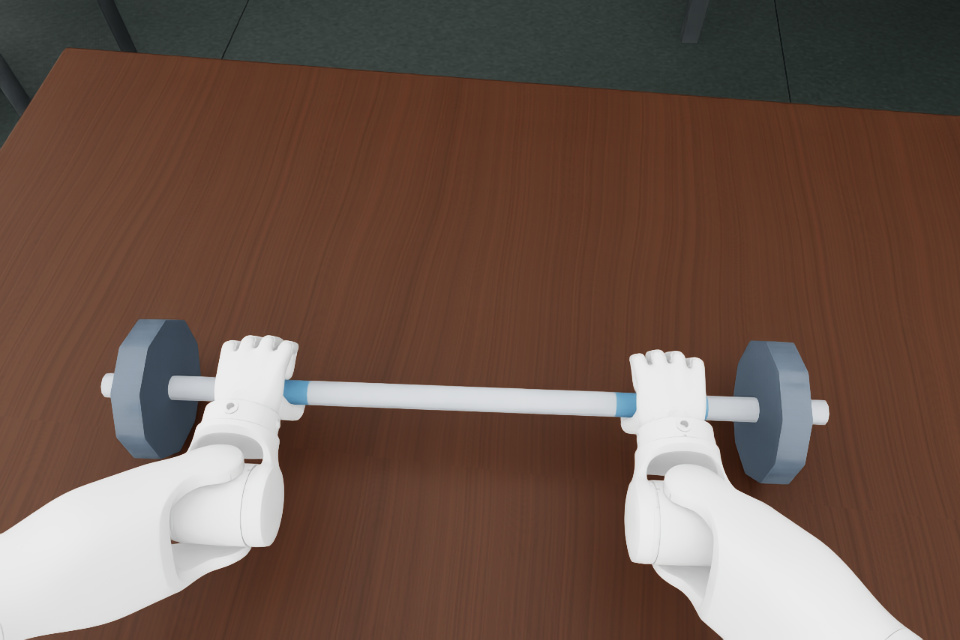}}{Grasp the designated shaft regions with both hands. Lift both ends of the barbell together and hold it level off the table.}
\TaskEntry{77}{Kettle Dusting}{\includegraphics[width=\dimexpr\linewidth-6pt\relax]{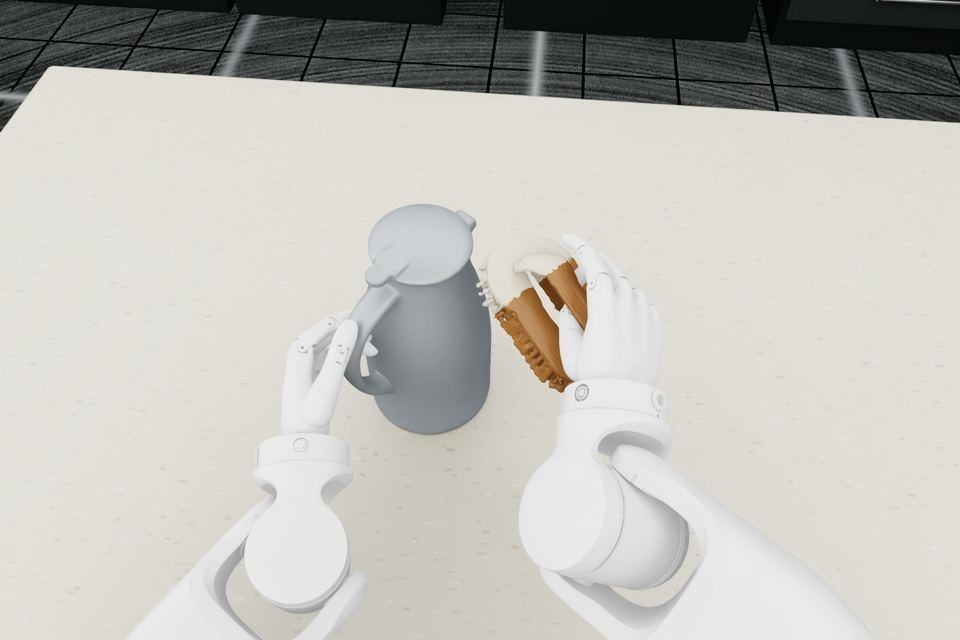}}{Support the kettle with the left hand. Pick up the brush with the right hand and sweep it lightly over the kettle exterior.}
\TaskEntry{78}{Tray Wiping with a Sponge Brush}{\includegraphics[width=\dimexpr\linewidth-6pt\relax]{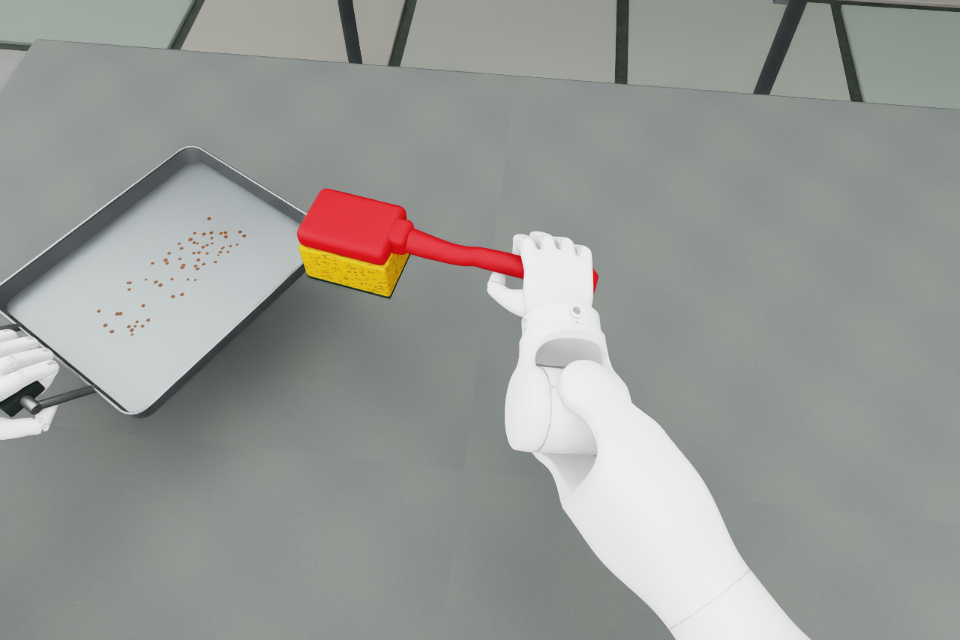}}{Lift the shallow tray with the left hand. Pick up the sponge brush with the right hand and turn its sponge face downward. Wipe back and forth across the marked area, then lift the brush clear.}
\TaskEntry{79}{Wood Strip Crosscutting}{\includegraphics[width=\dimexpr\linewidth-6pt\relax]{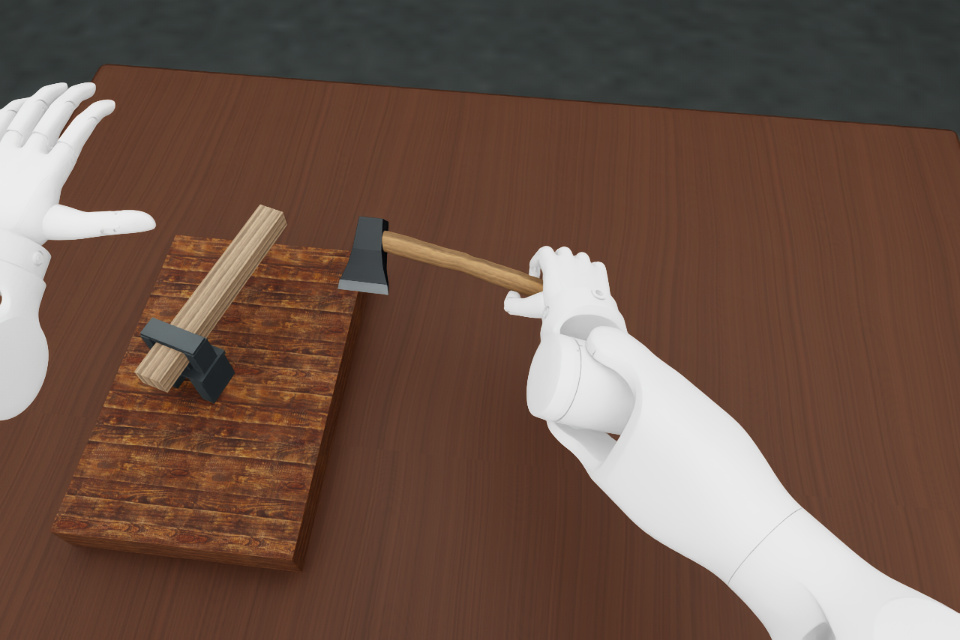}}{Hold the fixture base steady with the left hand. Pick up the hatchet with the right hand and cut across the clamped wooden strip to sever its end, then withdraw the tool.}
\TaskEntry{80}{Spoon Cutting}{\includegraphics[width=\dimexpr\linewidth-6pt\relax]{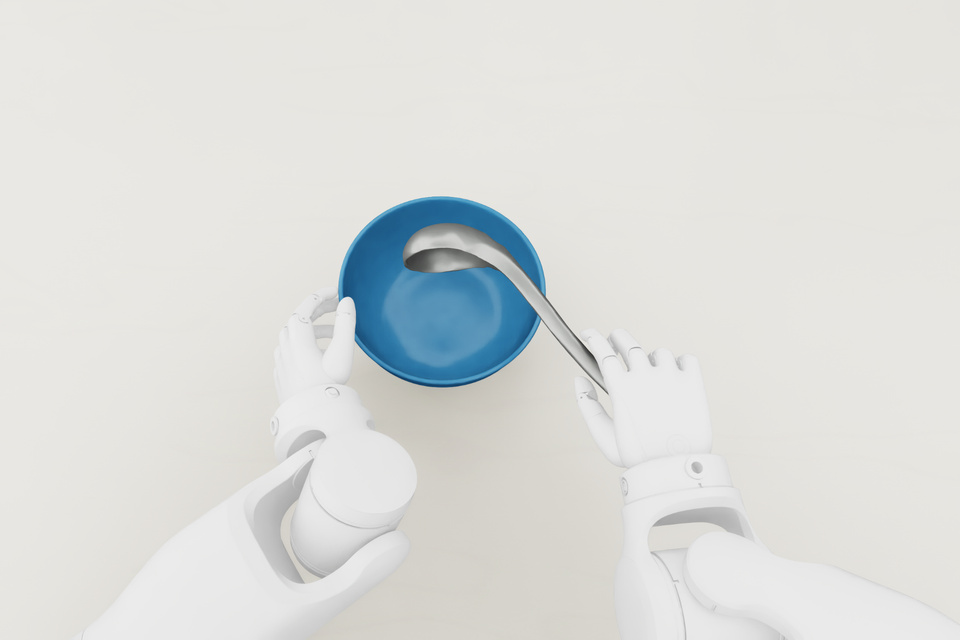}}{Hold the bowl steady with the left hand. Pick up the spoon with the right hand and make cutting motions inside the bowl.}
\TaskEntry{81}{Infrared Temperature Measurement}{\includegraphics[width=\dimexpr\linewidth-6pt\relax]{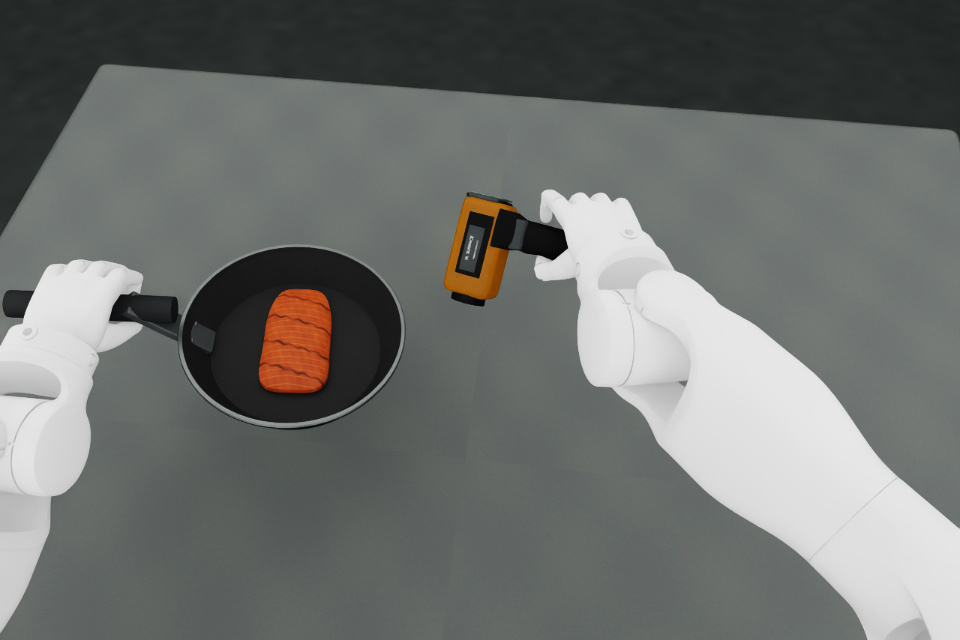}}{Lift and steady the pan containing the salmon with the left hand. Pick up the infrared thermometer with the right hand and aim at the center and edge of the fillet in sequence. Press the trigger at each location to measure the temperature, then move the thermometer away.}
\TaskEntry{82}{Toy Car Wheel Brushing}{\includegraphics[width=\dimexpr\linewidth-6pt\relax]{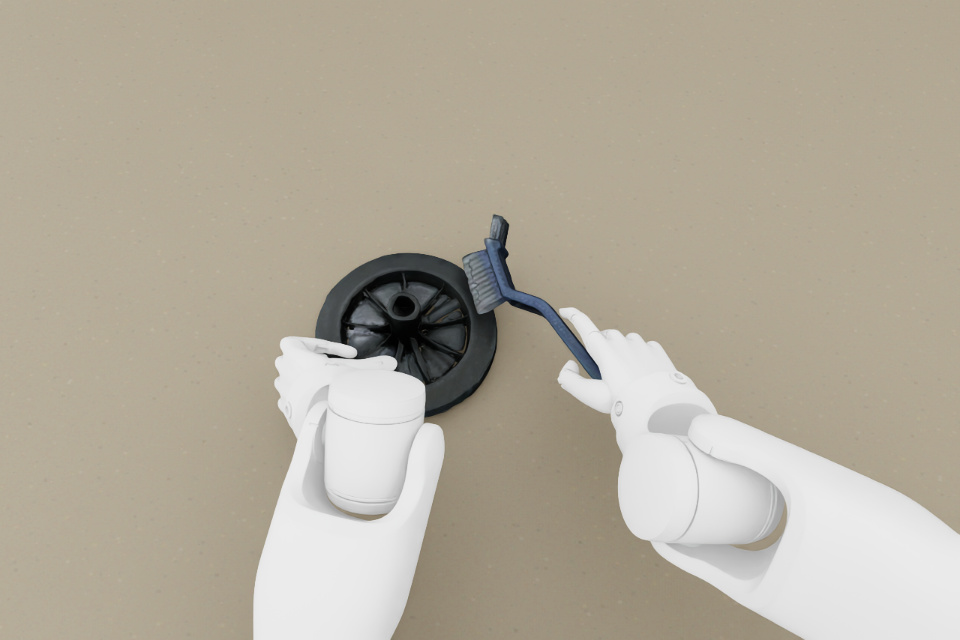}}{Hold the toy car wheel steady with the left hand. Pick up the brush with the right hand and brush the wheel back and forth.}
\TaskEntry{83}{Cake Plating on a Divided Plate}{\includegraphics[width=\dimexpr\linewidth-6pt\relax]{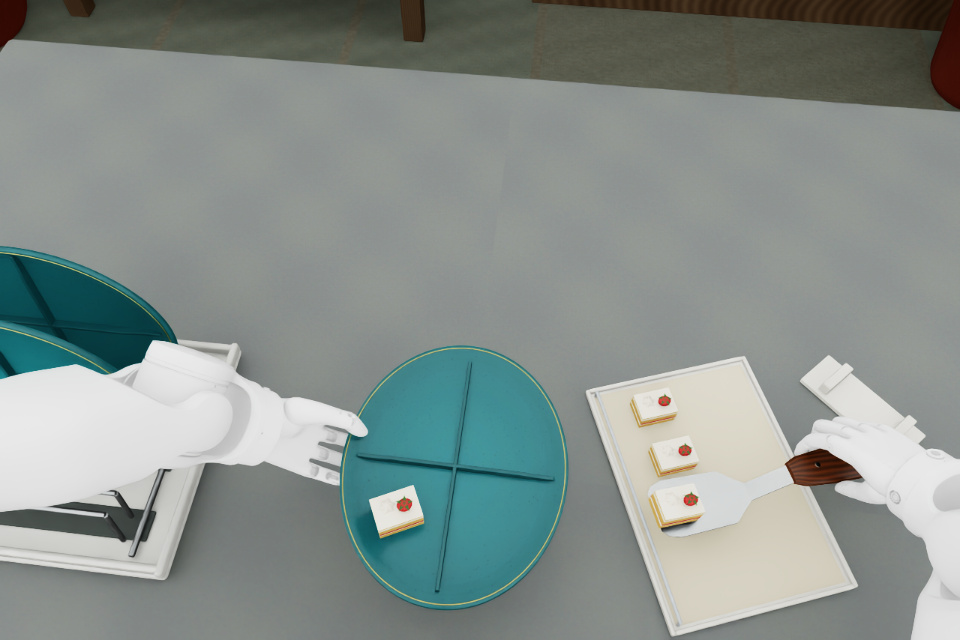}}{Take the four-compartment plate from the rack with the left hand and hold it level. Pick up the cake server with the right hand and place one strawberry cream cake in each compartment. Return the server to its stand.}
\TaskEntry{84}{Ball Placement on a Stand}{\includegraphics[width=\dimexpr\linewidth-6pt\relax]{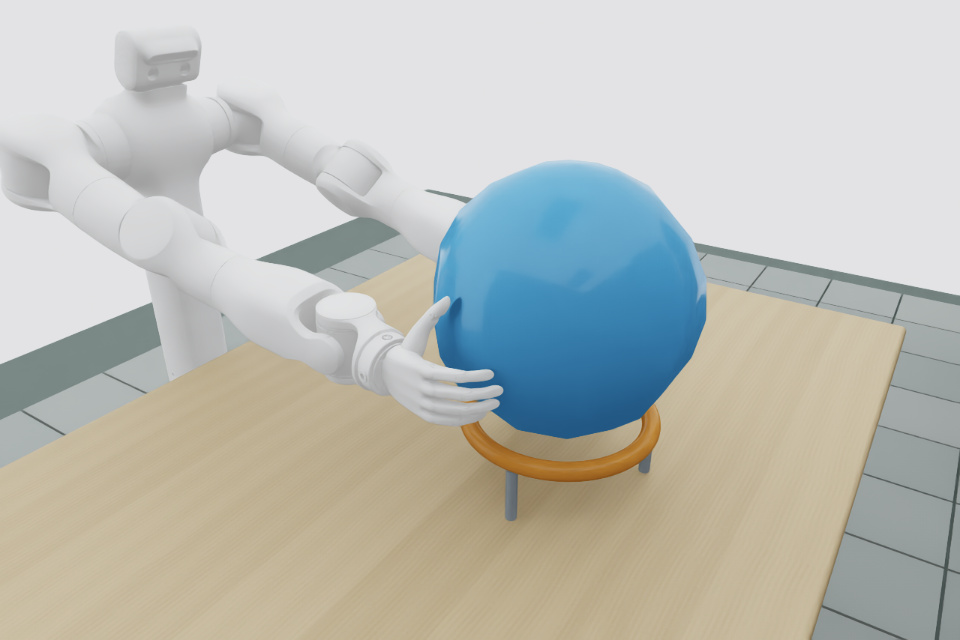}}{Cradle the ball between both hands and place it on the ring stand. Release the ball and leave it stable.}
\TaskEntry{85}{Pan Stirring with a Wooden Spatula}{\includegraphics[width=\dimexpr\linewidth-6pt\relax]{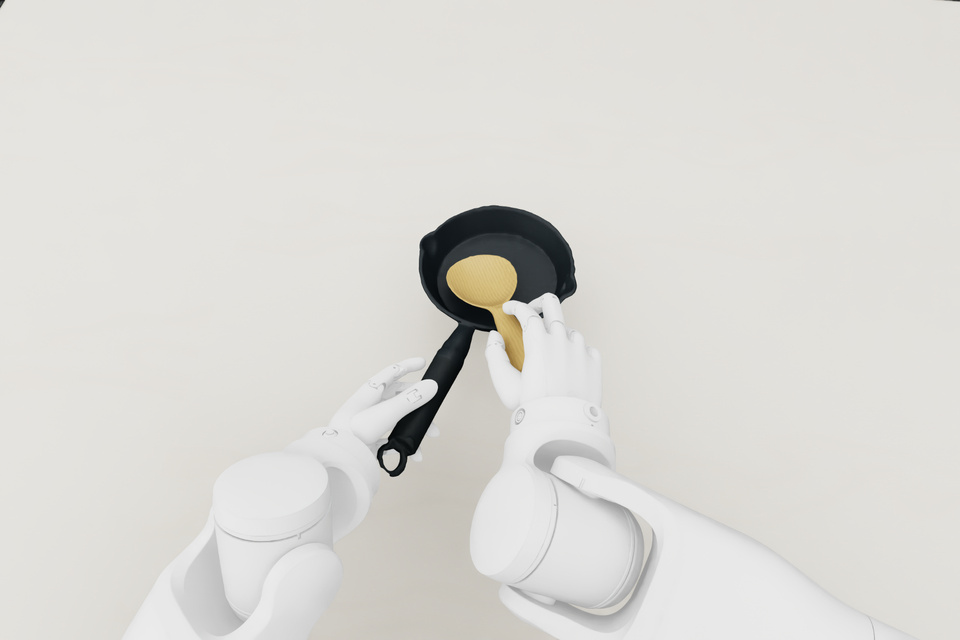}}{Support the frying pan with the left hand. Pick up the wooden spatula with the right hand and stir inside the pan.}
\TaskEntry{86}{Long-Box Lifting}{\includegraphics[width=\dimexpr\linewidth-6pt\relax]{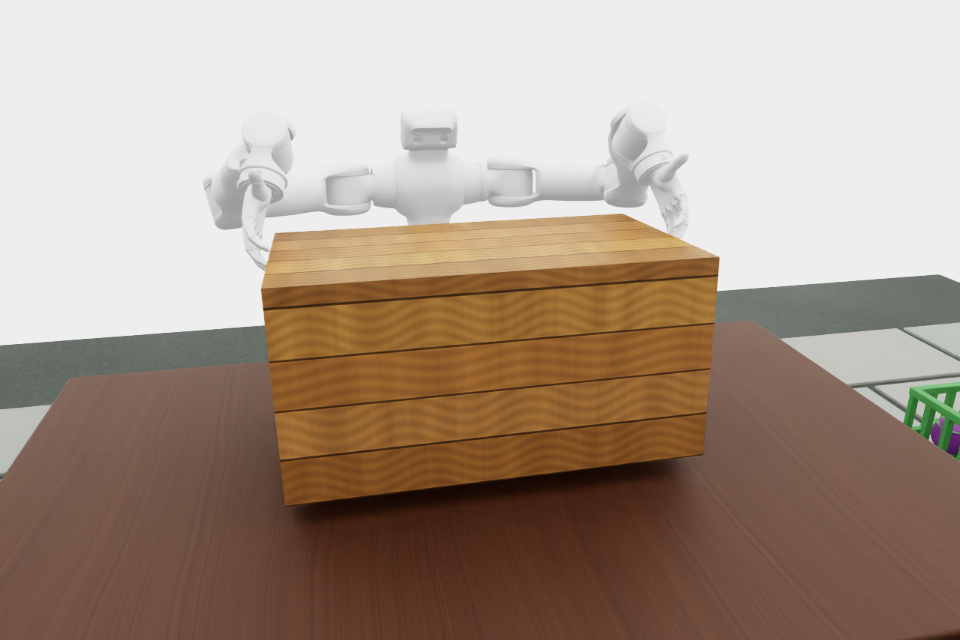}}{Grasp opposite ends of the long wooden box with both hands. Lift it clear of the table and hold it suspended.}
\TaskEntry{87}{Drill Battery Release and Removal}{\includegraphics[width=\dimexpr\linewidth-6pt\relax]{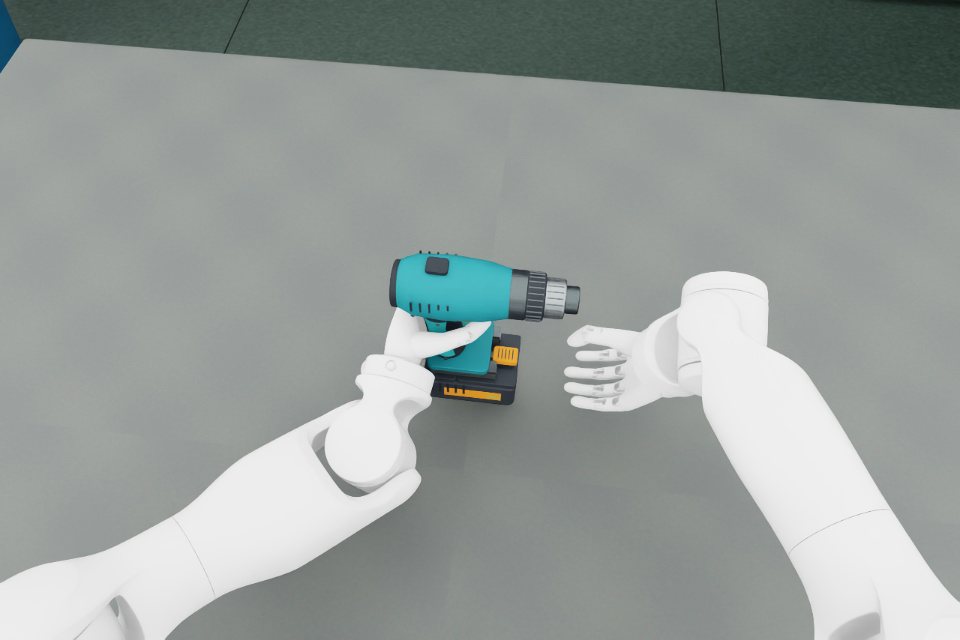}}{Hold the drill with the left hand and grasp the battery with the right. Press and hold the release button with the right thumb, pull the parts apart along the guide rails, and keep a secure hold on both.}
\TaskEntry{88}{Box-to-Plate Pouring}{\includegraphics[width=\dimexpr\linewidth-6pt\relax]{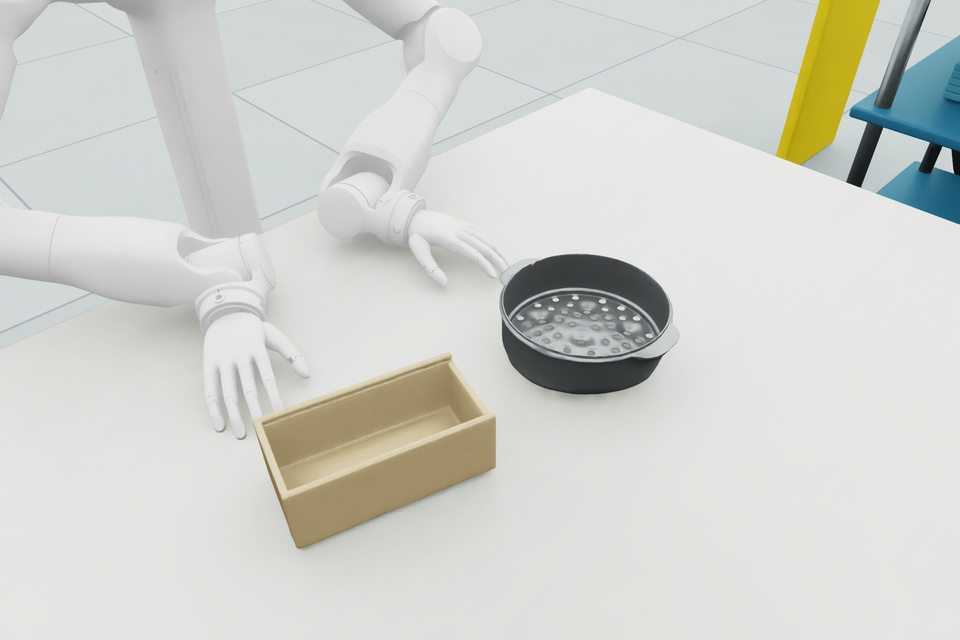}}{Hold the perforated round plate steady with the left hand. Pick up the rectangular wooden box with the right hand and tilt it toward the plate in a pouring motion.}
\TaskEntry{89}{Shaft Handover and Placement}{\includegraphics[width=\dimexpr\linewidth-6pt\relax]{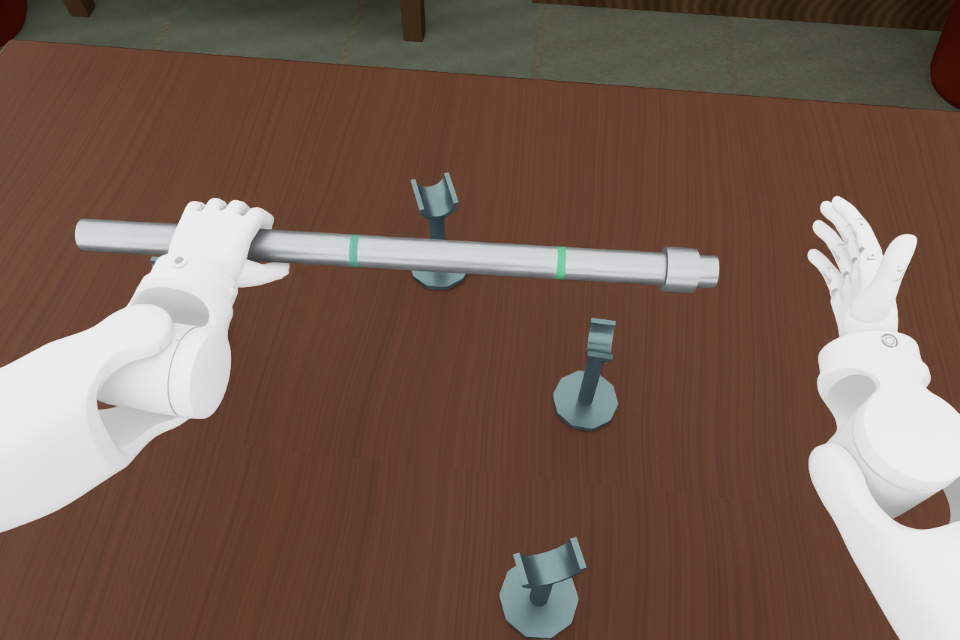}}{Pick up the shaft from its supports with the left hand and pass it to the right hand. Place it in the target supports with the right hand.}
\TaskEntry{90}{Kettle Brushing with a Roller}{\includegraphics[width=\dimexpr\linewidth-6pt\relax]{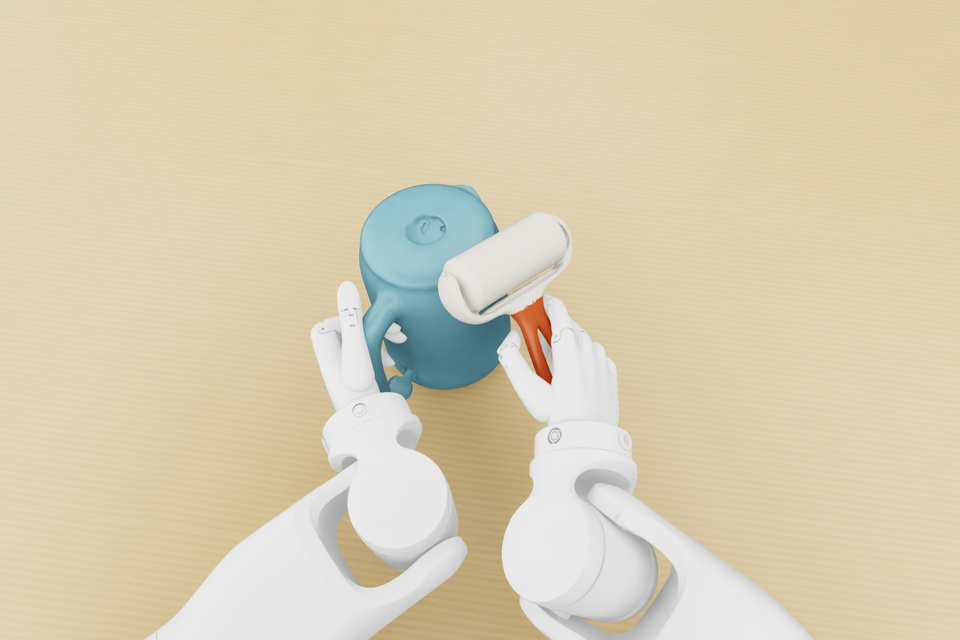}}{Hold the kettle steady with the left hand. Pick up the roller brush with the right hand and brush along the kettle exterior.}
\TaskEntry{91}{Bread Plating with Tongs}{\includegraphics[width=\dimexpr\linewidth-6pt\relax]{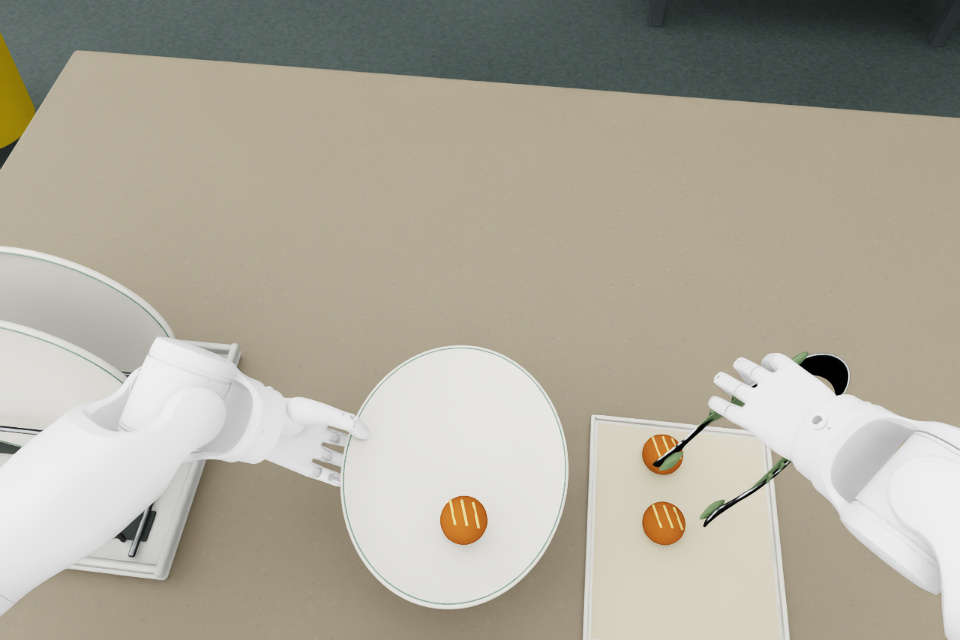}}{Take a plate from the rack with the left hand and hold it level. Pick up the food tongs with the right hand and place three bread rolls on the plate one at a time, then return the tongs.}
\TaskEntry{92}{Spring Clamp Placement}{\includegraphics[width=\dimexpr\linewidth-6pt\relax]{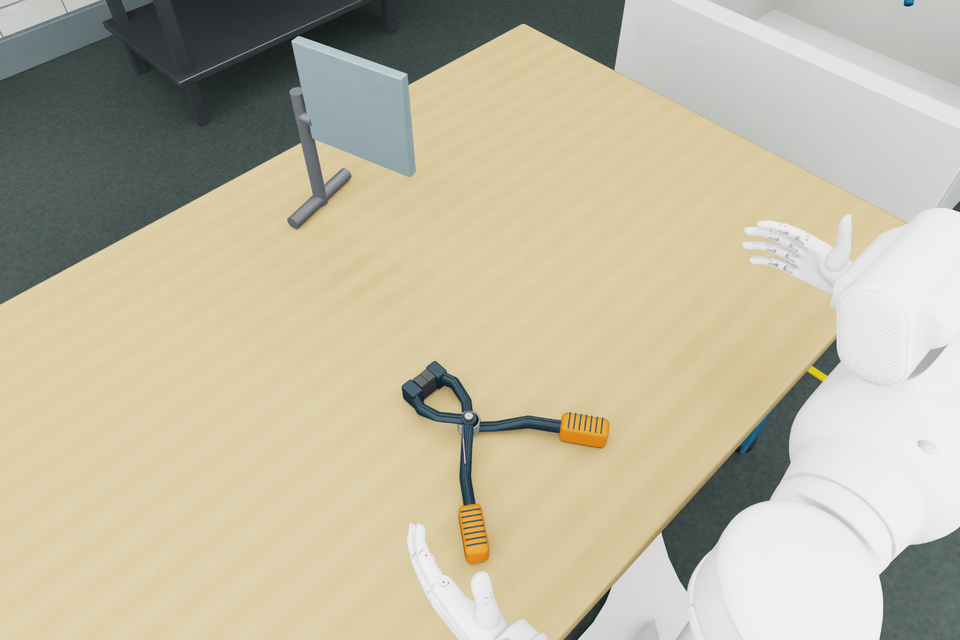}}{Grasp one spring-clamp handle with each hand and lift the closed clamp. Squeeze the handles to open the jaws, turn the clamp toward the board, and place the board edge between the jaws. Release the handles to clamp the board.}
\TaskEntry{93}{Bowl Dusting}{\includegraphics[width=\dimexpr\linewidth-6pt\relax]{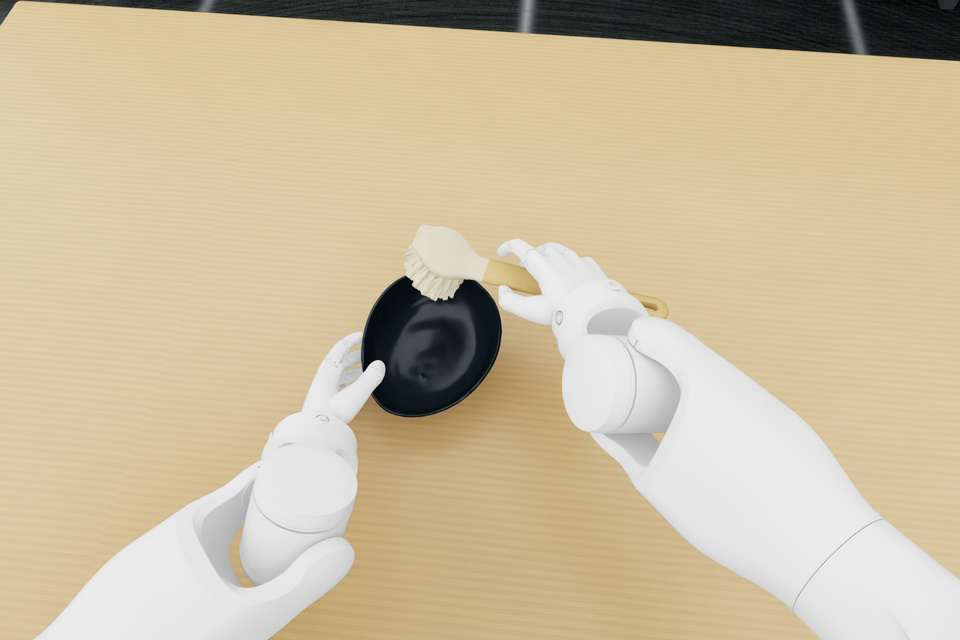}}{Support the bowl with the left hand. Pick up the brush with the right hand and sweep it lightly over the bowl surface.}
\TaskEntry{94}{Stir Bar Insertion with Tweezers}{\includegraphics[width=\dimexpr\linewidth-6pt\relax]{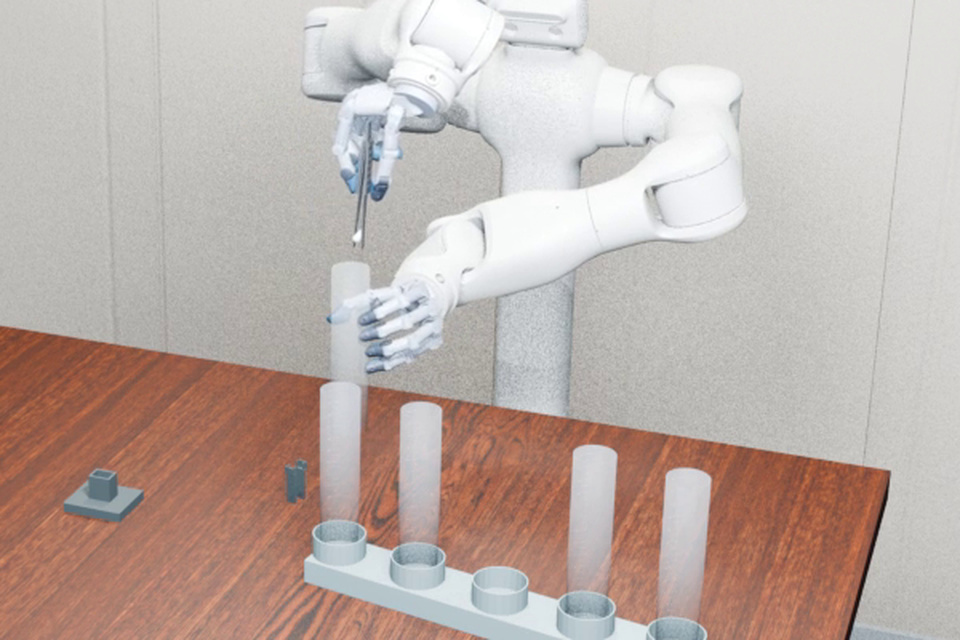}}{Take a test tube from the rack with the left hand and hold it upright. Use the right-hand tweezers to pick up the stir bar, align it with the tube opening, and release it into the tube.}
\TaskEntry{95}{Nail Driving for Lid Fastening}{\includegraphics[width=\dimexpr\linewidth-6pt\relax]{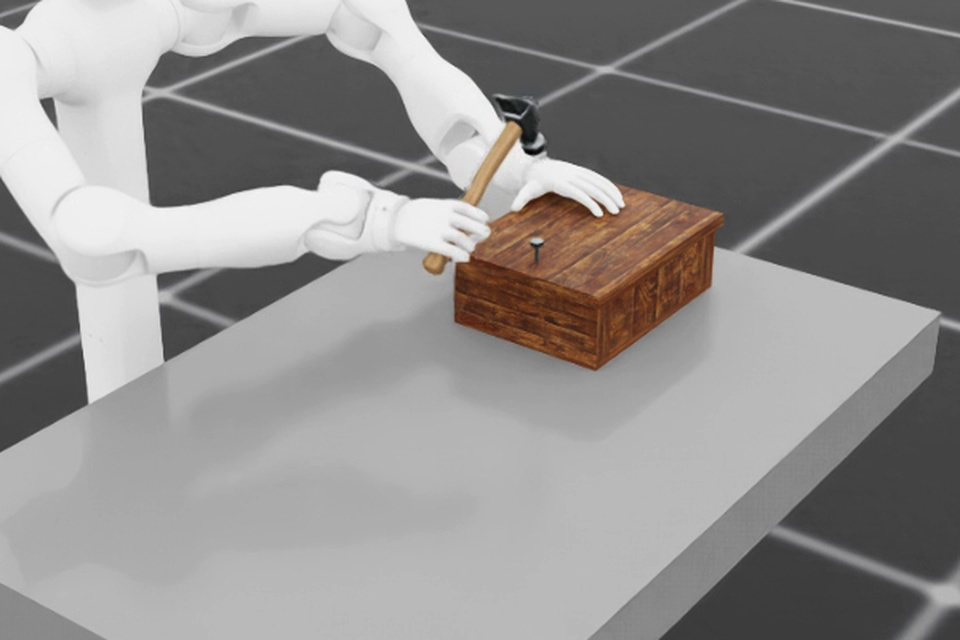}}{Hold the wooden box steady with the left hand. Pick up the hammer with the right hand and drive the nail into the lid.}
\TaskEntry{96}{Conveyor Loading and Lid Placement}{\includegraphics[width=\dimexpr\linewidth-6pt\relax]{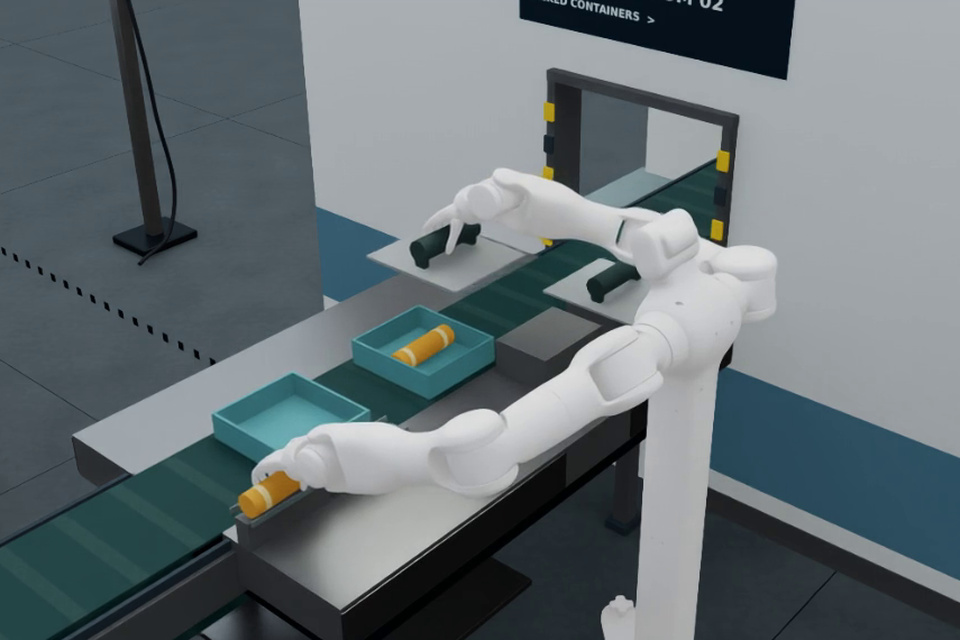}}{Place each cylindrical product in a moving container with the left hand. Grasp the matching lid by its transverse handle with the right hand, seat it on the rim, and release it.}
\TaskEntry{97}{Pump Valve Assembly}{\includegraphics[width=\dimexpr\linewidth-6pt\relax]{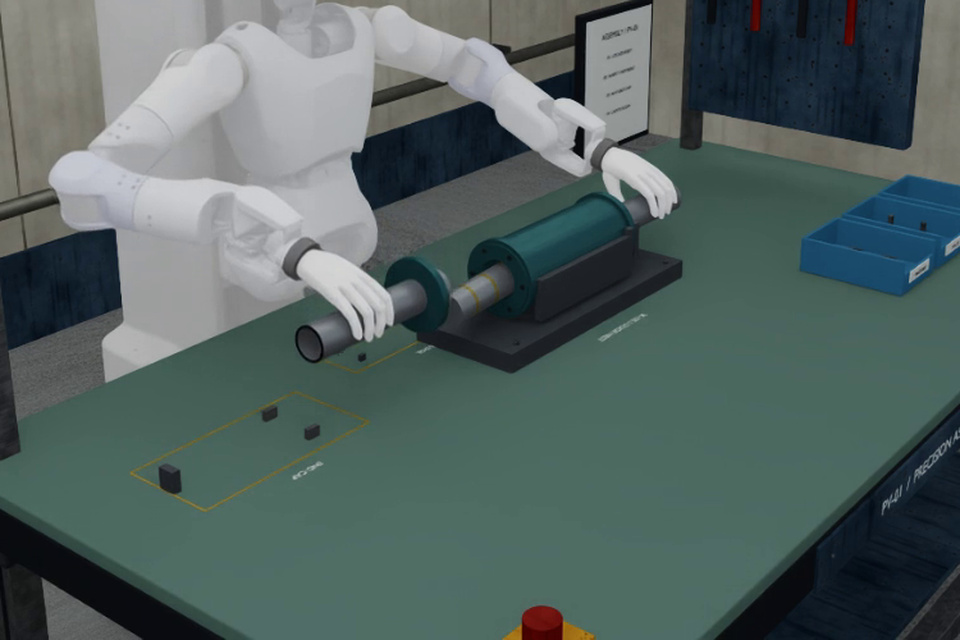}}{Hold the valve body steady with the left hand. Insert the valve core with the right hand, then align and push in the end cap. Release the parts and leave the assembly stable.}
\TaskEntry{98}{Metered Liquid Transfer}{\includegraphics[width=\dimexpr\linewidth-6pt\relax]{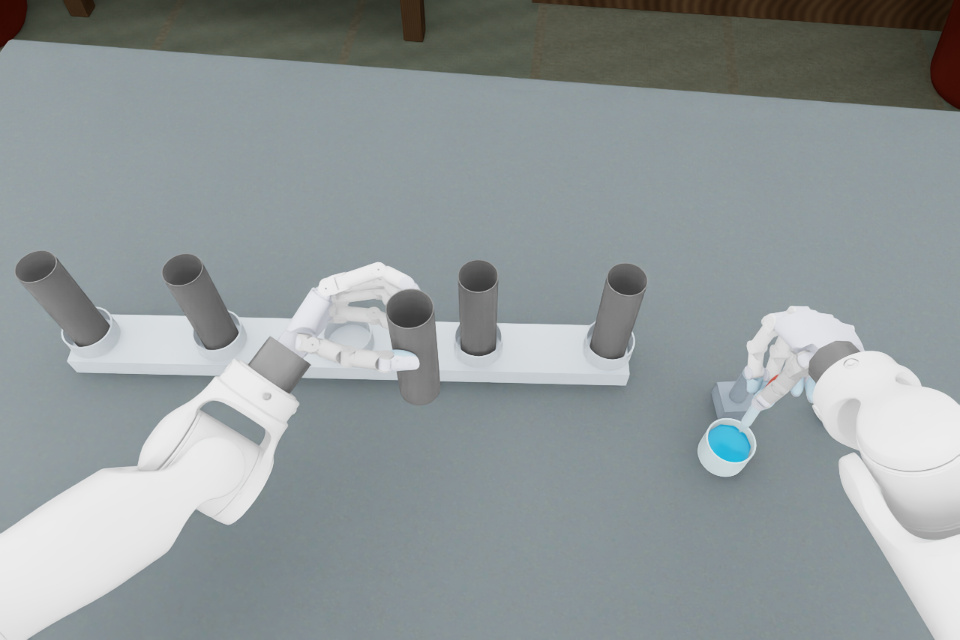}}{Take the third test tube from the five-tube rack with the left hand. Pick up the spring dropper with the right hand, draw liquid from the beaker, and dispense 15 microliters into the tube.}
\TaskEntry{99}{Pen Spinning}{\includegraphics[width=\dimexpr\linewidth-6pt\relax]{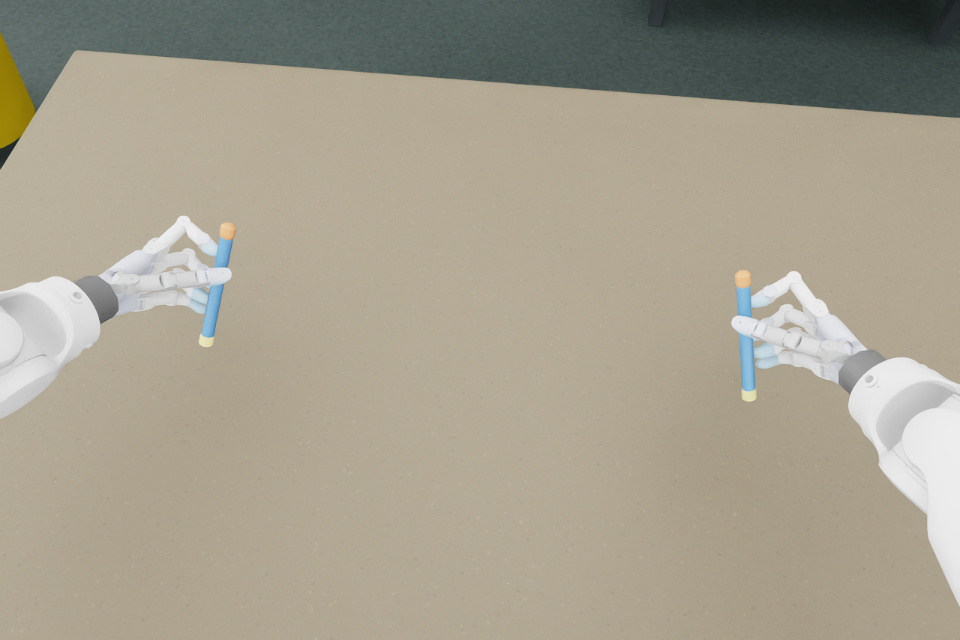}}{Pick up one pen with each hand and adjust the grips. Spin each pen continuously for at least two full revolutions, keeping both pens in hand.}
\TaskEntry{100}{Keyboard Vacuum Cleaning}{\includegraphics[width=\dimexpr\linewidth-6pt\relax]{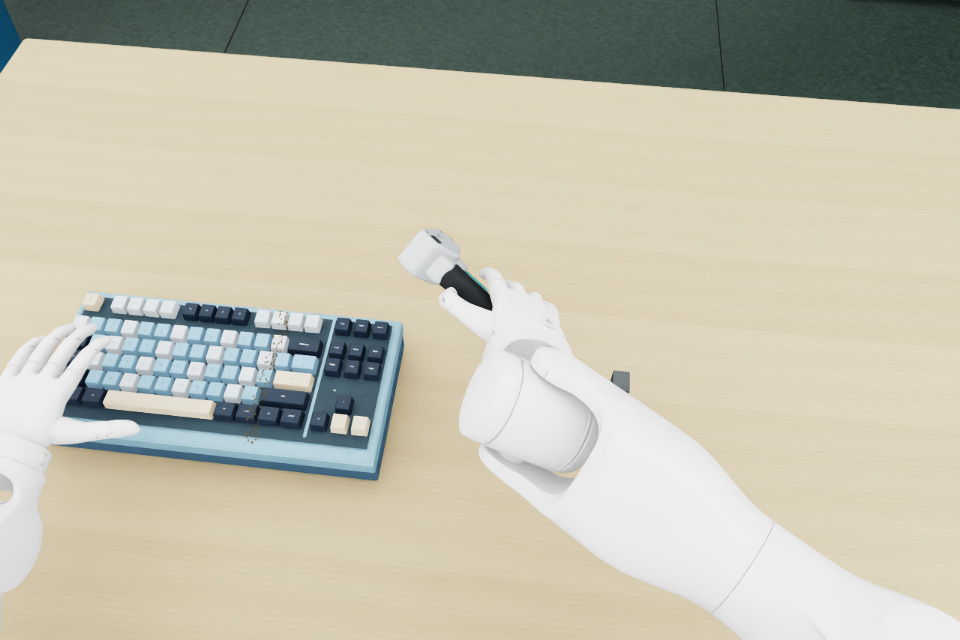}}{Hold the keyboard steady with the left hand. Pick up the mini vacuum with the right hand, press the trigger, and move the inlet over the debris. Release the trigger and lift the vacuum away after cleaning.}
\end{longtable}
\endgroup